\documentclass[11pt]{article}

\usepackage[margin=1in]{geometry}
\usepackage{amsmath,amssymb,amsfonts,amsthm}
\usepackage{xcolor}
\usepackage{tikz}
\usetikzlibrary{arrows.meta}
\usepackage{microtype}
\usepackage{hyperref}
\usepackage{indentfirst}
\hypersetup{colorlinks=true,linkcolor=[rgb]{.7,0,0},citecolor=[rgb]{0,.7,0},urlcolor=[rgb]{.7,0,.7}}

\usepackage{algorithm}
\usepackage[noend]{algpseudocode}

\usepackage{graphicx}
\usepackage{subcaption}
\usepackage{booktabs}
\usepackage{tabularx}
\usepackage{float}
\usepackage{pgfplots}

\newtheorem{theorem}{Theorem}
\newtheorem{lemma}{Lemma}
\newtheorem{proposition}{Proposition}

\newtheorem{corollary}{Corollary}
\newtheorem{definition}{Definition}
\newtheorem{remark}{Remark}
\newtheorem{conjecture}{Conjecture}

\newtheorem{scenario}{Scenario}

\newcommand{\pp}{\mathbb{P}}
\newcommand{\E}{\mathbb{E}}

\DeclareMathOperator{\KL}{KL}
\DeclareMathOperator{\ReLU}{ReLU}

\newcommand{\Stop}{\Omega}
\newcommand{\APE}{\textsc{APE-System}}

\DeclareRobustCommand{\edit}[1]{#1}
\newcolumntype{Y}{>{\raggedright\arraybackslash}X}

\newcommand{\KLD}[2]{\mathrm{KL}\!\left(#1\,\middle\|\,#2\right)}
\newcommand{\Lp}{\mathcal{L}_{P}}
\newcommand{\Le}{\mathcal{L}_{E}}

\newcommand{\blank}{\textnormal{\texttt{BLANK}}}
\newcommand{\adamw}[3]{\mathrm{AdamW}\bigl(#1,\ #2,\ #3\bigr)}

\title{
Strategy Discovery, \APE{}\textsc{s} and Provable Separation from Planless LLMs
}
\author{Colin Sandon, Kirill Brilliantov, Denys Pushkin, Samy Bengio, Emmanuel Abbe\\
Apple/EPFL}
\date{}

\begin{document}
\maketitle

\begin{abstract}
The use of intermediate planning steps can significantly enhance the reasoning of LLMs. Two fundamental questions now  arise: (1) how can models learn such latent steps when training data lacks explicit annotations or rewards for them, and (2) are these steps necessary at all, or can alternative or scaled training strategies with standard LLMs suffice? These questions are especially critical in scientific discovery, where abstract concepts are to be uncovered from specific solutions, and in long-horizon assistance tasks, where execution traces may mask the coordinating strategy. The key object of interest here is the latent \emph{solution strategy} that renders a solution easier to generate. Whether a conventional plan, task decomposition, or proof strategy, we refer to such an algorithmic latent variable simply as a \emph{plan}. This paper conducts a foundational study on models generating and conditioning on such latent plans.

We first formalize the structural gap between planless and planning autoregressive models (such as LRMs with retained chain-of-thought). We prove a strong computational separation between these, showing that planless models cannot solve certain tasks in poly-time that planning models can. Crucially, this gap cannot be bridged by better training strategies such as curriculum learning, in contrast to prior tasks such as the star-graph traversal. Planning models are thus strictly necessary for efficient reasoning.

We then address the key challenge of learning latent plans without direct supervision. Our primary contribution is the introduction of \emph{Abstractor--Planner--Executor Systems} (\textsc{APE}s), which train three LLMs in a coordinated manner to abstract actionable plans from solution traces. We establish a formal separation between \textsc{APE}s and single LLMs: on a clique detection task, \textsc{APE}s learn the target solution distribution in poly-time, whereas poly-sized planless LLMs fail under computational hardness assumptions. Empirical evaluations are shown to validate this result.
\end{abstract}

\newpage
\tableofcontents

\newpage
\section{Introduction}

Explicit intermediate thinking---including chains-of-thought, scratchpads, search, and tool use---has repeatedly improved autoregressive generation on increasingly more complex tasks \cite{wei2022chain,nye2021show,yao2023tree,openai2024o1,deepseek2025r1}. Yet this progress raises two central questions:
\begin{enumerate}
\item \emph{How can one learn to generate a reasoning strategy when the data contains only problems and solutions, with no explicit plan data or verifiable reward?}
\item \emph{Is a persistent plan necessary, or can compute, curriculum learning or another training strategy make a planless LLM reach the same result?}
\end{enumerate}

The first question is particularly important when the point of learning is itself to discover what should be abstracted. In scientific discovery, one may observe successful experiments, proofs, designs, or predictions without being told which mechanisms, invariants, or hypotheses should transfer. In long-horizon tool-using tasks such as personal assistance, a successful demonstration may include searches, messages, calendar operations, bookings, and responses to intermediate observations without identifying the compact strategy that coordinated those actions and preserved global constraints. A verifiable reward for arbitrary alternatives may also be unavailable or expensive, and even when alternatives are verifiable, the current model may succeed too rarely for on-policy exploration to provide useful planning credit.

We call the hidden, instance-dependent structure that makes a solution easy to generate its \emph{solution strategy}. This phrase is intentionally broad: the strategy may be a conventional plan, key concept, decomposition, invariant, selected substructure, program sketch, sequence of subgoals, or other algorithmic latent variable. In the formal development, we denote it by $W$ and use the shorter term \emph{plan}. A plan need not be sequential, verbal, or human-readable.

We first address the second question by isolating the computational role of persistent planning. A \emph{planless} autoregressive generator emits each output token using only the prompt and the output prefix generated so far. A \emph{planning} generator instead computes a latent plan $W$ and keeps it available throughout generation. This is an interface distinction, not a requirement that planning and execution use separate networks: an LRM whose retained chain-of-thought guides its answer is a planning model, whereas a direct-generation LLM with no separate reasoning state is planless.

Within this formalism, we establish several separations between planning and planless generation. Our strongest result concerns a task involving finding some types of cliques in a random graph. In this task, it is possible for a planning model to efficiently generate such cliques at random. In contrast, assuming the Planted Clique Conjecture to be true, a planless model cannot replicate such efficient generation. This is an intrinsic computational separation rather than an optimization failure: unlike the path-star task \cite{pitfallsNT}, where curriculum learning can teach the same planless model class to generate solutions, no training distribution, training duration, or optimizer can remove the gap in the clique task with planless models. The target distribution is still autoregressively representable, but matching it without persistent planning requires super-polynomial resources; direct continuation search costs $2^{\Theta((\log n)^2)}$.

Planning can also yield a substantial advantage in settings where we only care about the probability with which our model gives a valid output, but its benefits are more limited in these settings. Given an \emph{already known} planning model, one can fix the planner's randomness and have a planless generator recompute the same plan before every output token. However, this conversion can incur overhead proportional to the output length, and we prove that there are cases where no planless algorithm is asymptotically more efficient than that. It may also collapse plan-level solution diversity, and it presupposes access to the plan-producing mechanism in the first place. Thus even this emulation result does not solve the central learning problem posed above.

Having established why persistent solution strategies can matter, we return to the first question. Our main constructive contribution is the \emph{Abstractor--Planner--Executor} system (\APE), which learns to compute solution strategies from sample solutions. An \APE{} is an \emph{APE-system}, not a single monolithic model: three properly coordinated autoregressive LLMs receive different roles and different information. The abstractor $A(w\mid x,y)$ infers a plan from a known-valid input--output pair, the planner $P(w\mid x)$ learns to produce that plan from the input alone, and the executor $E(y\mid x,w)$ learns to realize the solution from the plan. The abstractor is used only during training; deployment uses the planner and executor.

\begin{center}
\emph{An \APE{} abstracts backward from successful solutions and plans forward at inference.}
\end{center}

\begin{figure}[htbp]
    \centering
\resizebox{0.8\textwidth}{!}{\begin{tikzpicture}[
    font=\large,
    box/.style={draw, rounded corners=6pt, thick, minimum width=3.3cm, minimum height=1.25cm, inner sep=4pt, align=center},
    plan/.style={box, draw=green!45!black, fill=green!14},
    abs/.style={box, draw=blue!60!black, fill=blue!11},
    exe/.style={box, draw=orange!85!black, fill=orange!16},
    var/.style={draw=black!70, rounded corners=3pt, thick, minimum width=0.95cm, minimum height=0.95cm, inner sep=2pt, fill=black!4},
    arr/.style={-{Latex[length=2.4mm,width=1.8mm]}, thick, shorten <=5pt, shorten >=5pt},
  ]
  \node[var] (x) at (0,0) {\Large $x$};
  \node[plan] (P) at (3.6,0) {$P(w\mid x)$};
  \node[var] (w) at (8,0) {\Large $w$};
  \node[abs] (A) at (8,3.3) {$A(w\mid x,y)$};
  \node[exe] (E) at (8,-3.3) {$E(y\mid w,x)$};
  \node[var] (y) at (12.4,0) {\Large $y$};
  \draw[arr] (x) -- (P);
  \draw[arr] (x) -- (A.west);
  \draw[arr] (x) -- (E.west);
  \draw[arr] (P) -- (w);
  \draw[arr] (A) -- (w);
  \draw[arr] (w) -- (E);
  \draw[arr] (y) -- (A.east);
  \draw[arr] (E.east) -- (y);
\end{tikzpicture}}
    \caption{An \APE{} with  three LLM components: abstractor $A$, planner $P$ and executor $E$.}
    \label{fig:APE}
\end{figure}
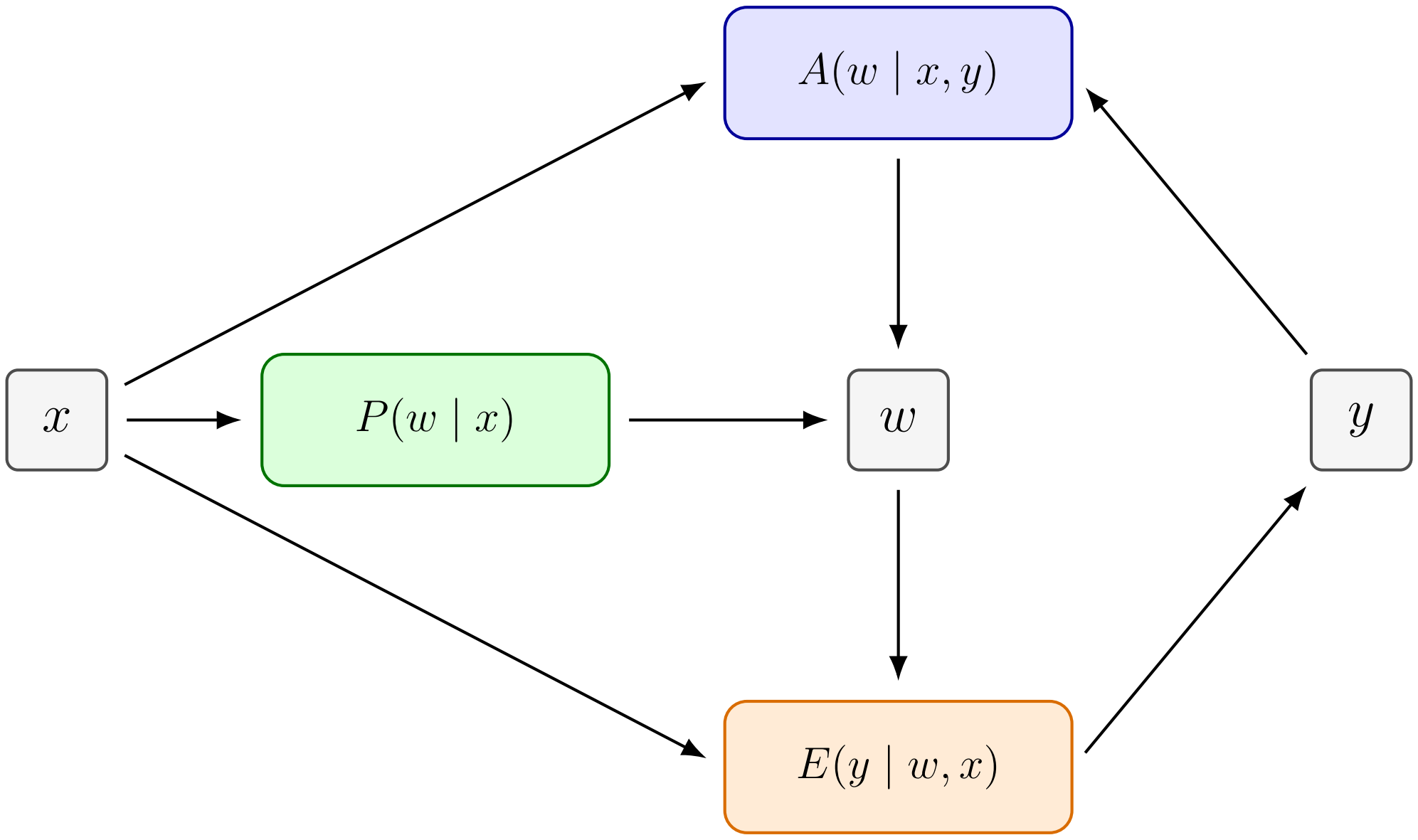

The learning objective makes this backward abstraction nontrivial. A useful plan must simplify execution, but it must also be predictable from the input; otherwise the abstractor could simply copy solution-specific details into $W$. The \APE{} loss enforces both requirements, and we prove that an \APE{} triple within $\epsilon$ of the information-theoretic optimum deploys a planner--executor model with excess cross-entropy at most $\epsilon$. In this way, the abstractor converts endpoint supervision into supervision for an algorithmic solution strategy.

The clique finding analysis closes the loop between the separation and the learning problem. A heuristic argument for general LLMs complemented with a formal theorem for shallow graph transformers shows that training the three polynomial-size LLMs in an \APE{} produces a polynomial-size planner--executor model with vanishing excess cross-entropy. No polynomial-time planless model can match this performance. Thus the \APE{} does not merely assume the useful strategy identified by the planning upper bound: it learns that strategy from input--output examples, while a single direct-generation, planless LLM must leave the polynomial-resource regime to reproduce the same solution distribution.

The qualifier \emph{planless} is essential. Modern large reasoning models (LRMs) that retain chain-of-thought are planning models under our definition. An \APE{} is therefore not a competing model class, but a different route to learning planning models. Trace-supervised systems imitate supplied plans; verifier-guided RL, search, and self-training score plans sampled forward; an \APE{} begins with a successful solution, infers its plan backward, and amortizes that inference into a forward planner. Its defining regime is simple: input--output samples are available, but sample plans are not.

The remainder of the paper follows the natural technical order. We first formalize planning and planless generation, then establish several separation results. We next introduce the three-model \APE{} objective and prove its soundness, and compare it with other reasoning-training paradigms. Experiments, related work, hierarchical extensions, and open problems follow. Finally, we formally prove that an \APE{} learns the mixed-clique strategy in a stylized setting.

\section{Contributions and roadmap}

The abstract and introduction lead with the problem of learning an unobserved solution strategy. The technical development proceeds in the reverse order---formalism and separations first, then the \APE{}---because the learning contribution is clearest once the computational role of a plan has been established. The paper's contributions are:

\begin{enumerate}
\item \textbf{Formalization of planning and planless autoregression.}
We define a planless next-token interface and a planning interface that computes and retains a latent plan $W$. The distinction isolates persistent algorithmic state from ordinary autoregressive conditioning and permits evaluation through excess cross-entropy and validity.

\item \textbf{Distributional separations.}
We define a task, the shopping problem, where a planning model can sample from the target solution distribution but every efficient planless model incurs nonvanishing excess cross-entropy (thus failing at generating the target solution distribution) and every efficient planless model with the lowest cross-entropy usually fails to produce even one valid solution.

\item \textbf{A concrete pathfinding separation.}
For Manhattan-skydive graphs, a planning model samples a uniformly random shortest path in $O(1)$ expected oracle queries, whereas planless models with $o(N)$ per-step query budgets cannot match the target distribution; models in this class with near-optimal cross-entropy fail with high probability.

\item \textbf{The cost of planless emulation.}
A planless model can simulate an already-known planning model by using a fixed choice of any necessary randomness and recomputing the plan at every step. However, this could have an asymptotic runtime that exceeds that of the algorithm it is simulating by as much as the length of its output. Furthermore, there are problems where any planless model that finds a valid solution with probability at least $2/3$ must have an asymptotic runtime at least equal to the solution length times the runtime of the most efficient planning model that solves this problem reliably. Also, this does not give a way to construct a planless model for a problem unless one already knows a planning model that solves it.

\item \textbf{A hardness-based planning--planless separation.}

On a clique finding task called the mixed-clique task, assuming the Planted Clique Conjecture holds, it is shown that an efficient planning model minimizing the cross-entropy can generate the target solution distribution while no polynomial-time planless model can. Note that this differs from the path-star pathfinding problem in that the latter can be solved by the correct planless model, with  curriculum training, while this does not suffice for the mixed-clique task.

\item \textbf{Learning solution strategies with an \APE{}.}
We introduce three properly coordinated autoregressive LLMs: a training-only abstractor that infers a plan from $(x,y)$, a planner that predicts it from $x$, and an executor that generates $y$ from $(x,w)$. The \APE{} objective rewards plans that simplify execution while penalizing information the planner cannot predict, and a low \APE{} loss guarantees low excess cross-entropy for the deployed planner--executor. We also contrast this answer-conditioned route with trace supervision and verifier-guided LRM training, while emphasizing that all of these can deploy planning models.

\item \textbf{A provable \APE{}--planless efficiency separation.}
Under the stated stylized-transformer assumptions, the three polynomial-size \APE{} components train using gradient flow, and within a polynomial time interval this yields a polynomial-size, polynomial-time planning model with vanishing excess cross-entropy. On the other hand, under the standard uniform-family interpretation, matching the target without persistent planning requires leaving the polynomial-size, polynomial-time regime and using super-polynomial resources.

\item \textbf{Experiments and extensions.}
We provide mixed-clique experiments and a formal shallow-transformer analysis, and develop a hierarchical extension in which coordinated abstractor--planner pairs learn solution strategies at multiple levels.
\end{enumerate}

The technical sections follow this order: formal setup; the shopping and recomputation results; Manhattan-skydive pathfinding; the mixed-clique lower bound and its contrast with curriculum learning; the \APE{} method and objective; and the comparison with other reasoning paradigms. The final sections report experiments, review related work, and discuss hierarchical \APE{}\textsc{s} and open problems. The proof that an \APE{} learns the mixed-clique strategy is in the appendix.

\section{The autoregressive blessing and curse}

\subsection{The expressivity blessing}
For any conditional distribution over output strings,
\[
P(y\mid x)=\prod_{i=1}^n P(y_i\mid x,y_{<i}).
\]
Consequently, a sufficiently expressive next-token model can represent any target distribution at the level of probability identities. Teacher forcing also decomposes the log-likelihood into token-level terms, enabling efficient large-scale optimization. This representational universality is a major strength of the autoregressive framework.

\subsection{The computational curse}
 The factorization identity does not imply that the corresponding conditional samplers are computationally efficient, even if the unconditional output distribution can be sampled efficiently.Denoting by $TC(P(\cdot\mid a))$ the time required to approximately sample from a conditional distribution, one can have
\begin{align}
P(y\mid x)&=\prod_{i=1}^n P(y_i\mid x,y_{<i})
&&\text{(expressive identity)},\\
TC(P(y\mid x))&\ll TC(P(y_i\mid x,y_{<i}),\ i=1,\ldots,n)
&&\text{(computational inequality)}.
\end{align}
The issue is not exposure bias or insufficient optimization: it is that there are problems where it is easier to decide what to do at a later step and then do something in an earlier step that is compatible with that than to make a choice in the earlier step and then figure out what later actions that is compatible with. Lin et al.\ study computational limitations of autoregressive models and latent-variable alternatives \cite{lin2021limitations}; Bachmann and Nagarajan distinguish failures of teacher-forced next-token learning from inference-time error accumulation and give a curriculum-sensitive path-star example \cite{pitfallsNT}. Our focus is the sampling complexity created by an explicit persistent plan variable and the problem of learning that variable.

\begin{center}
Can an efficiently samplable solution distribution be \emph{autoregressively cursed}: easy to sample with a retained plan, but hard to match through a stateless next-token interface?
\end{center}

\section{Solution strategies as persistent plans}
A solution strategy provides a natural mechanism for avoiding repeated global computation. Rather than sample $y$ directly through conditionals that depend only on the visible prefix, a model may first sample a latent variable
\[
w\sim P(w\mid x)
\]
and then generate
\[
y_i\sim E(y_i\mid x,w,y_{<i}), \qquad i=1,\ldots,n.
\]
At a high level, $w$ is the solution strategy: it may encode a key concept, selected substructure, decomposition, invariant, scratchpad, sequence of subgoals, compact program, or internal CoT representation. We call it a \emph{plan} for simplicity. Its defining property is computational rather than linguistic: the relevant global information is computed once and remains available during execution.

This view includes modern LRMs. If the model generates a reasoning trace and retains it while producing the final answer, the trace is a persistent state and the system is a planning model in the sense defined below. Conversely, a model that must reconstruct the relevant latent choice independently at every output step is planless, even if each individual next-token computation is powerful. The formal distinction concerns the interface and retained state, not whether the planner and executor have separate parameter sets.

The difficult learning case is when the data contain no $w$. Choosing $w=y$ makes execution trivial but merely moves the original prediction problem into the planner. Choosing the steps of a known optimal algorithm would solve the problem, but presupposes the algorithm we are trying to learn. An \APE{} addresses the intermediate problem: infer from $(x,y)$ a plan that is informative enough for execution but predictable enough from $x$ to be generated at deployment.

\section{Formal setup: planless and planning models}

\subsection{Tasks as distributions over solutions}

Fix a finite alphabet $\Sigma$ (tokens). A \emph{task distribution} is a distribution $\mathcal{D}$ over pairs $(X,Y)$ where $X\in\Sigma^*$ is called a problem instance and $Y\in\Sigma^*$ is a valid solution string (possibly sampled from many valid solutions). Note that we use the terminology of ``problem/solution'' because our examples fall naturally under this terminology, although the results in this paper could apply to more generic tasks. For each problem instance $x$, let $\mathcal{D}(\cdot\mid X=x)$ denote the target conditional distribution over solutions to that problem. We use distributional evaluation because next-token training typically attempts to learn a conditional distribution of solutions given an instance.

\subsection{Planless and planning models}

We model sequence generation as iterative token emission until a designated stop symbol $\Stop$ is produced. In order to formalize the distinction between models that simply generate a next token based on the input and previous tokens and models that have a plan, we define the following:

\begin{definition}[Planless autoregressive model]\label{def:planless-model}
A \emph{planless autoregressive model} over $\Sigma$ is a model specified by a next-token \emph{algorithm}
\[
Q:\Sigma^*\times \Sigma^* \to \Delta(\Sigma\cup\{\Stop\}),
\]
where $\Delta(\cdot)$ denotes probability distributions.
Given input $x\in\Sigma^*$, the model samples $Y_1\sim Q(x,\emptyset)$, then $Y_2\sim Q(x,Y_1)$, $Y_3\sim Q(x,Y_1Y_2)$, etc., stopping when $Y_{m+1}=\Stop$ and outputting $Y_1\cdots Y_m$.
\end{definition}

\begin{definition}[Planning autoregressive model]\label{def:planning-model}
A \emph{planning autoregressive model} is a model specified by a pair $(P,E)$ where $P$ is a planning algorithm
\[
P:\Sigma^* \to \Delta(\mathcal{W})
\]
over a plan space $\mathcal{W}$, and $E$ is a next-token executor
\[
E:\Sigma^*\times \mathcal{W}\times \Sigma^* \to \Delta(\Sigma\cup\{\Stop\}).
\]
On input $x$, the model samples a plan $W\sim P(x)$ and then generates tokens via $E(x,W,\cdot)$ until producing $\Stop$.
\end{definition}

\begin{remark}[Plans as solution strategies]
As mentioned earlier, we use the word \emph{plan} broadly. The variable $W$ is a latent solution strategy: an instance-dependent decomposition, key structural choice, program sketch, or other algorithmic state that makes the remaining output easier to generate. It need not be an ordered action list, a textual chain-of-thought, or an object explicitly present in the training data. We retain the shorter term ``plan'' throughout the formal development.
\end{remark}

\begin{remark}[Statelessness is the key restriction]
The planless interface $Q(x,\text{prefix})$ forbids carrying information between steps except through the generated output itself. A planning model may compute $W$ once and use it (as an internal state) across all subsequent steps. This distinction is intentionally stressed: it isolates the computational effect of ``choosing and remembering a plan'' versus ``re-deriving it from scratch'' or ``operating without any kind of plan.'' One could try to convert a planning model to a planless model by rederiving the plan in every step. However, generating a different plan in every step could result in the model failing to generate a reasonable solution whereas making the plan a deterministic function of the input would tend to reduce the diversity of solutions the model generates. More on such emulations will be discussed in Section \ref{emulation}.
\end{remark}

\begin{remark}[Scratchpads as plans]
A visible scratchpad can be represented in this formalism by taking the scratchpad transcript to be part of the plan variable and letting the executor condition on it when producing the final answer. Conversely, if scratchpad tokens are emitted before the final answer and remain in the context, the model is no longer planless in the strict sense above: the scratchpad is a persistent state. The distinction is not whether the plan is hidden or human-readable, but whether relevant information is computed once and remains available during execution.
\end{remark}

\begin{remark}[Large reasoning models are planning models]
An LRM that generates a chain-of-thought and retains it while producing the answer is a planning model under Definition~\ref{def:planning-model}. A single monolithic network may implement both $P$ and $E$ with shared parameters; the formalism does not require separate neural networks or a textual plan. Consequently, the planless lower bounds below should not be read as lower bounds on such LRMs. The comparison with \APE{}\textsc{s} concerns how the persistent reasoning state is learned: from rewarded or supervised trajectories in many LRM pipelines, versus sample-conditioned plan inference from unannotated input--output pairs in \APE{}\textsc{s}.
\end{remark}

\subsection{Evaluation: cross-entropy and success}

A probabilistic model $M$ induces a conditional distribution $p_M(\cdot\mid x)$ over full outputs by autoregressive sampling. The standard training loss for next-token models corresponds to conditional log loss:

\begin{definition}[Cross-entropy (negative log-likelihood)]
The \emph{cross-entropy} of model $M$ on $\mathcal{D}$ is
\[
\mathrm{CE}_{\mathcal{D}}(M)
:= \E_{(X,Y)\sim \mathcal{D}}\big[-\log p_M(Y\mid X)\big].
\]
\end{definition}

It is often conceptually cleaner to separate irreducible entropy from model mismatch:

\begin{definition}[Excess cross-entropy / KL regret]
Let $H_{\mathcal{D}}(Y\mid X)$ denote the conditional entropy under $\mathcal{D}$.
Then
\[
\mathrm{CE}_{\mathcal{D}}(M) \;=\; H_{\mathcal{D}}(Y\mid X) \;+\; \E_{X}\Big[\KL\big(\mathcal{D}(\cdot\mid X)\,\|\,p_M(\cdot\mid X)\big)\Big].
\]
We call the second term the \emph{excess cross-entropy} (or KL regret).
\end{definition}

Finally, validity is distinct from likelihood:

\begin{definition}[Validity/success probability]
If each instance $x$ has a set of valid solutions $S_x\subseteq \Sigma^*$, the \emph{success probability} of $M$ is
\[
\pp_{(X,\cdot)\sim\mathcal{D}}\big[M(X)\in S_X\big].
\]
\end{definition}

\begin{remark}
A model can have relatively low cross-entropy while still producing invalid samples with substantial probability, because probability mass allocated to invalid outputs is only indirectly penalized (it reduces mass available for valid solutions). On the flip side, if we had a model that had one valid solution to each problem that it always gave, it would have infinite cross-entropy (unless the target distribution had only one solution per problem) despite always producing a valid solution.
\end{remark}

In practice, we most often care about the success probability of a model. However, the standard method of training next-token predictors is to run stochastic gradient descent with the model's negative log-likelihood as the loss function. As such, if the model weights that minimize the cross-entropy of the model on the desired probability distribution have a low success probability, that suggests that a next-token predictor trained on samples from the appropriate probability distribution is unlikely to perform well on this task.

\section{Overview of planless and planning models on a cliquefinding problem}

In order to formally evaluate the effectiveness of planless and planning models, we will consider their performance on a few problems. However, the primary focus will be a cliquefinding problem where we have a graph of size $n$ such that half of its vertices form a clique, and any other pair of its vertices have an edge between them with probability $1/2$. Given such a graph, our goal will be to find a random clique containing $k_1$ vertices in the large planted clique and $k_2$ vertices outside the large clique for some specified $k_1$ and $k_2$. The problem will require that this clique be output by listing its vertices, starting with the ones in the large clique. This problem demonstrates a separation between planning and planless models in the following sense: \begin{enumerate}
\item In order to solve this problem with low excess cross-entropy with a planless model, one would need to be able to find a clique of size $k_2$ among the $\approx n/2^{k_1+1}$ vertices outside the large planted clique that are adjacent to the first $k_1$ vertices. This is conjecturally intractable when $k_1=(1-\Omega(1))\log_2(n)$ and $k_1+k_2=(1+\Omega(1))\log_2(n)$.

\item As long as $k_2=(1-\Omega(1))\log_2(n)$ and $k_1$ is not huge, a planning model can solve this problem by greedily selecting vertices outside of the large clique that are adjacent to all previously selected vertices until it has selected $k_2$ of them, then outputting random vertices in the large planted clique that are adjacent to all of them until it has output $k_1$ of those, and then finally outputting the selected vertices outside the large clique.

\item Furthermore, we believe that an appropriate \APE{} can learn to do this. We expect that it would go through the following steps: \begin{enumerate}
\item The \APE{} is initialized with an abstractor that sets the plan equal to the output with a few of the vertices replaced by blanks.

\item The executor learns to copy nonblank tokens from the plan into its output and replace blanks in the plan with appropriate vertices that are adjacent to all previous vertices in the plan and output.

\item Meanwhile, the planner learns to create a plan in which most of the tokens are appropriate vertices that are adjacent to all previous vertices in the plan and the rest are blanks.

\item So, by the time the abstractor is allowed to change, the main source of loss will be not knowing which of the plausible vertices to put in a given token of the plan or output.

\item The abstractor's loss will combine the negative log probability that the executor produces the sample output given the plan it generates and a penalty term for difficulty of predicting the plan from the input. These will balance in such a way that it will attain lower loss by blanking out its tokens corresponding to vertices in the planted clique. The vertices outside the planted clique will initially be sufficiently constrained that blanking them out will have minimal impact on either term in the loss. So, the abstractor will learn to replace all of the vertices in the planted clique with blanks and the planner will learn to put blanks in the corresponding places in its plan.

\item For every vertex in the planted clique that the abstractor blanks out, the executor will have to guess that vertex. It must be adjacent to all vertices in the plan, so each vertex outside the clique in the plan reduces the negative logprobability that the executor gets it right by about 1. So, after the abstractor starts blanking out enough of the vertices in the planted clique, it will learn not to blank out any of the vertices outside the planted clique.

\item So, eventually the abstractor will learn to blank out all of the vertices in the planted clique and none of the vertices outside of it. In order to predict it, the planner will learn to output $k_1$ blanks followed by a series of $k_2$ random vertices outside the planted clique that are adjacent to all of the previous vertices. Given such a plan, the executor will output $k_1$ vertices in the planted clique that are adjacent to all of the vertices in the plan followed by the vertices in the plan. At this point, the models will solve the problem nearly perfectly.
\end{enumerate}

\item We also prove that an APE system can learn to solve this problem under some simplifying assumptions. The training process goes essentially as predicted in (3) if we do the following: \begin{enumerate}
\item We simplify our models as much as possible in order to make it easier to specify exactly how they will behave. This means giving them a single layer and only 1 or 2 induction heads. This also requires giving any vertex in the model's inputs a list of its neighbors in its encoding in order to make it possible for models this simple to solve the problem.

\item We use gradient flow instead of SGD so that the models will be symmetrical between different vertices inside or outside the planted clique and so that all of our statements about the models do not have to be probabilistic in nature.

\item For every attention head, we either initialize its key and query matrices to $0$ so that they will stay $0$ permanently or initialize them in such a way as to focus attention on one token to such a high degree that they will not change significantly in a  relevant timeframe.

\end{enumerate}

\end{enumerate}

\section{Planning versus planless generation: initial separations}\label{sec:initial-separations}

\subsection{The shopping problem separation}

We now show that a persistent planning state can change the computational difficulty of autoregressive generation. As a first example, consider the problem of shopping for ingredients that can be used to cook a dish. Intuitively, this seems like a situation where it would be a good idea to decide what recipe to make first rather than selecting ingredients and then trying to figure out what to do with them. In order to formalize that, imagine that there are $n$ recipes, each requiring exactly $k$ ingredients from a collection of $m$ possible ingredients. A valid output is any length-$k$ ingredient list matching some recipe.

A planning model can sample a recipe index as the plan, then output its ingredients.
A planless model that tries to sample from a broad distribution over recipes must repeatedly search the list of recipes for one that uses the ingredients that have already been selected; in regimes where $n\ll {m\choose k}$, the consistent set collapses quickly, making later steps require $\Omega(n)$ checking unless the model implicitly commits to a small subset early. More formally, we have the following:

\begin{theorem}
Let $k=\omega(1)$ and
$n>m=\omega(k^2)$ such that $nk=o\left({m\choose k-1}\right)$. Now, consider an instance of the shopping problem where a collection of $n$ distinct size-$k$ subsets of $[m]$ is selected uniformly at random from the set of all such collections to serve as the recipe list. We will consider the desired output probability distribution to be the uniform distribution over all lists of $k$ ingredients that allow us to make one of the recipes. Then the following hold for models given these recipes in a random order with each recipe having its ingredients listed in a random order as input:
\begin{enumerate}
\item There exists a planning model such that its planning and next-step algorithms both run in $O(k)$ time and this algorithm finds a random solution to the instance of the shopping problem it is given.
\item Every planless model with a next-step algorithm that runs in $o(n)$ time has $\omega(1)$ excess cross-entropy on this problem.
\item Choose increasing $T$ such that $T=o(n/m)$. Every planless model $M$ with a next-step algorithm that runs in time at most $T$ and has an excess cross-entropy on this problem that is within $o(1)$ of the minimum excess cross-entropy attainable by any planless algorithm with stepwise runtime at most $T$ fails to output a legal solution to this problem with probability $1-o(1)$.
\end{enumerate}
\end{theorem}

\begin{proof}
We can solve this problem with a planning model by choosing a recipe at random as a plan, and then picking a random ingredient of that recipe that has not already been chosen at each step. This finds a random solution to the problem it was given and carries out each step in $O(k)$ time as desired.

Now, consider trying to solve this problem with a planless model $M$. The cross-entropy of $M$ on the target output distribution is equal to the sum over all steps of the model's expected cross-entropy on the next token of the target distribution conditioned on the previous tokens being the first part of a random valid solution. On the last step, with high probability there is only one recipe that uses all of the ingredients that have already been selected, and it is equally likely to be anywhere in the list. As such, a next-step algorithm that runs in $o(n)$ time will fail to find it with high probability. That in turn means that it fails to output the correct final ingredient with probability $1-o(1)$, and thus that it has $\omega(1)$ excess cross-entropy on this step. Therefore, all such planless algorithms have $\omega(1)$ excess cross-entropy on the probability distribution of valid solutions.

Next, consider $M$ and $T$ satisfying the conditions of the third bullet. Also, let $i$ be the largest integer such that the expected number of recipes containing all ingredients in a random set of size $i$ is at least $\min(m,\sqrt{n/mT})$. This is defined because the number of recipes containing all ingredients in the empty set is $n>m$. The algorithm that just outputs a random ingredient in each step is a planless algorithm such that the first $i$ tokens of its output have $o(1)$ excess cross-entropy on the first $i$ tokens of the output to this problem, and its next-step algorithm runs in $O(1)$ time. So, the first $i$ tokens of $M$'s output must also have $o(1)$ excess cross-entropy on the first $i$ tokens of the output to this problem. That in turn means that the probability distribution of the first $i$ tokens output by $M$ must be within a total variation distance of $o(1)$ of the probability distribution of a random list of $i$ ingredients. By the definition of $i$, the expected number of recipes that use any given $i+1$ distinct ingredients picked at random is less than $\sqrt{n/mT}$, so the expected number of recipes that use any given $i$ distinct ingredients picked at random is at most $m\cdot\sqrt{n/mT}=\sqrt{mn/T}$. That means that any algorithm running in time $T$ must fail to find any of these recipes with probability at least $1-O((T/n)\sqrt{mn/T})=1-O(\sqrt{mT/n})=1-o(1)$. Also, if $i\le k-3$ then the expected number of recipes containing a random set of $i+3$ ingredients is at most $m(k/m)^2=k^2/m=o(1)$. So, if the next-step algorithm fails to find a recipe containing the first $i$ ingredients in steps $i+1$, $i+2$ or $i+3$ it will not be able to do better than outputting random ingredients it has not already output in these steps, which will result in its first $i+3$ ingredients not being contained in any recipe with probability $1-o(1)$. On the other hand, if $i>k-3$ then that also means that the algorithm will fail to output a valid ingredient list with high probability unless it finds a recipe using the ingredients it has already output in steps $i+1$ to $k$, which it will probably not do. So, either way, $M$ fails to output a legal solution to the problem with probability $1-o(1)$.
\end{proof}

\subsection{Plan simulation and the cost of recomputing plans}\label{emulation}
As mentioned earlier, a planless interface is not absolutely unable to reproduce the output of a planning model once the planning procedure is already known. One can fix the planner's randomness and rerun it from scratch before each output token, thereby reconstructing the same latent state without storing it. This could be a useful emulation, but it is not an equivalence between the two interfaces. It gives up three properties:
\begin{enumerate}
\item \textbf{Efficiency.} The global plan is recomputed at every step rather than once. The theorem below shows that the resulting output-length-factor overhead can be unavoidable and asymptotically tight.
\item \textbf{Distributional diversity.} Fixing the planning randomness selects one plan per input and removes the part of the target distribution arising from alternative plans. When a plan determines a solution, repeated runs return the same valid solution. Such a model may have high validity while having poor---and in the fully deterministic case infinite---cross-entropy on a target distribution that assigns mass to many solutions.
\item \textbf{Plan learning.} The conversion starts from an already available planning algorithm $(P,E)$, or from equivalent plan supervision. It does not explain how $P$ is learned when the data contain only $(x,y)$ pairs. In that sample-only regime, one returns to the problem addressed by the abstractor in \APE{}.
\end{enumerate}
A little more formally, the emulation is defined as follows.

\begin{definition}
Given a planning model $(P,E)$ and an arbitrary string $r$, let $P^*_r$ be the algorithm that derandomizes $P$ by replacing its source of randomness with the string $r$, so that it always returns the same output on any given input. Now, let the converted planning model $\overline{(P_r,E)}$ be the model that takes an input $x$ and then generates an output $Y_1,\ldots,Y_m$ by setting $Y_1=E(x,P^*_r(x),\emptyset)$, $Y_2=E(x,P^*_r(x),Y_1)$ and so on.
\end{definition}

This essentially converts the original planning model into a planless model.\footnote{Strictly speaking, the fact that this requires a random string of asymptotically increasing or infinite length disqualifies it from being an algorithm. However, one could likely reduce the number of random bits needed to a small amount by appropriate application of pseudorandomness and adding that many random bits to the model would not be a serious constraint in practice.} Clearly on any class of problem where we have some criterion for a correct solution, the expectation over $r$ of the success probability of $\overline{(P_r,E)}$ on problems in this class is the same as the success probability of $(P,E)$ on problems in this class. However, $\overline{(P_r,E)}$ could easily be significantly slower due to it needing to reconstruct its plan in every step, and this is unavoidable in the sense that we can construct problems where a planless algorithm would have to reconstruct a plan in every step in order to succeed. More formally, we have the following:

\begin{theorem}[Overhead of stepwise plan recomputation (template)]\label{thm:plan-recomputation}
Let $T=\omega(1)$ and $k>2\log(T)$. Then there exists a family of problems with solution length $k$ such that:
\begin{enumerate}
\item There is a planning algorithm that (i) computes a plan once in $O(T)$ time/queries and (ii) executes the plan in an additional $O(k)$ time.
\item Any planless algorithm that outputs a valid solution with probability $\ge 2/3$ must use $\Omega(kT)$ expected time/queries.
\end{enumerate}
\end{theorem}

\begin{proof}
Our problem will consist of finding a path from a designated starting point to a designated end point on a directed graph. In our graph, the starting vertex will be the root of a binary tree of depth $k-1$ with all edges pointing away from the root. One leaf of this tree will have an edge to the target vertex, while all other leaves will have outdegree $0$. Finally, there will be $T-1$ additional vertices with indegree $0$ and an edge from each of them to the target vertex. Our algorithms will be evaluated in a directed version of the graph oracle model (see next section for a formal definition) where we can query whether there is an edge from a given vertex to a given vertex, the indegree of a vertex, the outdegree of a vertex, and the $i$th neighbor of a given vertex in either direction.

Our planning algorithm will simply go through all vertices with an edge to the target vertex in order to find the one with nonzero indegree and then go backwards from there to find the path from the starting vertex. It takes $O(T)$ time to go through all of the neighbors of the target vertex and check their indegrees, $O(k)$ time to find the vertex with an edge to the current vertex repeatedly until one gets to the starting vertex, and $O(k)$ time to list those vertices again in forward order, so this algorithm performs as specified.

Now, consider a planless algorithm attempting to solve this problem. There is only $1$ right solution, so if it solves it successfully with probability at least $2/3$ it must be the case that given the first $i$ steps in the correct solution it finds the $(i+1)$th step with probability at least $2/3$. At every step except the final one, there are two edges from the current vertex and only one of them leads to the target vertex. The only thing breaking the symmetry between them is that one of the $2^{k-i-2}$ leaves descended from the correct next vertex has an edge leading onwards. In order to find that edge, one must either query the one of the leaves it goes from or query a neighbor of the target vertex and get that leaf rather than one of its other $T-1$ neighbors, and there is no way to distinguish the relevant vertex from any of the other leaves or vertices adjacent to the target until one makes that query. As such, determining the correct next vertex with probability $1/2+\Omega(1)$ requires $\Omega(\min(2^{k-i},T))$ queries. Since $k>2\log(T)$, the $T$ term will dominate this expression for at least the first half of the process. So, any planless algorithm that succeeds at finding the path with probability at least $2/3$ must make $\Omega(kT)$ queries in total.
\end{proof}

\begin{remark}[What the recomputation theorem establishes]
This theorem isolates the first of the three losses above. It does not claim that planning is always necessary for correctness: an already known planning algorithm can be simulated through a stateless interface. It shows instead that the simulation can destroy the computational advantage of computing the plan once. The diversity and learning losses are logically separate: fixing the plan can prevent distribution matching, and the conversion assumes rather than learns the planning mechanism.
\end{remark}

The loss of plan-level randomness is particularly important when the model's output must be sufficiently diverse or unpredictable. The obvious instance of this is in cryptographic tasks. Many cryptographic requirements explicitly demand unpredictability to an adversary, so any deterministic ``recomputable plan'' may be exploitable. For example, producing a digital signature typically requires secret-key material or randomness not inferable from the public transcript; a planless model that only conditions on the public input cannot reproduce the required hidden information unless it stores a private state, has computational advantages over the adversary, or has input or parameters that the adversary does not know. One could try to work around that by giving every copy of a model that is supposed to handle cryptographic tasks a different random seed, but that could be tricky to implement and still potentially runs into problems if one needs to use the same model for the same cryptographic task multiple times. This illustrates a broader point: the need for planning-like hidden state can be intrinsic when the task requires outputs that are hard to predict from the public input.

\section{A query-complexity separation: Tangled-front and Manhattan-skydive graphs}\label{sec:manhattan}
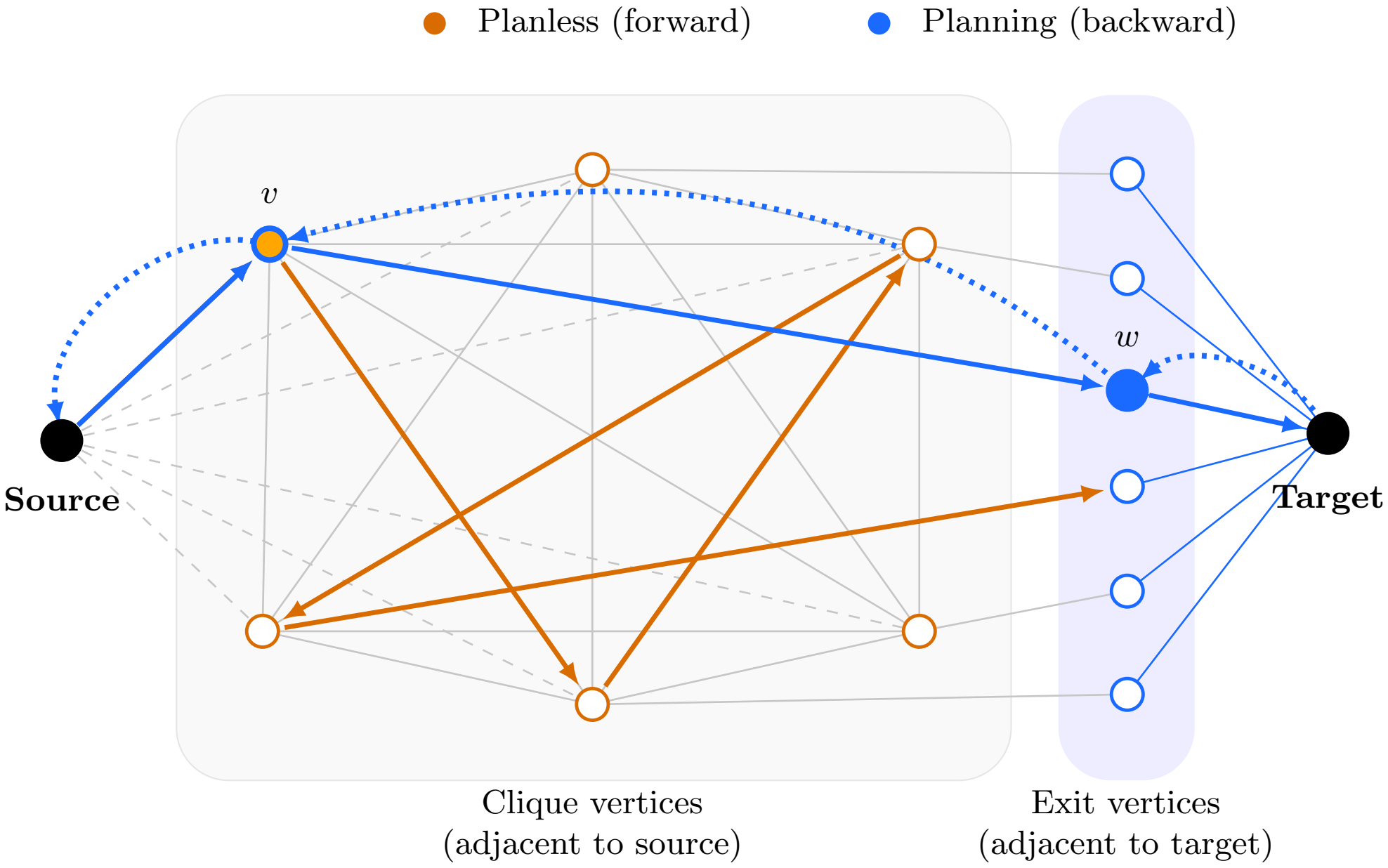
\begin{figure}[t]
\centering
\begin{tikzpicture}[x=0.0135cm, y=-0.0135cm, font=\footnotesize,
    clq/.style={circle, draw=orange!85!black, fill=white, line width=0.9pt, minimum size=8.5pt, inner sep=0pt},
    ext/.style={circle, draw=blue!65!cyan!90, fill=white, line width=0.9pt, minimum size=8.5pt, inner sep=0pt},
    end/.style={circle, fill=black, minimum size=11.5pt, inner sep=0pt},
    pl/.style={-{Latex[length=2.2mm,width=1.7mm]}, orange!85!black, line width=1.3pt, shorten <=6pt, shorten >=6pt},
    bl/.style={-{Latex[length=2.2mm,width=1.7mm]}, blue!65!cyan!90, line width=1.3pt, shorten <=6pt, shorten >=6pt},
    gr/.style={gray!45, line width=0.5pt},
  ]
  \fill[rounded corners=14pt, gray!5, draw=gray!20] (150,80) rectangle (732,558);
  \fill[rounded corners=14pt, blue!7] (765,80) rectangle (860,558);
  \node[align=center] at (440,590) {Clique vertices\\ (adjacent to source)};
  \node[align=center] at (812,590) {Exit vertices\\ (adjacent to target)};
  \fill[orange!85!black] (330,30) circle (3pt); \node[anchor=west] at (350,30) {Planless (forward)};
  \fill[blue!65!cyan!90] (640,30) circle (3pt); \node[anchor=west] at (660,30) {Planning (backward)};
  \coordinate (S) at (70,321); \coordinate (T) at (953,316);
  \coordinate (v) at (215,184); \coordinate (c1) at (440,132); \coordinate (c2) at (668,184);
  \coordinate (c3) at (668,454); \coordinate (c4) at (440,505); \coordinate (c5) at (210,454);
  \coordinate (e1) at (813,135); \coordinate (e2) at (813,208); \coordinate (w) at (813,286);
  \coordinate (e4) at (813,353); \coordinate (e5) at (813,426); \coordinate (e6) at (813,498);
  \foreach \a/\b in {v/c1,v/c2,v/c3,v/c4,v/c5,c1/c2,c1/c3,c1/c4,c1/c5,c2/c3,c2/c4,c2/c5,c3/c4,c3/c5,c4/c5}
    \draw[gr] (\a) -- (\b);
  \foreach \a in {c1,c2,c3,c4,c5} \draw[gr, dashed] (S) -- (\a);
  \draw[gr] (c1) -- (e1); \draw[gr] (c2) -- (e2); \draw[gr] (c3) -- (e5); \draw[gr] (c4) -- (e6);
  \foreach \e in {e1,e2,w,e4,e5,e6} \draw[blue!65!cyan!90, line width=0.5pt] (\e) -- (T);
  \draw[pl] (S) -- (v); \draw[pl] (v) -- (c4); \draw[pl] (c4) -- (c2); \draw[pl] (c2) -- (c5); \draw[pl] (c5) -- (e4);
  \draw[bl] (S) -- (v); \draw[bl] (v) -- (w); \draw[bl] (w) -- (T);
  \draw[bl, dotted, line width=1.5pt, shorten <=4pt, shorten >=4pt] (w) to[out=140, in=15] (v);
  \draw[bl, dotted, line width=1.5pt, shorten <=4pt, shorten >=4pt] (v) to[out=170, in=100] (S);
  \draw[bl, dotted, line width=1.5pt, shorten <=4pt, shorten >=4pt] (T) to[out=120, in=40] (w);
  \foreach \c in {c1,c2,c3,c4,c5} \node[clq] at (\c) {};
  \foreach \e in {e1,e2,e4,e5,e6} \node[ext] at (\e) {};
  \node[clq, fill=orange!70!yellow, draw=blue!65!cyan!90, line width=1.5pt] at (v) {};
  \node[circle, fill=blue!65!cyan!90, minimum size=11.5pt, inner sep=0pt] at (w) {};
  \node[end] at (S) {}; \node[end] at (T) {};
  \node[font=\footnotesize\bfseries] at (70,362) {Source}; \node[font=\footnotesize\bfseries] at (953,362) {Target};
  \node[font=\footnotesize\bfseries] at (215,150) {$v$}; \node[font=\footnotesize\bfseries] at (813,250) {$w$};
\end{tikzpicture}
\caption{A tangled-front graph. Every shortest path goes from the source through a clique vertex $v$ and its exit vertex $w$ to the target. A planless model (orange) generates the path forward, choosing the clique vertex first, and must then find the exit vertex adjacent to it among the $n/2$ exit vertices. A planning model (blue) first chooses an exit vertex $w$ (backward from the target) and then the clique vertex $v$ adjacent to it.}
\label{fig:tangled-front}
\end{figure}

Consider a graph with a source and target vertex and two components in between. The first component is a clique of $n/2$ vertices, with the source vertex connected to each vertex of that clique. Each vertex of the clique is then connected to a single external vertex called an exit vertex, with $n/2$ such exit vertices forming the second component. Finally each exit-vertex is connected to the target vertex. The task data consists of the graph with source/target vertices and a random vertex labeling as input, and a shortest path from the source vertex to the target vertex as output. We call this graph a {\bf tangled-front graph} (Figure~\ref{fig:tangled-front}) and associate to it the task of generating a shortest path at random.

Next we will define another variant of such a graph, which creates the same type of difficulty for planless models. The general intuition is as follows. A planless model must choose the clique vertex in the path first, at which point it will be hard to identify the exit vertex that is adjacent to it. So, planless models that do not have the computational resources to go through the entire list of exit vertices will tend to fail at this task. On the other hand, a planning model that first randomly selects an exit vertex that it should aim for, and then finds the clique vertex that is adjacent to that planned exit vertex will be able to generate shortest paths more efficiently. We next define the variant used for the formalization of that argument (the reason for working with the latter version is essentially arbitrary).

\begin{definition}[Manhattan skydive graphs]
Fix $N\ge 3$. Let the vertex set be
\[
V=\{s\}\cup ([N]\times[N]),
\]
where $s$ is a designated start vertex and let $t\in [N]\times[N]$ be designated the target vertex.

Edges are:
\begin{itemize}
\item (\textbf{Row/column adjacency}) For grid vertices $u=(i,j)$ and $v=(i',j')$, include $\{u,v\}$ iff $i=i'$ or $j=j'$.
\item (\textbf{Skydive start}) Connect $s$ to every grid vertex except $t$ and the neighbors of $t$ (i.e., the vertices sharing $t$'s row or column).
\end{itemize}
When we provide this graph to an algorithm, we will randomly relabel its vertices and provide all adjacency lists in random orders.
\end{definition}

\paragraph{Shortest paths.}
Because $s$ is not adjacent to $t$ or to any neighbor of $t$, every $s\to t$ path has length at least $3$. There are many shortest paths of length $3$:
\[
s \to v_1 \to v_2 \to t
\]
where $v_1$ is a neighbor of $s$ and $v_2$ is either the grid vertex in $v_1$'s row and $t$'s column or the grid vertex in $v_1$'s column and $t$'s row. As such, there are exactly $2(N-1)^2$ shortest paths and the first hop $v_1$ is uniform over the $(N-1)^2$ vertices not in $t$'s row/column.

It is fairly easy to find a random minimum-length path from $s$ to $t$ if we have time to read through the entire list of edges in this graph. However, doing that takes $\Omega(N^3)$ time, which could be a problem. If we do not want to spend that much time, the details of how we are getting information about the graph become important. For the moment, we will imagine that we have the ability to efficiently check if two given vertices are adjacent and to look at a vertex's list of neighbors. A little more formally, we will use the following model:

\begin{definition}[Graph oracle model]
An algorithm may query:
\begin{itemize}
\item $\textsf{AreAdjacent}(u,v)\in\{0,1\}$: adjacency,
\item $\textsf{Deg}(u)\in\mathbb{N}$: degree,
\item $\textsf{Neighbor}(u,i)$ or $\textsf{RandNeighbor}(u)$: the $i$th (or a random) neighbor of $u$.
\end{itemize}
We measure efficiency by counting oracle queries (and/or total time).
\end{definition}

Note that this tells us how long computations would take if we have the graph's adjacency matrix and every vertex's list of neighbors in memory and it takes constant time to check any entry but it can also apply in cases where the graph is too big to store its full list of edges and vertices.

\subsection{A constant-query planning sampler}
\begin{proposition}\label{skydiveGraphAlg}[Planning model samples a uniform shortest path in $O(1)$ queries]
Under the graph oracle model, there is a planning model that samples a uniformly random shortest path from $s$ to $t$ in $O(1)$ expected oracle queries.
\end{proposition}

\begin{algorithm}[h]
\caption{Planning sampler for Manhattan skydive}
\begin{algorithmic}[1]
\State \textbf{Input:} oracle access to $G$, start $s$, target $t$
\State Sample $v_2 \gets \textsf{RandNeighbor}(t)$ \Comment{$v_2$ is a random neighbor of $t$}
\Repeat
    \State $v_1 \gets \textsf{RandNeighbor}(v_2)$
\Until{$\textsf{AreAdjacent}(s,v_1)$} \Comment{equivalently: $v_1$ not adjacent to $t$}
\State \textbf{Output:} $(s,v_1,v_2,t)$
\end{algorithmic}
\end{algorithm}

\paragraph{Why this is $O(1)$:}
For fixed $v_2$, a constant fraction of neighbors of $v_2$ are not adjacent to $t$, so each sample succeeds with constant probability. \qed

\subsection{Why planless next-step generation struggles}

While planning models can find a shortest path in $O(1)$ expected queries, planless models have a much harder time. After choosing the first hop $v_1$, the model must identify a suitable $v_2$ adjacent to both $v_1$ and $t$. For any $v_1$, there are \emph{exactly two} such candidates, hidden among $\Theta(N)$ neighbors of $v_1$ and $\Theta(N)$ neighbors of $t$, presented in a random order. As a result, a planless model needs $\Omega(N)$ oracle queries in order to find a suitable vertex.

\begin{lemma}[Intersection-finding requires $\Omega(N)$ probes]
Fix $N$ and a Manhattan skydive instance with randomized labeling and random neighbor order. Condition on a random first-hop vertex $v_1$ not in $t$'s row/column. Under the graph oracle model, an algorithm that can make at most $T$ oracle queries has at most a $(T+1)/(N-1)$ probability of finding a vertex that is adjacent to both $v_1$ and $t$.
\end{lemma}

\begin{proof}
The only ways for the algorithm to find the label of a vertex other than $s$, $t$, or $v_1$ are for it to query a neighbor of a vertex, or to blindly pick a valid label. There are exactly two vertices that are adjacent to both $v_1$ and $t$, every vertex in the graph has at least $2(N-1)$ neighbors, and there are $N^2-2$ labels of vertices other than $s$, $t$, and $v_1$. The algorithm has no way to determine where in the list of neighbors a suitable vertex is other than ruling out places it has already checked, and likewise every label of a vertex it has not done anything with is equally likely to be right. So, its probability of finding a suitable vertex in $T$ queries is at most $(T+1)\cdot 2/2(N-1)=(T+1)/(N-1)$.
\end{proof}

This lemma directly implies that any planless model with a $o(N)$ per-step query budget cannot identify a valid $v_2$ with nonvanishing probability \emph{after} it has committed to a randomly selected $v_1$.

\begin{theorem}[Planless lower bound for Manhattan skydive (query-budget form)]
Consider the distribution $\mathcal{D}_N$ that samples a Manhattan skydive graph of parameter $N$ with random labeling and then samples a uniformly random shortest path from $s$ to $t$. Then the following hold for models attempting to find shortest paths in these graphs under the graph oracle model:
\begin{enumerate}
\item There exists a planning model that makes $O(1)$ expected oracle queries and finds a random shortest path.
\item Every planless model that makes $o(N)$ expected oracle queries per step has $\omega(1)$ excess cross-entropy on this problem.
\item \edit{Let $T=o(N)$} and let $M$ be a planless model that makes at most $T$ oracle queries in each step such that $M$'s excess cross-entropy on this problem is within $o(1)$ of the minimum excess cross-entropy attainable by any planless model that makes at most $T$ oracle queries in each step. Then $M$ fails to output a valid minimum-length path from $s$ to $t$ with probability $1-o(1)$.
\end{enumerate}
\end{theorem}

\begin{proof}
Part $1$ of this theorem is just Proposition \ref{skydiveGraphAlg}. For part $2$, we recall that any planless model's excess cross-entropy on this problem is the sum over all steps of the excess cross-entropy of its output in that step conditioned on all previous output tokens being drawn from the probability distribution given by $\mathcal{D}_N$. By the previous lemma, given a random instance of this problem and a random $v_1$ adjacent to $s$, the model cannot find a vertex adjacent to $v_1$ and \edit{$t$} in $o(N)$ queries with nonvanishing probability. That means that it has $\omega(1)$ excess cross-entropy in the second step, and thus $\omega(1)$ excess cross-entropy overall.

Now, consider $T$ and $M$ as specified by the third part of the statement. If $T<1$ then $M$ is not allowed to make any queries, so the best it can do is pick two random vertices that are not $s$ or $t$, which results in it failing to find a minimum-length path from $s$ to $t$ with probability $1-o(1)$. If $T\ge 1$, let $M'$ be the algorithm that returns a random neighbor of $s$ in its first step and does the same thing as $M$ in its second step. This still makes at most $T$ oracle queries in each step, it has $0$ excess cross-entropy in the first step, and it has the same excess cross-entropy as $M$ in the second step when we condition on the first vertex being drawn from the probability distribution given by $\mathcal{D}_N$. As such, the fact that $M$ has excess cross-entropy at most $o(1)$ greater than the excess cross-entropy of $M'$ implies that $M$ must have $o(1)$ excess cross-entropy in its first step. That in turn means that the probability distribution of the first vertex returned by $M$ must be within $o(1)$ total variation distance of the uniform distribution of vertices adjacent to $s$. So, the probability distribution of the output of $M$ must be within $o(1)$ total variation distance of the probability distribution of the output of $M'$. However, by the previous lemma and the assumption that \edit{$T=o(N)$}, $M'$ fails to find a vertex that is adjacent to the first vertex it output and $t$ in the second step with probability $1-o(1)$. Therefore, $M$ also fails to find a valid shortest path with probability $1-o(1)$ as desired.
\end{proof}

\begin{remark}[Cross-entropy consequences]
Because $\mathcal{D}_N(\cdot\mid X)$ is uniform over $2(N-1)^2$ shortest paths, its conditional entropy is $H(Y\mid X)=\log(2(N-1)^2)$. A planning model can achieve \emph{zero excess cross-entropy} (KL regret $=0$) by sampling exactly from $\mathcal{D}_N(\cdot\mid X)$. The theorem implies that planless models with $T=o(N)$ incur nontrivial KL regret (hence excess cross-entropy bounded away from $0$).
\end{remark}

\begin{remark}[Transformers with tools and memory]
A transformer that can issue oracle/tool calls and retain their transcripts across the whole generation process can simulate planning behavior by storing the plan (or the discovered $v_2$) in its context. A setup that \emph{resets} scratch state between steps is a planless model and inherits the above limitations.
\end{remark}

\section{A provable planning--planless separation on the mixed-clique task}\label{sec:mixed-clique}
The preceding results impose explicit per-step time or query limits. Next, we ask if there is at least some polynomial-time planless model that efficiently samples from every distribution that it is possible to sample efficiently. The mixed-clique construction gives a conditional negative answer for every randomized polynomial-time planless model. Its efficient planning algorithm is driven by a compact solution strategy that Section~\ref{sec:ape-mixed-clique} (and the associated appendix) will show can be learned by an \APE{} under stylized assumptions. The construction uses planted clique; related one-way search problems may yield analogous output-order separations. We begin with the average-case hardness assumption needed by the reduction. Several standard planted-clique formulations are known to be equivalent \cite{hirahara2024planted}.

\begin{conjecture}[Planted Clique Conjecture]
Let $\alpha\in (0,1/2)$ and $c>0$ be constants, $k=n^{1/2-\alpha}$, and $G$ be a graph on $n$ vertices made by selecting a random set of $k$ vertices, putting edges between all of the selected vertices, and having an edge between each other pair of vertices with probability $1/2$. Then every randomized polynomial-time algorithm fails to find the planted clique with probability at least $1-n^{-c}$ for sufficiently large values of $n$.
\end{conjecture}
However, that is not quite what we will need; instead we will use the following:

\begin{conjecture}[Small Planted Clique Conjecture]
Let $c,c'>0$ be constants, $k=2\log_2(n)-2\log_2(\log_2(n))-c'$ and $G$ be a graph on $n$ vertices made by selecting a random set of $k$ vertices, putting edges between all of the selected vertices, and having an edge between each other pair of vertices with probability $1/2$. Then every randomized polynomial-time algorithm fails to find a clique of size $k$ with probability at least $1-n^{-c}$ for sufficiently large values of $n$.
\end{conjecture}

This is implied by the first version. \edit{We include the reduction for completeness, although the equivalence literature provides a more systematic treatment.}

\begin{theorem}
If the planted clique conjecture is true, then so is the Small Planted Clique conjecture.
\end{theorem}

\begin{proof}
Assume that the Small Planted Clique Conjecture is false, and let $B$ be a polynomial-time algorithm that succeeds in finding a clique of size $k=2\log_2(n)-2\log_2(\log_2(n))-c'$ in a graph constructed as specified in said conjecture with probability greater than $n^{-c}$. Next, observe that the expected number of cliques of size $k$ in such a graph is
\begin{align*}
&\sum_{i=0}^k{k\choose i}{n-k\choose k-i}2^{-k(k-1)/2+i(i-1)/2}\\
&\le \sum_{i=0}^k 2^k \frac{n^{k-i}}{(k-i)!}2^{-k(k-1)/2+i(i-1)/2}\\
&\le (k+1)\max(2^kn^k2^{-k(k-1)/2}/k!,2^k)\\
&\le (k+1)\max(2^kn^k2^{-k(k-1)/2}/(k/e)^k,2^k)\\
&=(k+1)\max\left(\left(\frac{2en}{k2^{(k-1)/2}}\right)^k,2^k\right)\\
&=(k+1)\max\left(\left(\frac{2en}{k(n/\log_2(n))2^{-(c'+1)/2}}\right)^k,2^k\right)\\
&=(k+1)\max\left(\left(\frac{2e\log_2(n)}{k2^{-(c'+1)/2}}\right)^k,2^k\right)\\
&\le (k+1)\max\left(\left(\frac{2e\log_2(n)}{k2^{-(c'+1)/2}}\right)^{2\log_2(n)},n^2\right)\\
&= (k+1)\max\left(\left(\frac{e(1+o(1))}{2^{-(c'+1)/2}}\right)^{2\log_2(n)},n^2\right)\\
&=o(n^{c'+4}).
\end{align*}
That in turn means that the expected number of size-$k$ cliques in the graph conditioned on it finding one is $o(n^{c+c'+4})$. Every such clique is equally likely to be the planted one, so $B$ finds the planted clique with probability $\omega(n^{-2c-c'-4})$.

Now, let $G$ be a graph of size $n$ generated by selecting a random set of $\sqrt[3]{n}$ vertices, $S$, putting edges between all of them, and having an edge between each other pair of vertices with probability $1/2$. Next, let $n'=(4/3)n^{2/3}\log_2(n)$ and $G'$ be the subgraph of $G$ induced by a random set of $n'$ vertices. The expected size of $S\cap G'$ is $(4/3)\log_2(n)=2\log_2(n')-O(\log\log(n))$. As such, if we define $k'=2\log_2(n')-2\log_2(\log_2(n'))-c'$ then $\mathbb{P}[|S\cap G'|=k']=\Omega(1/\sqrt{\log(n)})$. Furthermore, conditioned on the event that $|S\cap G'|=k'$, the probability distribution of $G'$ is exactly the probability distribution of the graph in the Small Planted Clique Conjecture. So, with probability $n^{-O(1)}$, $|S\cap G'|=k'$ and $B$ returns $S\cap G'$ when it is run on $G'$. Every vertex in $S$ is adjacent to every vertex in $S\cap G'$, and conditioned on any $G'$ for which $|S\cap G'|=k'$, each vertex not in $S$ or $G'$ is nonadjacent to at least one vertex in $S\cap G'$ with probability $1-o(1/n)$. As such, running $B$ on $G'$ and then returning its output plus all vertices in $G\backslash G'$ adjacent to its output finds $S$ with inverse-polynomial probability. Thus, we would conclude that the Planted Clique Conjecture is also false.
\end{proof}

\subsection{Definition and planning separation} \label{subsec:mixed-clique1}

\begin{definition}[Mixed-clique task]\label{def:mixed-clique}
Given a graph $G$, a designated vertex set $T\subseteq V(G)$, and integers $k_1,k_2$, a $(k_1,k_2)$ \emph{mixed-clique} is a clique containing exactly $k_1$ vertices in $T$ and $k_2$ vertices in $V(G)\setminus T$. A valid ordered output lists the $T$-vertices first and the outside vertices second. A mixed-clique task distribution specifies a distribution over $(G,T)$ and a conditional distribution over such ordered outputs.
\end{definition}

The output order is essential. A planning model can first choose the outside portion of the mixed-clique, retain it as a plan, and then emit compatible vertices from $T$ before revealing the planned outside vertices. A planless model must emit the $T$-prefix without retaining that future choice. Conditioned on a typical prefix, finding a compatible outside completion becomes a planted-clique search problem. We plant one valid mixed-clique to ensure feasibility and to simplify the distributional calculations.

\begin{theorem}[Mixed-clique separation]\label{cliqueTheorem}
Let $k=(2/3)\log_2(n)-(2/3)\log_2(\log_2(n))-10$ Draw a graph $G$ and designated set $T$ as follows. Let $|T|=n/2$, choose a uniformly random set $S$ containing $k$ vertices in $T$ and $k$ vertices in $V(G)\setminus T$, connect every pair of vertices in $S$ and every pair of vertices in $T$, and include every other edge independently with probability $1/2$. The input is $(G,T)$, and the target is the induced conditional distribution over ordered $(k,k)$ mixed-cliques, with the $T$-vertices listed first. Here ``efficient'' means randomized polynomial time in $n$.

If the Planted Clique Conjecture holds, then:
\begin{enumerate}
\item There is an efficient planning model with $o(1)$ excess cross-entropy that outputs a valid mixed-clique with probability $1-n^{-\omega(1)}$. Its plan is a greedily sampled size-$k$ clique in $G\setminus T$; the executor first samples $k$ compatible vertices in $T$ and then emits the planned outside clique.
\item Every efficient planless model has $\omega(\log n)$ excess cross-entropy on the mixed-clique task.
\item Every efficient planless model whose excess cross-entropy is within $o(1)$ of the best attainable by a planless model with an equal or smaller worst-case per step runtime fails to output a valid mixed-clique with probability $1-o(1)$.
\end{enumerate}
\end{theorem}

\begin{proof}
In order to prove that the specified planning model outputs a valid mixed-clique with suitably high probability, let $T_i$ be the set of vertices in $T$ that are adjacent to all of the first $i$ vertices the algorithm selects for its plan, and $V_i$ be the set of vertices in $G\backslash T$ that are adjacent to all of the first $i$ vertices the algorithm selects for its plan. For fixed values of $|T_i|$ and $|V_i|$, the probabilities that $|T_{i+1}|\le (2/5)|T_i|$ or $|V_{i+1}|\le (2/5)|V_i|$ are exponentially small in $|T_i|$ and $|V_i|$, respectively. Also, for all sufficiently large $n$ if this never happens then it will be the case that $|T_i|,|V_i|\ge\sqrt[9]{n}$ for all $i$. So, with probability $1-n^{-\omega(1)}$ this never happens, which ensures that the algorithm outputs a valid mixed-clique.

Next, let $(G,(v_1,\ldots,v_{2k}))$ be a random input/output pair for this problem with the vertices reordered so that the ones in $G\backslash T$ are listed first, and redefine $T_i$ and $V_i$ to consist of vertices adjacent to $v_1,\ldots,v_i$. The cross-entropy of this model on the distribution in question is given by
\begin{align*}
&\mathbb{E}_{G,(v_1,\ldots,v_{2k})}\left[\sum_{i=0}^{k-1}\log(|V_i|)+\sum_{i=k}^{2k-1}\log(|T_i|)\right]\\
&\le \sum_{i=0}^{k-1}\log(\mathbb{E}[|V_i|])+\sum_{i=k}^{2k-1}\log(\mathbb{E}[|T_i|])\\
&= \sum_{i=0}^{k-1}\log((k-i)+(n/2-k)2^{-i})+\sum_{i=k}^{2k-1}\log((2k-i)+(n/2-k)2^{-k})\\
&\le \sum_{i=0}^{k-1}\log(n2^{-i-1}+k)+\sum_{i=k}^{2k-1}\log(n2^{-k-1}+k)\\
&=2k\log(n)-(3/2)k(k+1)+O(\log^2(n)/\sqrt[3]{n}).
\end{align*}
Now, for any graph $G$ and set of its vertices $T$, let $\mathcal{C}(G,T)$ be the number of $(k,k)$ mixed-cliques in $(G,T)$. Also, let $\mathcal{G}$ be the probability distribution of pairs of an $n$-vertex graph $G$ and a set of $n/2$ of its vertices $T$ generated by connecting all vertices in $T$ and connecting every other pair of vertices with probability $1/2$. Next, note that every admissible triple $(G,T,S)$ is equally likely, so the ratio of the probability of a given $(G,T)$ arising under our main probability distribution to its probability of arising under $\mathcal{G}$ is proportional to $\mathcal{C}(G,T)$. That means that:
\begin{align*}
&\mathbb{E}_{(G,T)}[\log(\mathcal{C}(G,T))]\\
&=\mathbb{E}_{(G,T)\sim\mathcal{G}}[\mathcal{C}(G,T)\log(\mathcal{C}(G,T))]/\mathbb{E}_{(G,T)\sim\mathcal{G}}[\mathcal{C}(G,T)]\\
&\ge \mathbb{E}_{(G,T)\sim\mathcal{G}}[\mathcal{C}(G,T)]\log(\mathbb{E}_{(G,T)\sim\mathcal{G}}[\mathcal{C}(G,T)])/\mathbb{E}_{(G,T)\sim\mathcal{G}}[\mathcal{C}(G,T)]\\
&=\log(\mathbb{E}_{(G,T)\sim\mathcal{G}}[\mathcal{C}(G,T)])\\
&=2\log{n/2\choose k}-k^2-k(k-1)/2.
\end{align*}
That in turn means that the entropy of this problem's output conditioned on its input is at least $2k\log(n)-(3/2)k(k+1)-O(\log^2(n)/n)$. Finally, that means that our model has an excess cross-entropy of $O(\log^2(n)/\sqrt[3]{n})$ on this problem.

Now, let $M$ be an efficient planless model attempting to solve this problem. Its excess cross-entropy can be decomposed into the sum of the excess cross-entropies of the first $k$ vertices it outputs and the second $k$ vertices it outputs. Given $S\cap T$, the problem of finding the remaining vertices in $S$ is a search for a planted clique of size $k$ in a graph consisting of the vertices in $G\backslash T$ that are adjacent to every vertex in $S\cap T$. There are approximately $512\sqrt[3]{n}\log_2^{2/3}(n)$ such vertices with probability $1-n^{-\omega(1)}$, and if the planted clique conjecture is true then there is no efficient algorithm that finds a size-$k$ clique in this graph with inverse-polynomial success rate. That means that $M$ must have $\omega(\log(n))$ excess cross-entropy at finding $S\backslash T$ given $G,T,S\cap T$, and by extension on the problem as a whole.

Finally, let $M^\star$ be the model that picks its first $k$ vertices randomly from $T$ and then picks its second $k$ vertices the same way $M$ does. This is at least as fast as $M$ unless $M$ has a stepwise runtime too small to even pick a random vertex in $T$, which would not be enough time to find a valid solution to this problem. Now, for any $S'\subseteq G$, let $\mathcal{C}(G,T,S')$ be the number of $(k,k)$ mixed-cliques in $(G,T)$ that contain $S'$. The entropy of the second $k$ vertices conditioned on the first $k$ is

\begin{align*}
&\mathbb{E}_{G,T,S}[\log(k! \mathcal{C}(G,T,S\cap T))]\\
&\le \log(k!)+\log\left(\mathbb{E}_{G,T,S}[\mathcal{C}(G,T,S\cap T)]\right)\\
&=\log(k!)+\log\left(\sum_{i=0}^k {k\choose i} {n/2-k\choose k-i}2^{-k(k-i)-k(k-1)/2+i(i-1)/2}\right)\\
&=\log(k!)+\log\left({n/2-k\choose k}2^{-k^2-k(k-1)/2}+1\right)+O(k^22^k/n+kn4^{-k})\\
&\le \log\left((n/2)^k2^{-k^2-k(k-1)/2}+k!\right)+O(\log^3(n)/\sqrt[3]{n})\\
&\le \log\left((n2^{-(3k+1)/2})^k+k^k \right)+O(\log^3(n)/\sqrt[3]{n})\\
&=\log\left((\log_2(n)2^{29/2})^k+k^k \right)+O(\log^3(n)/\sqrt[3]{n})\\
&=k \log\left(\log_2(n)2^{29/2}\right)+o(1/n)+O(\log^3(n)/\sqrt[3]{n})\\
&=k\log(n)-k(3k+1)/2+O(\log^3(n)/\sqrt[3]{n})\\
\end{align*}

We already knew that the overall entropy of the problem's output given its input is at least $2k\log(n)-(3/2)k(k+1)-O(\log^2(n)/n)$, so the entropy of the first set of $k$ vertices conditioned on the input must be at least $k\log(n)-k+O(\log^3(n)/\sqrt[3]{n})$. Now, the cross-entropy of $M^\star$ on the first $k$ vertices output is $\log((n/2)!/(n/2-k)!)=k\log(n)-k-O(\log^2(n)/n)$. So, $M^\star$ has $o(1)$ excess cross-entropy on these vertices. $M^\star$ and $M$ have the same excess cross-entropy on the second set of $k$ vertices because they have the same probability distributions for those vertices conditioned on the input and the first set of $k$ vertices. So, if $M$ has excess cross-entropy that is within $o(1)$ of that attained by $M^\star$ then it must also have $o(1)$ excess cross-entropy on the first $k$ vertices. That in turn would imply that the probability distribution of the first $k$ vertices it outputs is within $o(1)$ total variation distance of the probability distribution of $S\cap T$ in a random order. However, if the planted clique conjecture is true there is no efficient algorithm that can find a clique of size $k$ in the subgraph of $G\backslash T$ induced by the vertices adjacent to all vertices in $S\cap T$ with nonvanishing success rate. So, if the probability distribution of the first $k$ vertices it outputs is within $o(1)$ of the probability distribution of $S\cap T$ then $M$ must also fail to find an appropriate clique in $G\backslash T$ with high probability.
\end{proof}

\subsection{Path-star graphs vs.\ the mixed-clique task: curriculum versus planning}

The path-star construction of Bachmann and Nagarajan \cite{pitfallsNT} and our mixed-clique task both expose failures of ordinary next-token training, but they diagnose different phenomena. In path-star, the relevant solution algorithm is representable by a planless transformer; standard teacher-forced training nevertheless admits a shortcut that does not recover it. A suitable curriculum or multi-token training signal removes that shortcut and allows the same model class to learn the task. Path-star is therefore \emph{training-limited}.

The mixed-clique task discussed in the previous subsection is different. Its output order requires the model to emit the vertices in the designated large clique before the vertices outside it. A planning model can first select the outside portion as a latent plan and then generate the required prefix conditioned on that choice. Once an efficient planless model has committed to the prefix without retaining such a plan, completing the mixed-clique would solve a planted-clique search problem. Under the Planted Clique Conjecture, Theorem~\ref{cliqueTheorem} therefore rules out low excess cross-entropy for \emph{every} efficient planless algorithm. Changing the curriculum can improve optimization, but it cannot alter this algorithmic limitation while the learned model remains in the planless class.

This comparison answers the paper's second question in a nontrivial way. Some reasoning failures are \emph{training-limited}: a better curriculum can succeed with the same model class. Others are \emph{planning-limited}: no training procedure can produce an efficient successful model while the deployed interface remains planless. That leaves the question of how the model can learn to plan effectively. LRMs may learn it through supervised traces or reward-guided rollouts; an \APE{} uses the abstractor to infer, from each observed mixed-clique, the latent outside portion---the solution strategy---that makes the ordered output easy to execute.

\begin{conjecture}[Curriculum learning versus a planning interface]
For polynomial-size transformer families trained on growing instances, the following qualitative dichotomy holds.
\begin{enumerate}
\item (\textbf{Path-star: training-limited.}) Standard next-token training on randomly labeled shortest-path examples can fail, while an appropriate curriculum enables a planless transformer to learn the task with high accuracy.
\item (\textbf{Mixed-clique: planning-limited.}) Under the data distribution of Section~\ref{sec:mixed-clique}, no curriculum whose deployed model remains an efficient planless generator can yield vanishing excess cross-entropy or nonvanishing validity for a near-log-likelihood-optimal model. Successful polynomial-time learning must instead produce a planning mechanism---for example, a persistent latent plan, a retained scratchpad, or an equivalent internal state---that selects the outside portion before emitting the required prefix.
\end{enumerate}
The algorithmic lower-bound component of the second item is established conditionally by Theorem~\ref{cliqueTheorem}; the other conjectural component is that practical transformer training exhibits the same model-class dichotomy.
\end{conjecture}

\section{Learning strategies from solutions: \APE}\label{sec:ape}

The formalism and separations above establish what a persistent plan can buy; they do not explain where the plan comes from. We now address the paper's main learning problem: how can a model discover the solution strategy---the key concept, decomposition, or algorithmic latent state---when the training set contains successful outputs but no sample plans? This regime is central to scientific discovery, where supplying the relevant mechanism or hypothesis may presuppose the discovery itself, and to complex tool-using assistance, where demonstrations expose calls and outcomes but not the strategy that coordinated them. A verifiable reward may also be unavailable, expensive, or too sparse because the current policy rarely succeeds. We first describe the supervised case, then isolate the credit-assignment problem with input--output samples alone, and finally introduce the abstractor that turns each observed solution into a trainable plan target.

\subsection{When plan supervision is available}
Suppose the data contain triples $(X,Y,\Pi)$ consisting of a problem, a valid solution, and a corresponding plan. The executor can then be trained by teacher forcing with
\begin{align*}
\mathcal{L}_{E}(\phi)
&= \E_{(X,Y,\Pi)\sim\mathcal{D}}\big[-\log E_\phi(Y\mid X,\Pi)\big]\\
&= \E_{(X,Y,\Pi)\sim\mathcal{D}}\sum_i -\log E_\phi(Y_i\mid X,\Pi,Y_{<i}),
\end{align*}
and the planner with
\begin{align*}
\mathcal{L}_{P}(\theta)
&= \E_{(X,Y,\Pi)\sim\mathcal{D}}\big[-\log P_\theta(\Pi\mid X)\big]\\
&= \E_{(X,Y,\Pi)\sim\mathcal{D}}\sum_i -\log P_\theta(\Pi_i\mid X,\Pi_{<i}).
\end{align*}
In this setting, learning a planning model is conceptually straightforward: the plan itself is a supervised target. Plan-and-Act, for example, creates synthetic plan annotations and then trains a planner--executor system from them \cite{erdogan2025planact}. The assumption that motivates the \APE{} is precisely that no reliable plan annotator is available.

\subsection{The sample-only regime and the credit-assignment problem}
One route to a reasoning model is to generate plans or chains of thought on-policy, score the resulting outputs, and reinforce trajectories that receive high outcome or process reward. This is powerful when a verifiable reward can reliably score generated outputs and the current policy produces successful trajectories often enough to supply a useful learning signal. It becomes less effective when either condition fails.

Assume now that the data contain only pairs $(x,y)$, where $y$ is known to be a valid solution for $x$. An exact-match reward is satisfactory when there is essentially one acceptable answer. With many meaningfully different valid outputs, however, a trajectory leading to a valid alternative can receive zero reward merely because it differs from the recorded sample. A semantic or learned evaluator can mitigate this issue, but then the quality of reasoning training depends on that additional evaluator. Sparse success creates a second difficulty: if the current planning model almost never reaches any valid output, on-policy rollouts provide little information about which early planning decisions should be retained.

In the absence of a solution verifier, one could try to maximize the negative loglikelihood of the sample solutions.
For an input/output pair $(x,y)$, the deployed model assigns
\[
p_{\theta,\phi}(y\mid x)=\sum_{w\in\mathcal{W}}P_\theta(w\mid x)E_\phi(y\mid x,w).
\]
Directly optimizing $\mathbb{E}[-\log p_{\theta,\phi}(y\mid x)]$ requires summing over, or obtaining a low-variance estimate across, the relevant plans. Sampling a few plans from an untrained planner can be ineffective because almost none explain the particular observed output. When different latent choices lead to many different valid solutions, a plan sampled independently of the recorded solution typically gives the executor no target-specific signal, while accurately estimating the marginal may require considering a large fraction of the plan space.

The missing object is therefore a \emph{sample-conditioned credit-assignment mechanism}: given a known-valid pair $(x,y)$, infer a plan that could have generated that particular $y$. This is the role of the abstractor.

\subsection{Abstractor, planner, and executor}
An \APE{} does not ask one monolithic LLM to infer, predict, and execute every reasoning role through the same information interface. It properly coordinates three conditional autoregressive models---each of which may be instantiated as an LLM---with complementary roles:
\begin{itemize}
\item an \emph{abstractor} $A_\psi(w\mid x,y)$ that infers a plan from a problem and an observed valid solution;
\item a \emph{planner} $P_\theta(w\mid x)$ that predicts a plan from a problem alone; and
\item an \emph{executor} $E_\phi(y\mid x,w)$ that generates a solution from a problem and plan.
\end{itemize}
The abstractor acts as an amortized, answer-conditioned posterior over useful plans. During training it asks, ``which plan explains this observed solution?'' The planner learns to reproduce those plans without seeing the solution. At inference time the abstractor is discarded: the deployed generator samples $w\sim P_\theta(\cdot\mid x)$ and then $y\sim E_\phi(\cdot\mid x,w)$.

Reconstruction alone would admit the degenerate choice $w=y$, which merely moves the original generation problem into the planner. We therefore regularize the abstractor toward plans predictable from $x$. For a small $\delta>0$, the proposed loss is
\begin{equation}\label{eq:planloss}
\mathcal{L}(\theta,\phi,\psi)
:= \E_{(x,y)\sim\mathcal{D}}\Big[
\E_{w\sim A_\psi(\cdot\mid x,y)}\big[-\log E_\phi(y\mid x,w)\big]
+ (1+\delta)\KL\big(A_\psi(\cdot\mid x,y)\,\|\,P_\theta(\cdot\mid x)\big)
\Big].
\end{equation}
The first term rewards plans that make the observed output easy to generate. The KL term charges for solution-specific information that the planner cannot infer from $x$. Giving the KL term a coefficient of $1+\delta$ makes an unnecessary bit copied from $y$ slightly more expensive than the one-bit reconstruction gain it can provide. Thus, the abstractor is encouraged to retain reusable strategic information while discarding idiosyncratic output detail.

\begin{theorem}[\APE{} objective guarantees]\label{thm:ape-objective}
Let $\mathcal{D}$ be a probability distribution over input/output pairs $(x,y)$ to some problem, $\delta>0$, and the loss of an abstractor--planner--executor triple $(A,P,E)$ be given by
\begin{equation}
\mathcal{L}(A,P,E)
:= \E_{(x,y)\sim\mathcal{D}}\Big[
\E_{w\sim A(\cdot\mid x,y)}\big[-\log E(y\mid x,w)\big]
+ (1+\delta) \cdot \KL\big(A(\cdot\mid x,y)\,\|\,P(\cdot\mid x)\big)
\Big].
\end{equation}
Then the following hold:
\begin{enumerate}
\item The smallest possible loss of any abstractor--planner--executor triple is the conditional entropy $H_{(x,y)\sim\mathcal{D}}[y\mid x]$ of $y$ given $x$ when $(x,y)\sim\mathcal{D}$.
\item Given any triple $(A,P,E)$ for which setting $w\sim P(x)$ and $y\sim E(x,w)$ matches the probability distribution of $y$ conditioned on $x$ given by $\mathcal{D}$ and $A(x,E(x,w))$ always recovers $w$, we have $\mathcal{L}(A,P,E)\le (1+\delta)H_{(x,y)\sim\mathcal{D}}[y\mid x]$.
\item Given any abstractor--planner--executor triple $(A,P,E)$ with loss $H_{(x,y)\sim\mathcal{D}}[y\mid x]+\epsilon$, the excess cross-entropy of $E(x,P(x))$ is at most $\epsilon$ on $\mathcal{D}$.
\end{enumerate}
\end{theorem}
In other words, any triple that works perfectly (condition 2) gives a low loss, and any triple that gives a low loss must work well (condition 3).
\begin{proof}
First, note that if we just have the planner and abstractor always return $\emptyset$ and the executor sample from the probability distribution of $y$ given $x$ then that results in a loss of $H_{(x,y)\sim\mathcal{D}}[y\mid x]$, so this loss is attainable (albeit not necessarily efficiently). On the other hand, for any abstractor--planner--executor triple $(A,P,E)$, it will always be the case that if $(x,y)\sim \mathcal{D}$ and $w\sim A(\cdot\mid x,y)$ then:
\begin{align*}
\mathcal{L}(A,P,E)
&= \E\Big[
\E\big[-\log E(y\mid x,w)\big]
+ (1+\delta) \cdot \KL\big(A(\cdot\mid x,y)\,\|\,P(\cdot\mid x)\big)
\Big]\\
&\ge H(y\mid x,w)+\E\big[\KL\big(A(\cdot\mid x,y)\,\|\,P(\cdot\mid x)\big)
\Big]\\
&= (H(y\mid x)-I[y,w\mid x])+(\mathrm{CE}_{A}(P)-H(w\mid x,y))\\
&= (H(y\mid x)-I[y,w\mid x])+(\mathbb{E}[-\log(P(w\mid x))]-H(w\mid x,y))\\
&\ge (H(y\mid x)-I[y,w\mid x])+(H(w\mid x)-H(w\mid x,y))\\
&=H(y\mid x).
\end{align*}
Now, consider a triple $(A,P,E)$ for which $E(x,P(x))$ has the same probability distribution conditioned on $x$ as $y$ and $A(x,E(x,w))$ is always $w$. In this case if $(x,y)\sim \mathcal{D}$ and $w\sim A(\cdot\mid x,y)$ then for any possible values of $w$ and $x$, $\overline{w}$ and $\overline{x}$,
\[\mathbb{P}[P(\overline{x})=\overline{w}]=\mathbb{P}[A(\overline{x},E(\overline{x},P(\overline{x})))=\overline{w}]=\mathbb{P}[A(x,y)=\overline{w}\mid x=\overline{x}]=\mathbb{P}[w=\overline{w}\mid x=\overline{x}].\]
So, under these probability distributions:
\begin{align*}
\mathcal{L}(A,P,E)
&= \E\Big[
\E\big[-\log E(y\mid x,w)\big]
+ (1+\delta) \cdot \KL\big(A(\cdot\mid x,y)\,\|\,P(\cdot\mid x)\big)
\Big]\\
&=H(y\mid x,w)+(1+\delta)(\mathrm{CE}_{A}(P)-H(w\mid x,y))\\
&=H(y\mid x,w)+(1+\delta)(\mathbb{E}[-\log(P(w\mid x))]-H(w\mid x,y))\\
&=H(y\mid x,w)+(1+\delta)(H(w\mid x)-H(w\mid x,y))\\
&\le (1+\delta)(H(y\mid x,w)+H(w\mid x)-H(w\mid x,y))\\
&= (1+\delta)(H(y,x,w)-H(x,w)+H(w\mid x)-H(w,x,y)+H(x,y))\\
&= (1+\delta)(-H(x)+H(x,y))\\
&= (1+\delta)H(y\mid x).
\end{align*}

Finally, consider a triple $(A,P,E)$ with loss $H_{(x,y)\sim\mathcal{D}}[y\mid x]+\epsilon$. Let $(x,y)\sim\mathcal{D}$, $w\sim A(\cdot\mid x,y)$, and $w'\sim P(x)$. In that case,
\begin{align*}
&\mathbb{E}[-\log (E(y|x,P(x)))]\\
&=\mathbb{E}\left[-\log\left(\sum_{\overline{w}}P(\overline{w}|x)E(y|x,\overline{w})\right)\right]\\
&=\mathbb{E}\left[-\log\left(\sum_{\overline{w}}\frac{P(\overline{w}|x)}{A(\overline{w}|x,y)}A(\overline{w}|x,y)\cdot E(y|x,\overline{w})  \right)\right]\\
&\le \mathbb{E}\left[\sum_{\overline{w}} -A(\overline{w}|x,y) \log\left(\frac{P(\overline{w}|x)}{A(\overline{w}|x,y)}\cdot E(y|x,\overline{w})  \right)\right]\\
&=\mathbb{E}\left[-\log\left(\frac{P(w|x)}{A(w|x,y)}\cdot E(y|x,w)  \right)\right]\\
&=\mathbb{E}\left[-\log\left(E(y|x,w)  \right)-\log\left(\frac{P(w|x)}{A(w|x,y)}\right)\right]\\
&=\E\Big[-\log E(y\mid x,w)
+ \KL\big(A(\cdot\mid x,y)\,\|\,P(\cdot\mid x)\big)
\Big]\\
&\le \E \Big[-\log E(y\mid x,w)
+ (1+\delta) \cdot \KL\big(A(\cdot\mid x,y)\,\|\,P(\cdot\mid x)\big)
\Big]\\
&=\mathcal{L}(A,P,E)=H[y\mid x]+\epsilon
\end{align*}
as desired.
\end{proof}

\subsection{Interpretation of the objective}
The theorem gives both an achievability and a soundness statement. A coherent latent-plan factorization attains loss at most $(1+\delta)H(Y\mid X)$, while any triple within $\epsilon$ of the information-theoretic optimum deploys a planner--executor distribution with excess cross-entropy at most $\epsilon$. The abstractor is therefore not merely a device for proposing readable rationales: it is the training-time bridge that turns answer-only samples into a planning model with a guarantee on the distribution actually used at test time.

The two terms in \eqref{eq:planloss} impose a precise division of labor. The executor term asks whether $w$ carries operationally useful information about $y$. The KL term asks whether that information is recoverable from $x$ by the planner. A plan is favored only when it balances both criteria. This is what distinguishes abstraction from compression of the observed answer: details useful only for reconstructing that one sample are penalized unless the input independently predicts them.

\subsection{Initialization and optimization}
The objective is nonconvex, and a no-plan solution can be a local optimum: the planner emits an uninformative $w$ while the executor attempts to model $p(y\mid x)$ directly. At the opposite extreme, initializing the abstractor and executor as exact copy mechanisms can trap the system at $w=y$. A useful staged initialization is to begin with a noisy copy of the output as the abstractor's plan, train the executor to tolerate missing or corrupted plan tokens and the planner to match the resulting plan distribution, and only then update the abstractor. The mixed-clique analysis later in the paper formalizes this schedule for a simplified transformer family.

Of course, if we already have models that can fill these roles effectively we can just start with them rather than training new models from scratch. These could simply be generic models with instructions telling them to create/infer/execute a plan appended to their inputs. In the simplest case where we already have models that can do a reasonable job of creating, extracting, and executing plans, we can just initialize the planner, abstractor, and executor as these models and fine tune them from there. If we have an existing planning model but no abstractor, then things get a little trickier. In that case, we would likely want to train an abstractor to optimize the APE loss with the planner and executor held fixed until it learned to do a reasonable job of recovering plans from the output, at which point we could switch to training all three models. Conversely, if we started with a model that could do a reasonable job of determining what the plan was after seeing the output but nothing that could make plans from scratch we could use the model as our initial abstractor. Then we could train the planner and executor with it held fixed until they became reasonably effective, at which point we could train all three models.

\subsection{Variants and extensions}
The basic \APE{} construction admits several natural extensions:
\begin{enumerate}
\item \textbf{Hybrid verifier training.} When a verifiable reward for new outputs is available, outcome or process-reward terms can be added to the \APE{} objective. A practical schedule is to bootstrap from samples with the abstractor and then refine on model-generated solutions with RL.

\item \textbf{Learned distributional critics.} A discriminator or preference model could compare generated outputs with the data distribution. This broadens the signal beyond exact matching but transfers the usual calibration and reward-specification risks to the critic.

\item \textbf{Hierarchical plans.} A stack of abstractor--planner pairs can learn solution strategies at successively finer scales, with high-level plans guiding lower-level plans and execution. Section~\ref{sec:hierarchical-ape} develops this extension and explains when it offers more than simply concatenating all information into one flat plan.

\item \textbf{Interleaved planning and execution.} Rather than committing to one plan before generation, the model can alternate between plan updates, execution, and environmental feedback. The corresponding abstractor would infer a sequence of plan additions from the complete training trajectory, while the planner would produce each addition using only information available at that point.
\end{enumerate}

\section{\APE{} learns the mixed-clique strategy}\label{sec:ape-mixed-clique}

We now return to the mixed-clique task after introducing the \APE{} objective. The next result connects the planning--planless separation to the learning contribution: under the simplified transformer assumptions stated in Scenario~\ref{cliqueScenario}, the three coordinated \APE{} models learn the solution strategy required by the task.

\begin{theorem}[\APE{} learns the mixed-clique planning strategy]\label{thm:ape-mixed-clique}
For all sufficiently large $c$ and sufficiently small $\delta>0$, there exists $N_0$ such that, under Scenario~\ref{cliqueScenario} for all $n\ge N_0$, the following holds. After $n^{c/2}$ units of training time with the abstractor fixed, followed by $O(n^{c/3})$ units of joint \APE{} training, the deployed planner and executor output a valid mixed-clique with probability $1-n^{-\Omega(1)}$ and attain $o(1)$ excess cross-entropy on the mixed-clique task.
\end{theorem}

\begin{proof}
By Lemmas~\ref{abstractorLem} and~\ref{executorLem} from the appendix, under these circumstances the planner and executor learn to generate plan/output pairs within a total variation distance of $n^{-3}$ of those generated by the planning model from Theorem \ref{cliqueTheorem}. Since that planning model finds a valid mixed-clique with probability $1-n^{-3}$, the planning model generated by the \APE{} under these assumptions must also find a valid mixed-clique with probability $1-n^{-\Omega(1)}$. Furthermore, by Lemma~\ref{abstractorLem}, the executor will output any possible sequence of tokens with probability at least $e^{-o(kn^2)}$ which means that its log loss on any possible sequence is at most $o(kn^2)$. That in turn means that its excess cross-entropy on this problem is at most $o(1)+n^{-3}\cdot o(kn^2)=o(1)$.
\end{proof}

\begin{corollary}[Provable \APE{}--planless efficiency separation]\label{cor:ape-planless-separation}
Assume the Planted Clique Conjecture and the training conditions of Scenario~\ref{cliqueScenario}. For fixed sufficiently large $c$ and sufficiently small $\delta>0$, \APE{} training produces, in polynomial gradient flow time, a polynomial-size deployed planning model with $o(1)$ excess cross-entropy and mixed-clique success probability $1-n^{-\Omega(1)}$. By contrast, every polynomial-time planless autoregressive model has $\omega(\log n)$ excess cross-entropy on the same task, and every near-log-loss-optimal polynomial-time planless model fails with probability $1-o(1)$.
\end{corollary}

\begin{proof}
The \APE{} upper bound is Theorem~\ref{thm:ape-mixed-clique}. The planless lower bounds are Parts~2 and~3 of Theorem~\ref{cliqueTheorem}. For fixed $c$, the stated \APE{} training schedule runs in polynomial time, and the deployed shallow graph transformers have polynomially many parameters and polynomial-time inference.
\end{proof}

This corollary is the paper's cleanest formal comparison. The advantage does not come from assuming that the \APE{} is handed a plan: the abstractor discovers the solution strategy from input--output samples, while the lower bound applies to every efficient model that remains within the planless interface. The lemmas used for these proofs are stated and proved in Appendix~\ref{sec:ape-mixed-clique-proof}. The simplified architecture is chosen so that the abstractor, planner, and executor dynamics can be followed analytically; it is not intended as a claim that the same optimization proof automatically extends to unrestricted transformers.

\begin{remark}[Efficiency rather than expressivity]
The target mixed-clique distribution still admits an autoregressive factorization, so an unrestricted planless generator exists in principle. The corollary says that no \emph{polynomial-time} planless generator can realize the required conditionals with low excess cross-entropy. The direct fallback is to brute-force the compatible outside clique after the prefix has been emitted; enumerating the relevant $k$-subsets costs $2^{\Theta((\log n)^2)}=2^{\Theta(k^2)}$, which is super-polynomial in the instance size and superpolynomial in $n$. By contrast, the planning construction and the learned \APE{} planner--executor use polynomial resources because the outside clique is selected once as a persistent plan and then reused. For standard uniform LLM families whose inference cost is polynomial in model size and context length, the theorem therefore rules out polynomial-size, polynomial-time planless realizations; the formal lower bound itself is stated in uniform time-complexity terms.
\end{remark}

\subsection{Heuristic learning dynamics for general autoregressive models}
Of course, Scenario~\ref{cliqueScenario} uses extremely simplified models in order to make it tractable to keep track of how the models would evolve. Now, we consider using APE to train more general models on this problem. We will not be able to formally prove any results, but we believe we can sketch out how the training would proceed. We will assume that each vertex is a token, and since we want the model to generate probability distributions over vertices we will assume that our embeddings have dimension significantly greater than the number of vertices. For concreteness, we will assume that the labels of the vertices in the large planted clique are always the same, and that the input conveys the edges by listing pairs of vertices that are adjacent in a random order. We will also assume that $\delta$ is sufficiently small, that we have enough samples for overfitting not to be an issue, and that we do not use an excessively high learning rate.

If we use the version of our approach where the planner, executor, and \edit{abstractor} are all initialized randomly, then we expect our approach would not learn to solve the problem because having a plan that specifies a few vertices of the mixed-clique would decrease the negative cross-entropy of the desired output given that plan by the log of the number of partial mixed-cliques of that size with that many vertices in the designated large clique, but it would also increase the KL divergence between the outputs of the planner and \edit{abstractor} by the same amount, so our loss function would regard it as being worse than having no plan. As such, not having a meaningful plan would be a local minimum, and the model would probably stay there. On the other hand, if we use the version where the \edit{abstractor} and executor are initialized to copy the output/plan, we would expect the training process to proceed as follows:
\begin{enumerate}
\item[0.] Initially, the \edit{abstractor} sets the plan equal to the output it is given (with occasional random tokens), and it stays the same while the other two models are updated.

The planner starts out simply producing random sequences of tokens, but over time we would expect it to learn to mostly output vertices that are adjacent to most or all of the previous tokens in the plan and either are or are not in the big planted clique depending on whether this is one of the first $k$ tokens. It would also probably learn to be slightly biased towards high-degree vertices, and might even learn to prefer vertices that are adjacent to a large number of vertices that are still eligible to extend the partial mixed-clique.

The executor starts out by mostly outputting the plan it is provided with some random changes thrown in. In order to improve it needs to learn to address the random tokens the \edit{abstractor} sometimes generates. That would probably start by just learning to check if a token in the plan is a vertex and replace it in the output with a random vertex if it is not. Over time, we expect it would also learn to check if the next token in the plan is a vertex that is adjacent to all previous output vertices and at least most of the other vertices in the plan and is correct in terms of whether or not it is in the big clique, and to replace it with a vertex that is otherwise. Meanwhile, it would learn to mostly copy tokens in the plan that do satisfy all the criteria to be the next vertex in the mixed-clique.

\item Eventually, we will start training the \edit{abstractor} as well. At this point the planner and executor will be fairly well calibrated for the original state of the \edit{abstractor}, so it will mostly be changes in the \edit{abstractor} driving progress in training. For any given token in the plan, the \edit{abstractor} can either set it to the corresponding token in the output, set it to a token corresponding to a different vertex that could have legally gone in that location, or set it to a token that does not correspond to a vertex that could have gone there. At this point it is mostly doing the first. Doing the second would tend not to reduce the loss function because the obvious response from the executor would be to put that vertex at the corresponding location in its output and thus be wrong. Even if it learns not to trust that part of the plan, doing this does not have a real benefit relative to putting an obviously wrong token in the plan, and it is harder to learn to pick a wrong but plausible vertex than to just pick a nonvertex token, or a random token which will probably not be a plausible vertex. So, the main thing the \edit{abstractor} could reasonably learn is to set some of the tokens in its plan to values that do not correspond to vertices that could reasonably go in the corresponding position in the output. Now, imagine that the \edit{abstractor} sets $b$ of the first $k$ tokens and $c$ of the next $k$ tokens in its output to implausible values. Assuming that the planner updates fast enough to keep up with this, that would result in a KL divergence between the planner and \edit{abstractor} of approximately
\begin{align*}
&\sum_{i=1}^{k-b} \log(n/2-i+1)+\sum_{i=1}^{k-c}\log((n-2k)/2^{k-b+i}+k+1-i)\\
&\approx (k-b)\log(n/2)+\sum_{i=1}^{k-c}\log(\max((n-2k)/2^{k-b+i},k+1-i))\\
&= (k-b)\log(n/2)+\max_{0\le i\le k-c}\left[i\log(n)-i(2k-2b+i+1)/2+\log((k-i)!/c!)\right]
\end{align*}
and the executor will have a negative log-likelihood of producing the correct solution of approximately
\begin{align*}
&\sum_{j=1}^b\log((n-2k)/2^{k-c+1}+b+1-j)+\sum_{j=1}^c\log((n-2k)/2^{2k-c+j}+c+1-j)\\
&\approx b\log(n/2^{k-c+1})+\sum_{j=1}^c\log(\max((n-2k)/2^{2k-c+j},c+1-j))\\
&= b\log(n)-b(k-c+1)+\max_{0\le j\le c} [j\log(n)-j(4k-2c+j+1)/2+\log((c-j)!)]
\end{align*}
That means that increasing $b$ by $1$ would reduce the loss by approximately
\[
\delta\log(n/2)-\delta i+ ((k-c)-i).
\]
Since $i\le k-c\le k=(2/3)\log(n)-(2/3)\log(\log(n))-10$ this is always advantageous. The analogous computation for $c$ is complicated by the fact that if $i=k-c$ or $j=c$ then changing $c$ by $1$ could force or allow it to change in a way that could significantly impact the loss. Originally, we would have small values of $b$ and $c$, in which case $i\approx \log(n)-k\approx k/2$ and $j=0$. As long as that remains true, increasing $c$ by $1$ would increase the loss by approximately
\[
b-\delta\log(c+1).
\]
So, increasing $c$ would either increase the loss or decrease it by an insignificant amount. That means that in the next phase of training the \edit{abstractor} will learn to give invalid values for increasing numbers of the first $k$ vertices in the plan. It might also learn to give invalid values for later vertices if learning to give invalid values in general is simpler than or comparably simple to learning to give invalid values in the first $k$ tokens specifically. As $b$ and $c$ change, we would expect $i\approx \log(n)-k+b$. Among other things, this means the models will eventually reach the point where the reduction in the loss from increasing $b$ by $1$ is significantly smaller than the increase in the loss from increasing $c$ by $1$. So, either $c$ never becomes very large or it eventually starts decreasing again.

\item Eventually, $b$ will increase enough that $b+c\ge 2k-\log(n)-\log(c)= (1/3)\log(n)-(4/3)\log(\log(n))-20-\log(c)$. At this point, $i$ will be set to $k-c$. Since we expect $b$ to be fairly large at this point, it should still be the case that $\log(n)-2k+c<0$ and thus that $j=0$. Under these conditions, increasing $c$ by $1$ would increase the loss by approximately
\[
b-(1+\delta)(\log(n)-(2k-b-c))+\log(c).
\]
Notably, this is still positive as long as $c$ is significantly smaller than $2k-\log(n)$. In fact, with $i=k-c$ and $\delta$ small, the increase in the loss resulting from increasing $c$ by $1$ will be substantially larger than the reduction in the loss resulting from increasing $b$ by $1$, so $c$ will decrease or stay small as $b$ continues to increase. Eventually $b$ will reach its maximum possible value of $k$ and $c$ will go to $0$. At that point, the planner will select the outside size-$k$ subclique and the executor will select $k$ compatible vertices in the designated large clique, thereby completing a mixed-clique. Also, this would have a loss of approximately $(1+\delta)k\log(n/2)+k\log(n/2)-k^2-(1+\delta)k(k-1)/2$. The algorithm that samples a valid mixed-clique at random with no plan has a loss of approximately $2k\log(n/2)-k^2-k(k-1)/2$, so for small values of $\delta$ any future evolution of the model that lowers its loss further must still result in a set of models that solve the problem effectively by Theorem \ref{thm:ape-objective}.
\end{enumerate}

\section{\APE{} among reasoning paradigms}\label{sec:reasoning-paradigms}

The relevant distinction is not between systems that reason and systems that do not. All of the approaches below can produce planning models. They differ in where the plan comes from and how credit is assigned to it.

\begin{table}[H]
\centering
\small
\setlength{\tabcolsep}{4pt}
\begin{tabularx}{\textwidth}{@{}>{\raggedright\arraybackslash}p{0.20\textwidth}YYY@{}}
\toprule
\textbf{Paradigm} & \textbf{How planning credit is obtained} & \textbf{Main requirement} & \textbf{Natural regime} \\
\midrule
Trace supervision or distillation
& Imitate supplied, synthesized, or selected plans/CoTs
& High-quality reasoning traces
& A teacher or annotation pipeline exposes useful reasoning \\

Verifier-guided RL, search, or self-training
& Sample candidate traces or actions, score or filter them, then reinforce or distill successful routes
& A verifiable reward, checker, or reliable selection criterion
& Candidate routes can be evaluated and the current policy succeeds often enough to provide signal \\

\APE{}
& Infer a plan backward from each known-valid $(x,y)$, then train the planner forward
& Input--output samples, but no sample plans
& Successful solutions are available while their solution strategies are unobserved \\
\bottomrule
\end{tabularx}
\caption{Reasoning-training paradigms differ primarily in where planning credit comes from. They are complementary and can be combined within the same deployed reasoning model.}
\label{tab:reasoning-paradigms}
\end{table}

\paragraph{The direction of credit assignment.}
Reward-based reasoning starts with a sampled plan and asks whether it led to a good output. The \APE{} starts with an output already known to be good and asks which plan could have led to it. The abstractor turns this backward inference into a target for the planner. This is the key conceptual move: \emph{explain a successful solution first, then learn to reproduce the explanation without seeing the solution}.

\paragraph{Verifier-guided generation.}
The second row of Table~\ref{tab:reasoning-paradigms} groups RL, search, best-of-$N$ filtering, and self-training because their common source of credit is evaluation of model-generated candidates. They differ in how that credit updates the model, but they share two practical requirements: candidate routes must be scoreable, and successful or informative routes must be encountered often enough. The \APE{} addresses a different supervision pattern by extracting plan targets from already observed successes.

\paragraph{The object being learned.}
An \APE{} is not restricted to natural-language CoT. Its latent variable is a solution strategy: any persistent key concept, structural choice, decomposition, or algorithmic representation that makes execution efficient. A verbal rationale is one possibility, but so are a selected substructure, a decomposition, an invariant, a program sketch, or a hierarchy of subgoals. We call this object a plan because it guides generation, not because it must resemble a schedule. It is defined by what it enables the executor to do and by whether the planner can predict it from the input.

\paragraph{Relation to LRMs.}
An LRM with retained CoT and the planner--executor model deployed by an \APE{} belong to the same formal planning class. The difference lies in training. Verifier-guided RL, search, and self-training sample reasoning forward and use a verifiable reward or selection rule to credit successful routes \cite{cobbe2021verifiers,lightman2023verify,openai2024o1,deepseek2025r1}. An \APE{} instead conditions on a solution already known to be valid and infers a compatible plan backward. Importantly, an \APE{} does not require alternative routes to be verifiable. Its defining regime is simply that input--output samples are available but sample plans are not. The approach is particularly attractive when no verifiable reward exists or when valid on-policy rollouts are too rare to produce a useful signal, and it can later be combined with verifier-guided RL, search, or best-of-$N$ selection.

\paragraph{Closest latent-reasoning approaches.}
TRICE and JEPO also treat CoT as a latent variable conditioned on a correct output \cite{phan2023latentcot,tang2025unverifiable}; STaR and Quiet-STaR manufacture reasoning supervision through successful or prediction-improving thoughts \cite{zelikman2022star,zelikman2024quietstar}. Recent variational approaches go further and train a posterior that sees the reference answer \cite{zhou2025variational,lin2025ravr,wen2026covrl,cetin2025rlt,penaloza2026privileged,li2026amvl}; Section~\ref{sec:related} compares them with \APE{}. An \APE{} centers the training architecture on an explicit abstractor, a separately deployable planner, and a plan-predictability penalty. The point is not merely to marginalize hidden rationales, but to discover a reusable latent state whose presence changes the computational difficulty of generation.

\paragraph{Scope.}
An \APE{} requires successful input--output samples and does not by itself solve every optimization problem. The latent plan may be non-unique, and poor initialization can lead to a no-plan or copy-the-answer solution. These limitations motivate the staged initialization and hybrid training procedures described in Section~\ref{sec:ape}. The core supervision claim is narrower and cleaner: an \APE{} learns planning structure from samples that contain solutions but not their plans; the availability of a verifiable reward for other outputs is optional rather than excluded.

\section{Experiments}

\begin{center}
\captionsetup{type=algorithm}
\caption{APE system training pseudocode}\label{alg:ape}
\end{center}
\vspace{-0.6em}\hrule\vspace{3pt}

\begin{algorithmic}[1]

\Statex \textbf{Hyperparameters:}
\Statex \quad phase lengths $T_1$, $T_2^{P}$, $T_2^{E}$, $T_3$; executor replicas $N_E$
\Statex \quad learning rates $\eta_\psi^{(1)}$; $\eta_\theta^{(2)}$, $\eta_\phi^{(2)}$;
        $\eta_\psi^{(3)}$, $\eta_\theta^{(3)}$, $\eta_\phi^{(3)}$
        \hfill\textit{(superscript = phase)}
\Statex \quad batch sizes $B_1$, $B_2$, $B_3$, $B_{PE}$; group size $G\ge 2$;
        reward weight $\lambda_E$
\Statex \quad temperature $\tau$; blanking probability $p_{\mathrm{blank}}$;
        advantage floor $\varepsilon$; gradient-norm clip $\kappa$

\Require Task distribution $\mathcal{D}$ over input--output pairs $(x,y)$, where $x$ is an input
  token sequence and $y=(y_1,\dots,y_k)$ an answer token sequence.
\Ensure Abstractor $A_\psi(w\mid x,y)$, planner $P_\theta(w\mid x)$, executor
  $E_\phi(y\mid x,w)$.

\Statex
\Statex \textbf{Plan space.} A plan is a fixed-length sequence $w=(w_1,\dots,w_L)$ with $L=k$.

\Statex \textbf{Losses} (plan teacher-forced), for a triple $(x,y,w)$:
\Statex \qquad $\Lp(x,y,w)=\dfrac{1}{L}\displaystyle\sum_{i=1}^{L}
  \KLD{A_\psi(\cdot\mid x,y,w_{<i})}{P_\theta(\cdot\mid x,w_{<i})}$
  \hfill\textit{(plan realizability)}
\Statex \qquad $\Le(x,y,w)=-\dfrac{1}{k}\displaystyle\sum_{j=1}^{k}
  \log E_\phi\!\left(y_j\mid x,w,y_{<j}\right)$
  \hfill\textit{(plan usefulness)}

  \Statex \textbf{Executor selection score.} For a held-out set $\mathcal{V}\sim\mathcal{D}$,
  $S(\phi)$ is the fraction of $(x,y)\in\mathcal{V}$ on which $E_\phi$'s greedy answer is a
  valid solution, given a plan $w\sim A_\psi(\cdot\mid x,y)$ sampled at temperature $\tau$
  --- i.e.\ the plan distribution the executor must cope with downstream, evaluated on the
  same plans for every replica.

\Statex \textbf{Convention.} Every $\mathrm{AdamW}$ step clips the gradient to
  $\|\nabla\|_2\le\kappa$.
\Statex

\Statex \textbf{Phase 1: abstractor pretraining} \quad\textit{(learn the plan format)}
\State Initialize $\psi$ randomly
\For{$t=1,\dots,T_1$}
  \State Sample $\{(x_\beta,y_\beta)\}_{\beta=1}^{B_1}\sim\mathcal{D}$
    \State Draw masks $m_{\beta,i}\sim\mathrm{Bernoulli}(p_{\mathrm{blank}})$ independently for
         all $\beta,i$
  \State Build the plan: $\;w_{\beta,i} \gets \blank$ if $m_{\beta,i}=1$, else
         $w_{\beta,i} \gets y_{\beta,i}$
         \Comment{blank out each plan token with probability $p_{\mathrm{blank}}$}

  \State $\displaystyle \ell \gets -\frac{1}{B_1 L}\sum_{\beta=1}^{B_1}\sum_{i=1}^{L}
         \log A_\psi\!\left(w_{\beta,i} \mid x_\beta, y_\beta, w_{\beta,<i}\right)$
         \Comment{SFT on the blanked plan}
  \State $\psi \gets \adamw{\psi}{\nabla_\psi \ell}{\eta_\psi^{(1)}}$
\EndFor
\Statex \hfill $\triangleright$ $\ell \to H(p_{\mathrm{blank}})$, the binary entropy:
        $A_\psi$ defers each slot with probability $p_{\mathrm{blank}}$

\Statex \textbf{Phase 2: adapt planner and executor to the frozen abstractor}
\State Freeze $\psi$; initialize $\theta$ and $\phi^{(1)},\dots,\phi^{(N_E)}$ independently at
       random
\For{$t=1,\dots,\max\!\left(T_2^{P},T_2^{E}\right)$}
  \State Sample $\{(x_\beta,y_\beta)\}_{\beta=1}^{B_2}\sim\mathcal{D}$
  \State Sample one plan per instance:
         $w_\beta \sim A_\psi(\cdot\mid x_\beta,y_\beta)$ at temperature $\tau$
  \If{$t \le T_2^{P}$}
    \State $\theta \gets \adamw{\theta}{\nabla_\theta \tfrac{1}{B_2}\sum_\beta
           \Lp(x_\beta,y_\beta,w_\beta)}{\eta_\theta^{(2)}}$
           \Comment{distillation; $A_\psi$ detached}
  \EndIf
  \If{$t \le T_2^{E}$}
    \For{$j=1,\dots,N_E$}
      \State $\phi^{(j)} \gets \adamw{\phi^{(j)}}{\nabla_{\phi^{(j)}} \tfrac{1}{B_2}\sum_\beta
             \Le\!\left(x_\beta,y_\beta,w_\beta;\phi^{(j)}\right)}{\eta_\phi^{(2)}}$
             \Comment{all replicas see the same rows}
    \EndFor
  \EndIf
  \If{$t = T_2^{E}$}
    \State $j^\star \gets \arg\max_{j} S\!\left(\phi^{(j)}\right)$; \quad
           $\phi \gets \phi^{(j^\star)}$
           \Comment{keep the best replica, discard the rest}
  \EndIf
\EndFor
\Statex \hfill $\triangleright$ typically $T_2^{E}\ll T_2^{P}$: the executor converges long
        before the planner

\Statex \textbf{Phase 3: joint training}
\State Unfreeze $\psi$
\For{$t=1,\dots,T_3$}
  \Statex \quad\textbf{(a) Abstractor update: GRPO $+$ pathwise KL gradient
          ($\theta,\phi$ held fixed)}
  \State Sample $\{(x_\beta,y_\beta)\}_{\beta=1}^{B_3}\sim\mathcal{D}$
  \For{$\beta=1,\dots,B_3$}
    \State Sample a group of $G$ plans
           $w_{\beta,1},\dots,w_{\beta,G}\sim A_\psi(\cdot\mid x_\beta,y_\beta)$
           at temperature $\tau$
    \State $R_{\beta,g} \gets -\bigl(\Lp(x_\beta,y_\beta,w_{\beta,g})
           + \lambda_E\,\Le(x_\beta,y_\beta,w_{\beta,g})\bigr)$, \quad $g=1,\dots,G$
           \Comment{no gradient}
    \State $\mu_\beta \gets \tfrac{1}{G}\sum_g R_{\beta,g}$, \quad
           $\sigma_\beta \gets \mathrm{std}_g\!\left(R_{\beta,g}\right)$
    \State $\hat{a}_{\beta,g} \gets (R_{\beta,g}-\mu_\beta)/(\sigma_\beta+\varepsilon)$
           \Comment{group-normalized advantage}
    \State $c_\beta \gets \dfrac{G-1}{G}\cdot\dfrac{1}{\sigma_\beta+\varepsilon}$
           \Comment{unbiased and matches the GRPO advantage scale}
  \EndFor
  \State $\displaystyle \ell_{\mathrm{pg}} \gets
         -\frac{1}{B_3 G}\sum_{\beta,g} \hat{a}_{\beta,g}\,
         \log A_\psi\!\left(w_{\beta,g}\mid x_\beta,y_\beta\right)$
         \Comment{score-function term}
  \State $\displaystyle \ell_{\mathrm{kl}} \gets
         \frac{1}{B_3 G}\sum_{\beta,g} c_\beta\,\Lp(x_\beta,y_\beta,w_{\beta,g})$
         \Comment{pathwise term; $\nabla$ w.r.t.\ $\psi$ only, $\theta$ detached}
  \State $\psi \gets \adamw{\psi}{\nabla_\psi\!\left(\ell_{\mathrm{pg}}
         +\ell_{\mathrm{kl}}\right)}{\eta_\psi^{(3)}}$
  \Statex \quad\textbf{(b) Planner / executor update: $\psi$ held fixed}
  \State Sample $\{(x'_\beta,y'_\beta)\}_{\beta=1}^{B_{PE}}\sim\mathcal{D}$
         \Comment{fresh, independent of (a)}
  \State Sample $w'_\beta \sim A_\psi(\cdot\mid x'_\beta,y'_\beta)$ at temperature $\tau$
  \State $\theta \gets \adamw{\theta}{\nabla_\theta \tfrac{1}{B_{PE}}\sum_\beta
         \Lp(x'_\beta,y'_\beta,w'_\beta)}{\eta_\theta^{(3)}}$
  \State $\phi \gets \adamw{\phi}{\nabla_\phi \tfrac{1}{B_{PE}}\sum_\beta
         \Le(x'_\beta,y'_\beta,w'_\beta)}{\eta_\phi^{(3)}}$
\EndFor
\State \Return $A_\psi,\ P_\theta,\ E_\phi$
\Statex

\Statex \textbf{Inference} \quad\textit{($A_\psi$ is discarded)}
\State $w \sim P_\theta(\cdot\mid x)$ at temperature $\tau_{\mathrm{eval}}$
       \Comment{$L$ autoregressive steps}
\State $\hat{y} \gets \arg\max$-decode $E_\phi(\cdot\mid x,w)$
       \Comment{$k$ greedy steps}

\end{algorithmic}
\vspace{3pt}\hrule\medskip

In this section we experimentally validate the separation between the APE system and planless model on a PlantedClique task. For the planless baseline, we use standard SFT training on the input-output pairs.
We report two sets of experiments. The first follows the training recipe prescribed by the theory, at a fixed size, and reports greedy accuracies. The second studies how performance scales with the answer length under matched training budgets, and introduces a simpler optimisation procedure for the APE loss that is cheaper and more stable.

\paragraph{Problem setup.}
We consider a planted-clique search problem with parameters $n$, $k_1$ and $k_2$: the first experiment uses $n=128$, $k_1=8$, $k_2=2$, and the scaling experiments below use $n=600$, $k_1\in\{6,\dots,12\}$ and $k_2\in\{3,\dots,6\}$. The vertex set
$V=\{0,\dots,n-1\}$ is split once and for all into a first half
$S=\{0,\dots,n/2-1\}$ and a second half $G\setminus S$; this split is fixed across
instances and known to the model. The goal is to find a $(k_1 + k_2)$-clique that contains $k_1$ vertices in $S$, and $k_2$ vertices in $G\setminus S$.
A graph instance is generated by drawing every edge \emph{not} contained in $S$ as an i.i.d.\ $\mathrm{Bernoulli}(1/2)$ and
forcing $S$ to be complete.
Given a drawn graph, we label the target by a randomised grow-and-extend search: starting
from a uniformly random vertex of $G\setminus S$, we repeatedly add a vertex adjacent to
all those chosen so far until $k_2$ of them form a clique $T_{G\setminus S}$, then accept
the attempt if this clique has at least $k_1$ common neighbours in $S$ and draw $T_S$
uniformly among them. Failed attempts are retried from scratch on the same graph and, after $100$
failures, on a freshly drawn one; at $n=128$, $k_1=8$, $k_2=2$ the first attempt
essentially always succeeds. The label is constructed by outputing $T_S$ first, followed by $T_{G\setminus S}$.

\paragraph{Model architecture.}
The SFT baseline and all three APE modules ($A$, $P$, $M$) share one architecture with
independent weights, so that comparisons isolate the training method: a single
transformer stack over \emph{vertex} tokens, in which the graph enters only once, at the
input embedding. The graph is presented as its adjacency matrix
$\mathbf{X}\in\{0,1\}^{n\times n}$ with the diagonal and the intra-$S$ block zeroed
(those entries are deterministic, hence uninformative), and every vertex becomes
exactly one token, so the input length is $n$ irrespective of the number of edges.
Each vertex carries a \emph{fixed}, non-trainable identity code $q_v\in\mathbb{R}^{d}$ ---
the $v$-th row of an orthogonal matrix obtained by a seeded QR factorisation of a
Gaussian matrix, with $d\ge n$ so that the $q_v$ are mutually orthonormal --- and its token
adds two \emph{separately} projected terms, one of its own code and one of a
degree-normalised sum of its neighbours' codes:
\begin{equation}
  h_v \;=\; W_{\mathrm{self}}\, q_v \;+\; W_{\mathrm{nbr}}\,
  \frac{1}{\sqrt{\max(1,\deg v)}}\sum_{u\in N(v)} q_u \;+\; b \;+\; s_{\mathrm{graph}},
  \label{eq:onehop}
\end{equation}
where $W_{\mathrm{self}},W_{\mathrm{nbr}}\in\mathbb{R}^{H\times d}$ are learned, $H$ is
the model width, and $s_{\mathrm{graph}}$ is a learned segment embedding. The adjacency
never modulates the attention scores, so structure is a pure input feature.

The $n$ vertex tokens are followed by the answer stream, and both are processed by one
pre-LayerNorm Transformer stack under a prefix-LM mask: vertex tokens attend to one
another bidirectionally, answer tokens attend causally to earlier answer tokens and to
all vertex tokens, and vertex tokens never attend to the answer. Vertex tokens receive
no positional signal, their order being meaningless, whereas answer tokens receive a
learned absolute position embedding and a second segment embedding. Answer-side
vertices use their own learned embedding matrix, tied to the vertex block of the output
head, while the special tokens have separate embeddings and output projection. Answers
are decoded autoregressively as exactly $k_1+k_2$ vertex tokens, with no
end-of-sequence symbol. We use $H=d=256$, $8$ layers, $4$ heads, feed-forward width
$1024$, GELU activations and no dropout, giving $6.5$M parameters per module.

\subsection{\texorpdfstring{Theory-prescribed training recipe}{Theory-prescribed training recipe}}
\paragraph{Training setup.}
We formalise the APE training algorithm used for our experiment in Algorithm \ref{alg:ape}.
The hyperparameters used for our experiment are provided in Table \ref{tab:ape-hparams}.
The training time for both APE and SFT training is approximately 35-40 hours on 8 H100 GPUs.
This recipe follows what the theory prescribes (Section~\ref{sec:ape-mixed-clique}): the abstractor is first trained to reproduce the output with randomly blanked slots (Phase~1), the planner and the executor are then adapted to the frozen abstractor (Phase~2), and only afterwards are the three models trained jointly on the APE objective (Phase~3). The heuristic analysis explains why this order is needed: from a random initialisation of all three models, ``no plan'' is a local minimum of the loss, whereas starting from an abstractor that copies the output lets the plan emerge.

\begin{figure}[t]
  \centering
  \includegraphics[width=0.49\linewidth]{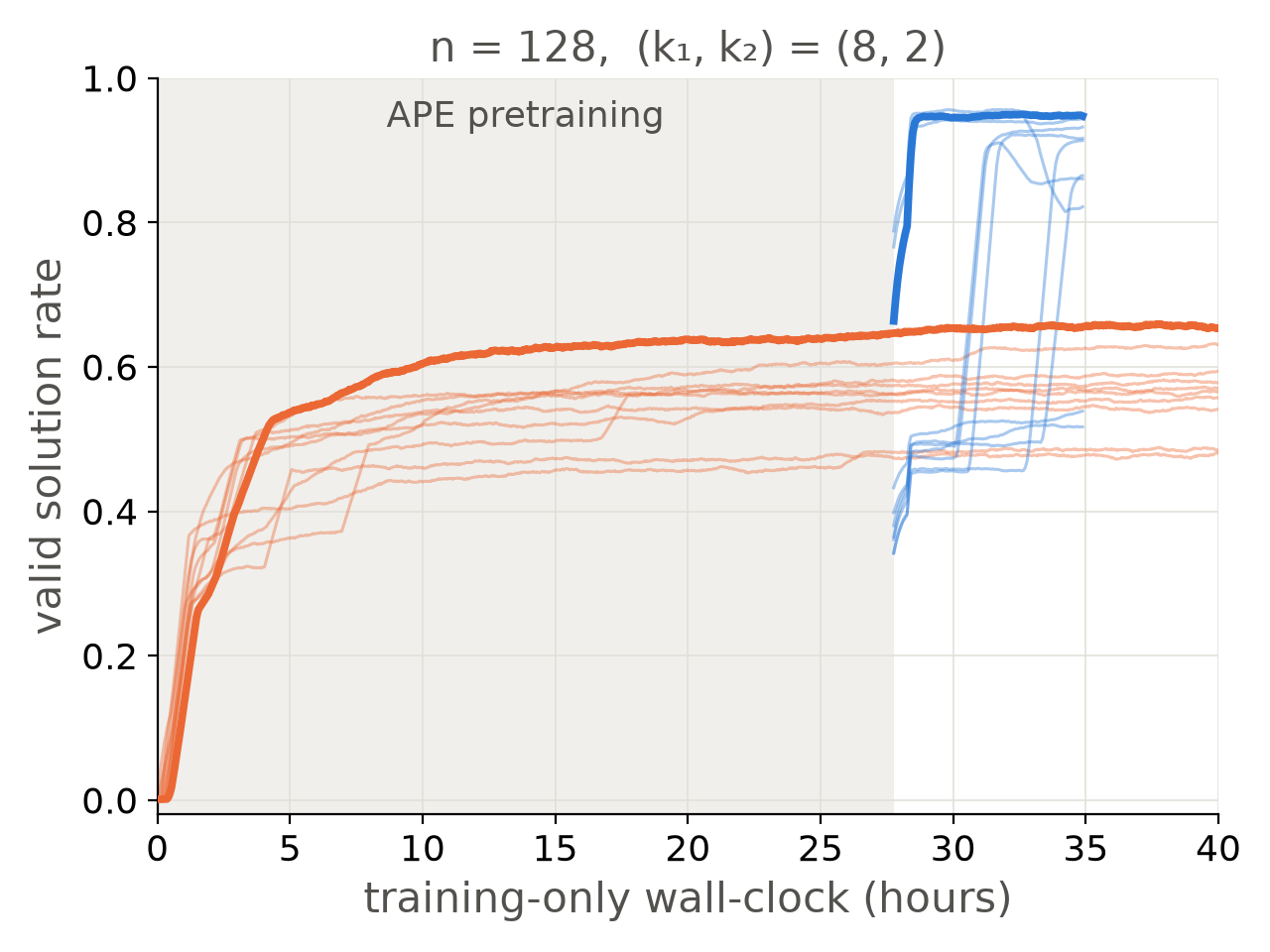}\hfill
  \includegraphics[width=0.49\linewidth]{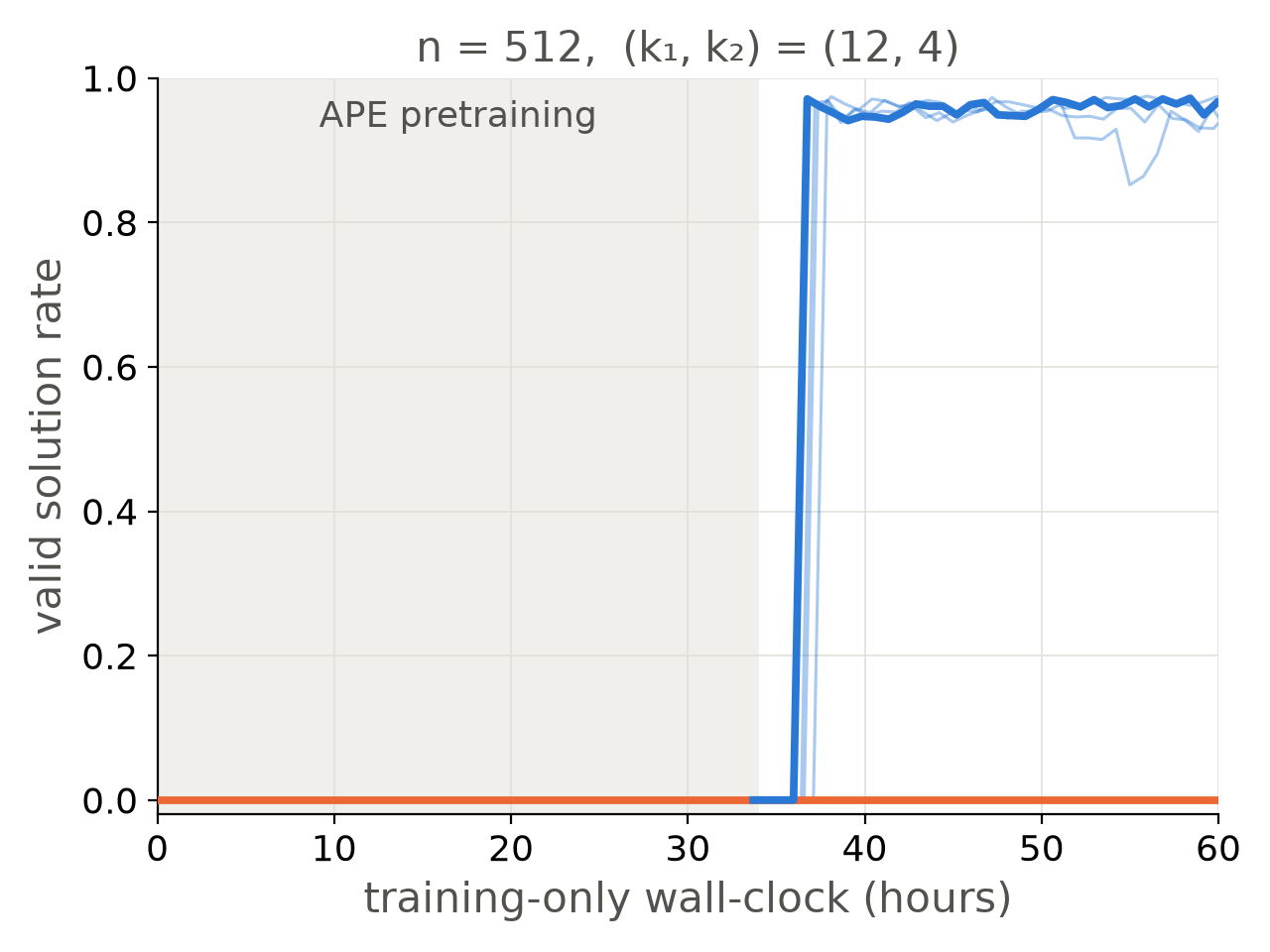}\\[2pt]
  \includegraphics[width=0.95\linewidth]{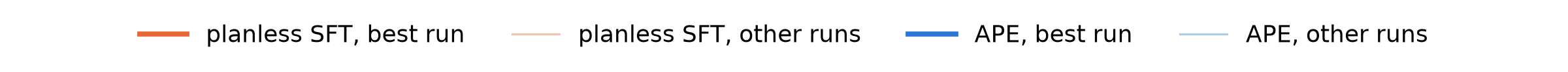}
  \caption{\textbf{Accuracy vs.\ training cost on planted clique.} Valid solution rate against training wall-clock hours for APE (blue) and end-to-end SFT (orange). \emph{Left:} $n=128$, $k_1 = 8$, $k_2 = 2$. \emph{Right:} $n=512$, $k_1=12$, $k_2=4$. In both panels curves are a $1$\,h centred moving average, the bold line is the run with the highest final score and thin lines are the remaining runs. The shaded region marks the APE pretraining: Phase~1 of pretraining Abstractor and Phase~2 of adapting the Planner and Executor to the frozen Abstractor; they are charged to APE before Phase~3 of joint training logs its first evaluation ($27.8$\,h at $n=128$, about $34$\,h at $n=512$).}
  \label{fig:ape-vs-sft}
\end{figure}

\paragraph{APE outperforms SFT at equal training cost.}
Figure \ref{fig:ape-vs-sft} (left) compares APE with a direct SFT baseline on planted clique at
$n=128$, plotting the valid solution rate (one-hour moving average) against training-only
wall-clock time for ten seeds of each method. The budgets are matched end to end: APE's clock
includes Phases~1 and~2, during which the deployed planner--executor path is not yet
evaluated (shaded region), so APE's curves only begin once joint training starts at
$\approx\!27.5$~h. The best APE run reaches a valid solution rate of $94.8\%$ against $65.4\%$
for the best SFT run, an absolute improvement of $29.4\%$ ($45.0\%$ relative). The gap is not
an isolated outlier: 8/10 APE seeds finish above 80\%, significantly surpassing \emph{every} SFT seed. APE's gains also arrive abruptly --- a run sits near
its initial rate for hours and then jumps by $0.2$--$0.4$ within a fraction of an hour --- a signature absent from the SFT curves, which
improve smoothly and plateau early.

The remaining 2/10 APE seeds, however, failed to converge and finished within the SFT range. Analysis showed that for these runs the planner failed to learn to check the \textit{connectivity} of the $k_2 = 2$ vertices from $G\setminus S$ in the plan, outputting a connected pair or not nearly at random.
Identifying how to make the convergence more robust is an important direction for future work on APE.

The same picture appears, more sharply, at a larger size, $n=512$ with $(k_1,k_2)=(12,4)$ (right panel of Figure~\ref{fig:ape-vs-sft}): planless SFT with the default answer order stays at a valid solution rate of $0$ for the whole run on all eight seeds, while APE, after its pretraining phases, jumps from $0$ to about $0.95$ and ends between $0.92$ and $0.97$ on all four runs.

\begin{table}[t]
\centering
\caption{APE hyperparameters used in our experiments. Superscripts index the training
phase of Algorithm~\ref{alg:ape}.}
\label{tab:ape-hparams}
\begin{tabular}{@{}llp{0.46\linewidth}@{}}
\toprule
Symbol & Value & Description \\
\midrule
\multicolumn{3}{@{}l}{\emph{Shared}}\\
$\tau$      & $1.0$ & temperature for all plan sampling \\
$\kappa$    & $1.0$ & gradient-norm clip \\
\midrule
\multicolumn{3}{@{}l}{\emph{Phase 1 --- abstractor pretraining}}\\
$T_1$                  & $10{,}000$          & SFT steps on randomly blanked plans \\
$p_{\mathrm{blank}}$   & $0.5$               & probability of blanking a plan slot \\
$B_1$                  & $1024$              & batch size \\
$\eta_\psi^{(1)}$      & $3\times10^{-4}$    & abstractor learning rate \\
\midrule
\multicolumn{3}{@{}l}{\emph{Phase 2 --- planner / executor adaptation}}\\
$T_2^{P}$              & $1{,}000{,}000$     & planner distillation steps \\
$T_2^{E}$              & $25{,}000$          & executor steps \\
$N_E$                  & $4$                 & executor replicas; best is kept \\
$B_2$                  & $1024$              & batch size \\
$\eta_\theta^{(2)}$    & $3\times10^{-4}$    & planner learning rate \\
$\eta_\phi^{(2)}$      & $3\times10^{-4}$    & executor learning rate \\
\midrule
\multicolumn{3}{@{}l}{\emph{Phase 3 --- joint training}}\\
$T_3$                  & $100{,}000$         & joint steps \\
$B_3$                  & $64$                & instances per abstractor (GRPO) step \\
$G$                    & $16$                & plans sampled per instance \\
$B_{PE}$               & $1024$              & batch size for planner/executor step \\
$\lambda_E$            & $1.0$              & weight on $\Le$ in the abstractor's reward \\
$\varepsilon$          & $10^{-6}$           & advantage-denominator floor \\
$\eta_\psi^{(3)}$      & $3\times10^{-5}$    & abstractor learning rate \\
$\eta_\theta^{(3)}$    & $3\times10^{-4}$    & planner learning rate \\
$\eta_\phi^{(3)}$      & $3\times10^{-5}$    & executor learning rate \\
\bottomrule
\end{tabular}
\end{table}

\subsection{Scaling experiments}
The experiment above applies the theory's recipe. We now study how the methods behave as the answer grows. The task is the same planted-clique problem, now at $n=600$. We report budgets of $B=16$ and $B=32$.
All parameters, for training and for inference, are tuned on one seed, and the full pipeline is then rerun with them on fresh seeds; all numbers are on fresh graphs, and the curves show the mean over seeds with a band of one sample standard deviation.

\paragraph{Methods.}
(i) \emph{Planless SFT}: cross-entropy on the answer, with a learning-rate schedule tuned once and the temperature tuned per cell. (ii) \emph{Planning SFT}: SFT on the sequences $\langle x\rangle\,\langle z\rangle\,\langle y\rangle$, that is, the graph, then a synthetic plan $z$, then the answer $y$, with the cross-entropy loss on the plan and on the answer (not on the plans alone). The synthetic plan $z$ is a random subset of the answer vertices, of random size, written in random order, so that it carries no information about which vertices lie in $S$ or in $G\setminus S$. (iii) \emph{APE}: the optimisation procedure below.

\paragraph{A simple optimisation procedure for APE.}
The convergence of the three-phase recipe of the first experiment is not always reliable: 2 of 10 seeds did not converge at $n=128$, and in the settings tested here ($n=600$) it was less reliable still. We therefore minimise the APE loss by a simpler alternating minimisation with one network that serves as planner $P$, executor $E$ and abstractor $q$ (the abstractor reads $y$ before writing the plan). For fixed $(P,E)$ the optimal abstractor is the tempered posterior $A^\star(w)\propto P(w\mid x)\,E(y\mid x,w)^{1/(1+\delta)}$ and the loss profiles to $-(1+\delta)\log\sum_w P(w\mid x)E(y\mid x,w)^{1/(1+\delta)}$. For each training pair $(x,y)$ we draw $K$ plans $z_1,\dots,z_K$ from the mixture $q_{\mathrm{mix}}=\alpha\,s_{\mathrm{syn}}+(1-\alpha)\,q(\cdot\mid x,y)$, where $s_{\mathrm{syn}}$ is the synthetic-plan distribution of (ii), compute self-normalised importance weights
\[
w_i\;\propto\;\frac{P(z_i\mid x)\,E(y\mid x,z_i)^{1/(1+\delta)}}{q_{\mathrm{mix}}(z_i)},\qquad \textstyle\sum_i w_i=1,
\]
and take a gradient step (weights treated as constants) on
\[
-\sum_{i=1}^{K} w_i\Big[(1+\delta)\log P(z_i\mid x)+\log E(y\mid x,z_i)+\log q(z_i\mid x,y)\Big].
\]
The abstractor $q$ is thus fit to the posterior $A^\star$ by a forward KL, the planner and executor by weighted likelihood. The synthetic share $\alpha$ \emph{decreases} during training, so the final model does not depend on synthetic plans, and $q$ is initialised by a short stage of cross-entropy on synthetic plans. No verifier is used.

\paragraph{Bridging SFT and APE with GRPO.}
As a simpler bridge between planning SFT and APE, we also tried GRPO on the plan, starting from planning SFT. Like APE, it uses no verifier: the reward is computed from $(x,y)$ only. Rewarding a plan by checking that the sampled answer equals the reference $y_{\mathrm{ref}}$ does not work, since this essentially never happens: the reference is one of an astronomically large number of valid answers (the SFT model assigns it a probability of order $e^{-38}\approx10^{-17}$ already at $k_2=3$), so the reward is zero on every sample. A softer option is to reward the plan by how likely the executor makes the reference answer, $\log E(y_{\mathrm{ref}}\mid x,z)$, which is the negative cross-entropy. GRPO with this reward collapses: within a few hundred steps the plans shrink to zero or one vertex of chance content and the executor ignores them, so accuracy is that of the executor alone; the variants we tried and an explanation are in Appendix~\ref{app:ce-reward}.

\begin{figure}[t]
\centering
\includegraphics[width=0.49\linewidth]{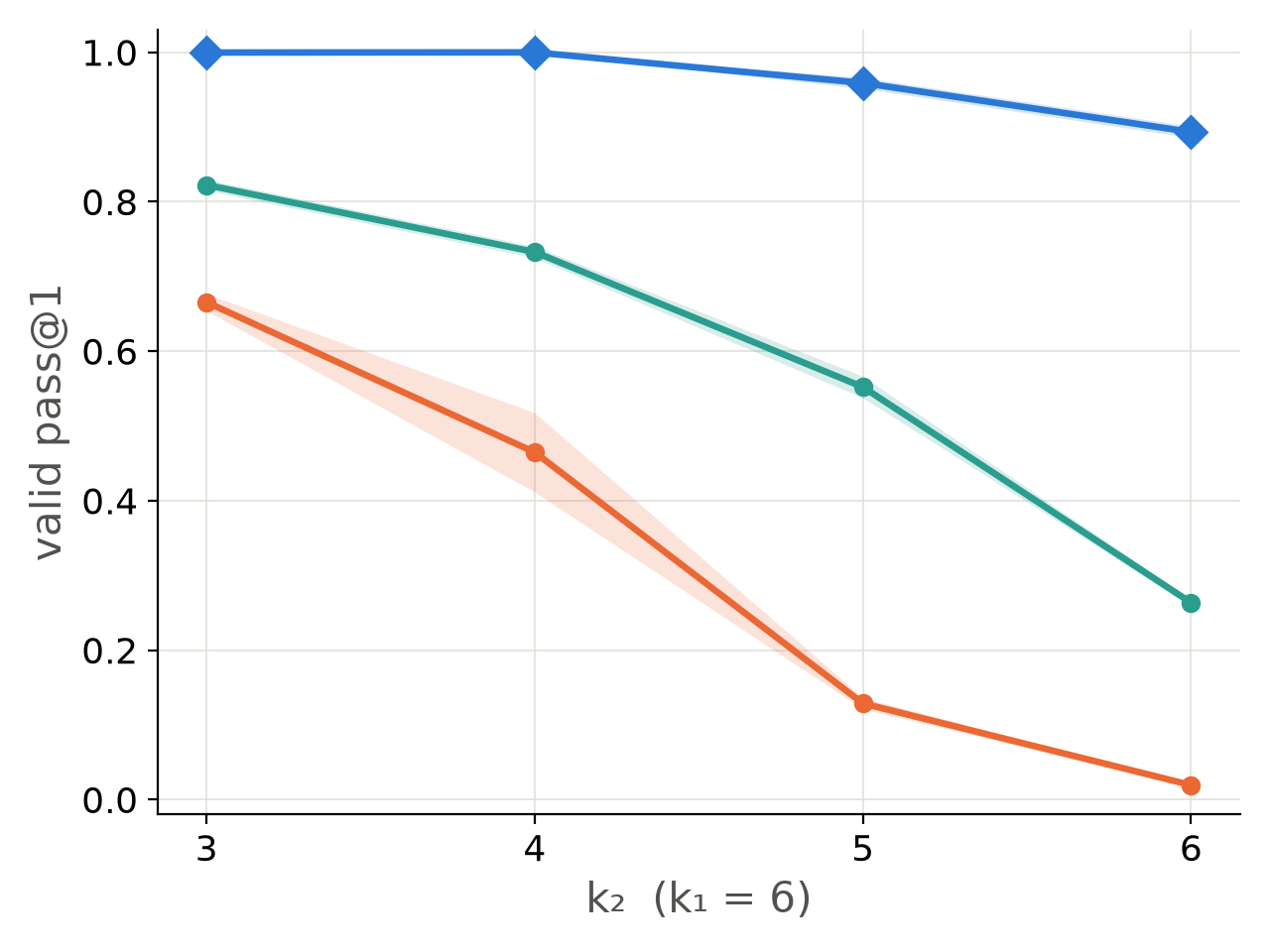}\hfill
\includegraphics[width=0.49\linewidth]{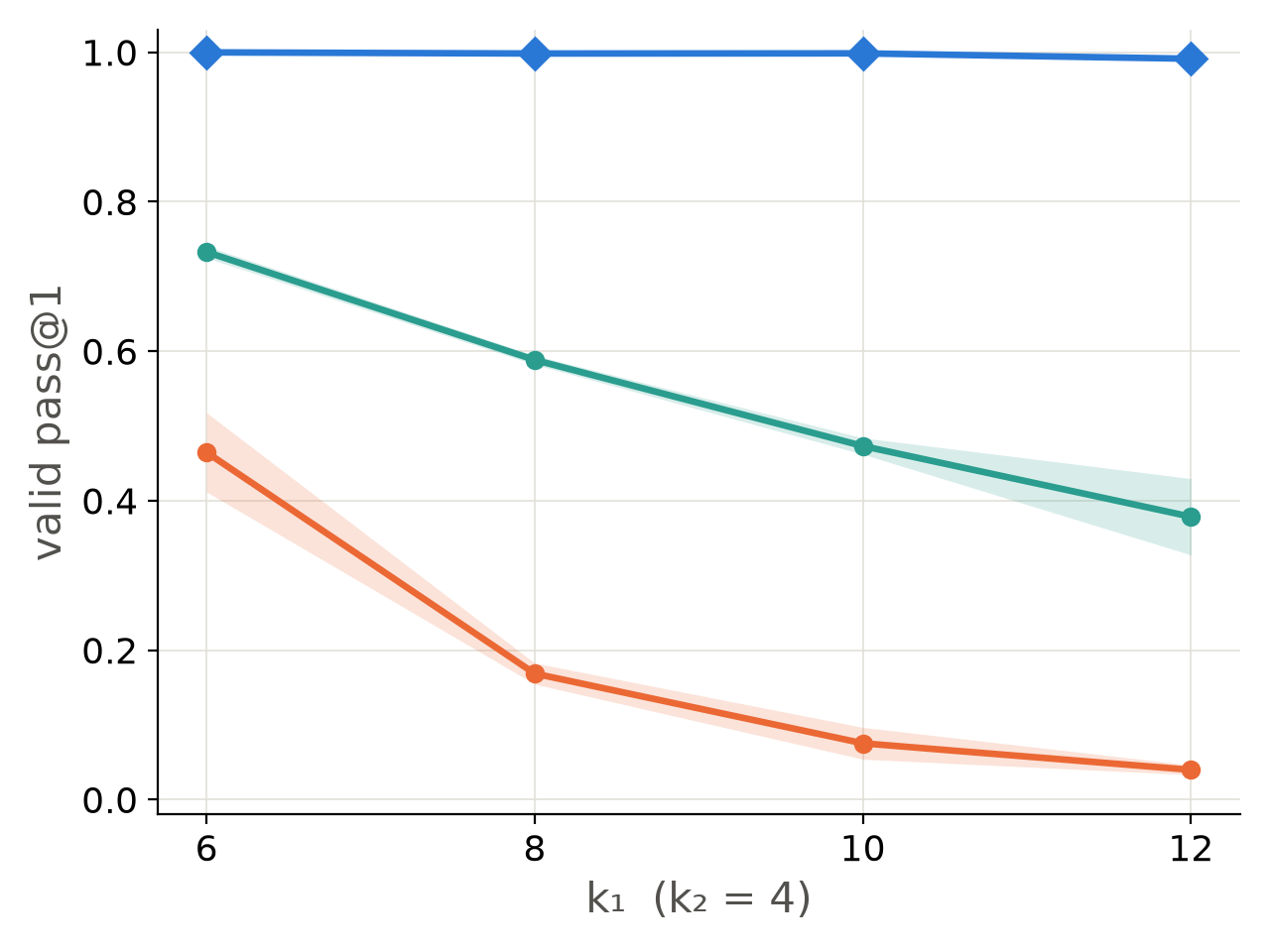}\\[2pt]
\includegraphics[width=0.6\linewidth]{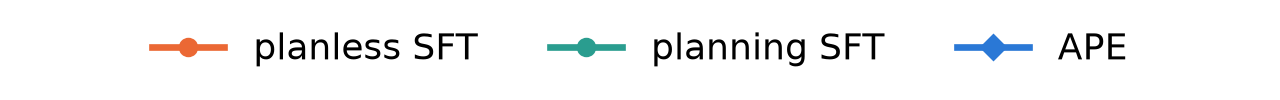}
\caption{Valid pass@1 at $n=600$ and training budget $B=32$. \emph{Left:} versus $k_2$ at $k_1=6$. \emph{Right:} versus $k_1$ at $k_2=4$. Mean over four seeds with a band of one sample standard deviation.}
\label{fig:scaling}
\end{figure}

\paragraph{Results.}
Figure~\ref{fig:scaling} (left) shows the valid pass@1 at $B=32$ as $k_2$ grows. Planless SFT degrades quickly, from $0.67$ at $k_2=3$ to $0.02$ at $k_2=6$. Planning SFT falls more slowly ($0.82$ to $0.26$) but it also degrades. APE, trained only from input--output pairs, reaches $1.0,1.0,0.96,0.89$ for $k_2=3,\dots,6$. The difference between $B=16$ and $B=32$ is small for planning SFT and for APE.
APE is also more stable than the three-phase recipe: with the procedure above every one of four seeds is above $0.88$ at every $k_2$ (standard deviation at most $0.01$ at $B=32$).

Figure~\ref{fig:scaling} (right) shows the same comparison as the number of vertices $k_1$ of the planted clique grows at $k_2=4$. Planless SFT falls from $0.47$ at $k_1=6$ to $0.04$ at $k_1=12$ and planning SFT from $0.73$ to $0.38$, while APE stays at $0.99$ or above ($1.0,\,0.998,\,0.998,\,0.991$ for $k_1=6,8,10,12$). Together, the two plots show that, within the same compute budget and without a verifier, APE raises the performance to almost perfect where both SFT baselines degrade.

\section{Related work}\label{sec:related}

We organise the related work around three questions: why planning is needed (computational limits of autoregressive generation), how plans are represented and executed (chain-of-thought, planner--executor and learned-plan models), and how plans can be learned without plan supervision (variational and answer-conditioned reasoning, and information bottlenecks). For background, see \cite{vinyals2015pointer,kool2019attention} on neural algorithmic reasoning and combinatorial optimization, and \cite{jerrum1992large,alon1998finding,hirahara2024planted} on the planted-clique hardness results on which our separation builds.

\subsection{Why planning is needed: computational limits of autoregressive generation}
Lin et al.\ analyze computational limitations of autoregressive models and alternatives based on latent variables \cite{lin2021limitations}. Bachmann and Nagarajan separate teacher-forced next-token failures from autoregressive error accumulation and show that their path-star task can be learned through a suitable curriculum or multi-token objective \cite{pitfallsNT}. Kambhampati et al.\ argue for combining LLMs with external planners or verifiers, while subsequent work evaluates how LRMs change empirical planning performance \cite{kambhampati2024llms,valmeekam2024lrms}. Our lower bounds ask a different question: after abstracting away optimization, can any efficient model with the specified next-token interface match the target distribution?

A second line of work asks what intermediate computation buys. Chain of thought provably raises the expressive power of transformers: with enough steps they move from constant-depth circuits towards polynomial time \cite{merrill2024expressive,li2024cotserial,feng2023mystery}, and next-token predictors trained on data that contains the intermediate steps are universal learners \cite{malach2023universal}. Sub-task decomposition makes otherwise unlearnable compositions learnable \cite{wies2023subtask}. All of these assume that the intermediate computation is supervised. Without it, next-token training struggles to learn to search in graphs \cite{saparov2025search}, fails on the path-star task for reasons of limited supervision \cite{frydenlund2024pathstar}, and breaks down as compositional depth grows \cite{dziri2023faith}; fixes such as backward or bidirectional prediction change the training objective \cite{hu2025belief}. Our separations differ in kind from expressivity results: they hold for learning and sampling under the next-token interface, conditionally on the planted-clique conjecture, and the APE then shows that the missing plan can be learned from input--output pairs alone.

\par

\subsection{Representing and executing plans}
Classical planning and graph search separate the computation of a path or policy from its execution \cite{dijkstra1959note,hart1968formal}. Model-based reinforcement learning similarly plans through a learned or known dynamics model, as in Dyna, Monte Carlo tree search, AlphaGo, and MuZero \cite{sutton1990dyna,kocsis2006bandit,silver2016mastering,schrittwieser2020mastering}. Hierarchical RL introduces temporally extended actions, subgoals, or options that guide lower-level behavior \cite{dayan1993feudal,sutton1999between,dietterich2000hierarchical}. These systems motivate our treatment of a plan as persistent high-level state.

Scratchpads, CoT prompting, self-consistency, Tree of Thoughts, ReAct, Toolformer, and Reflexion add intermediate computation, search, or state to language-model inference \cite{nye2021show,wei2022chain,wang2022self,yao2023tree,yao2022react,schick2023toolformer,shinn2023reflexion}. OpenAI's o1 reports large-scale RL for learning internal CoT, and DeepSeek-R1 demonstrates the emergence of long-form reasoning under RL with verifiable rewards and multi-stage post-training \cite{openai2024o1,deepseek2025r1}. Test-time scaling work studies how additional sampling, search, or verifier-guided computation can outperform simple greedy decoding \cite{snell2024testtime}. Under our definitions, these are planning mechanisms whenever the intermediate computation persists and conditions subsequent answer generation.

Language models have been used to generate high-level plans for embodied or long-horizon tasks \cite{huang2022zeroshotplanner}. Plan-and-Act explicitly separates the planner and executor and constructs synthetic plan annotations for training \cite{erdogan2025planact}. This is close to the deployed planner--executor portion of an \APE{}. The difference is that an \APE{} does not assume a plan annotator or a pre-existing planner that can label trajectories: its abstractor learns the latent plan jointly from input--output samples.

Several language-model works learn a plan or a coarse representation before the text. Mai et al.\ train a planner that predicts a latent plan for the next chunk of text and condition the language model on it \cite{mai2024plan}; planning tokens are discrete latent codes inserted before reasoning steps \cite{wang2024planningtokens}; Semformer trains the model to predict a latent semantic summary of its response, which solves the path-star task \cite{yin2024semformer}; Coconut feeds hidden states back as continuous thoughts, and pause tokens give extra computation without carrying content \cite{hao2024coconut,goyal2024pause}. Story generation conditions on a skeleton, keywords or an entity plan produced first \cite{fan2019structuring,yao2019planandwrite}. These plans are fixed by heuristics or extractors, or are a free summary of the output, and none of them asks the planner to reproduce only what the abstractor could not have inferred from the input. APE learns the plan, as well as the planner and the executor, from the solutions alone, and its planner is trained to predict it.

\subsection{Learning plans without plan supervision}
Outcome verifiers and process-reward signals provide direct supervision for generated solutions or intermediate steps \cite{cobbe2021verifiers,lightman2023verify}. STaR bootstraps rationales that lead to correct answers, while Quiet-STaR trains token-level thoughts by whether they improve prediction of future text \cite{zelikman2022star,zelikman2024quietstar}. TRICE treats CoT as a latent variable and approximates the posterior over rationales conditioned on the correct answer using MCMC-EM \cite{phan2023latentcot}. JEPO likewise uses a latent-CoT evidence-bound objective to extend RL-style reasoning training to outputs that are difficult to verify \cite{tang2025unverifiable}.
A recent line of work treats the reasoning trace as a latent variable and trains a posterior that sees the reference answer, which is the closest family to APE. Variational Reasoning optimises the ELBO with a separate posterior network, over the answers accepted by a verifier \cite{zhou2025variational}. RAVR writes the same ELBO for a single reference answer with one language model in all three roles, which is the APE objective at $\delta=0$, but trains an improvement-weighted reward instead \cite{lin2025ravr}. CoVRL samples from a mixture of prior and posterior \cite{wen2026covrl}. RL Teachers penalise the teacher by a KL to a question-only student with weight $3$, the nearest analogue of $1+\delta>1$, but the student is frozen and nothing is deployed \cite{cetin2025rlt}. $\pi$-Distill uses privileged information such as an agent's actions and an environment reward \cite{penaloza2026privileged}, and AMVL uses bidirectional KL terms on continuous latents \cite{li2026amvl}.

APE differs in three ways. These objectives are the $\delta=0$ ELBO or heuristic variants, and they limit answer leakage by prompts, filters or ad hoc KL terms; APE weights $\mathrm{KL}(A\Vert P)$ by $1+\delta$, so the optimal abstractor is the tempered posterior $A^\star\propto P\,E^{1/(1+\delta)}$ and information that the planner cannot predict from $x$ is penalised. It uses only input--output pairs, with no verifier or task reward, and deploys the planner and executor. And it comes with the computational separation results of this paper.

Autoregressive language modeling induces a distribution over complete outputs through token-level likelihood \cite{bengio2003neural,vaswani2017attention}. Variational autoencoders introduce an inference model and latent code, balancing reconstruction against a KL regularizer \cite{kingma2013autoencoding}; the variational information bottleneck similarly trades predictive information against compression \cite{alemi2017deepvib}. The \APE{} loss belongs to this broad family, but the latent variable has the role of a solution strategy: it stores a plan or computation that can be reused across output steps. The coefficient greater than one discourages the abstractor from encoding sample-specific bits that the planner cannot infer from $x$.

The $\mathrm{KL}$ weight has a rate--distortion reading: the KL is the rate of the code, the reconstruction term the distortion, and the weight picks a point on the frontier \cite{alemi2018brokenelbo}; weights larger than one are used in $\beta$-VAEs, mainly to disentangle \cite{burgess2018betavae}. The opposite failure, posterior collapse, in which a strong autoregressive decoder ignores the latent, was documented for text \cite{bowman2016continuous}; it is the opposite of the answer leakage that the weight $1+\delta$ is meant to limit. In APE the KL is taken against a learned conditional prior $P(w\mid x)$, so only the information that cannot be predicted from $x$ is charged.

\section{Discussion and open problems}

\paragraph{Empirical comparison with LRMs.}
The most direct next experiment is not simply an \APE{} versus a plain LLM, but \APE{}\textsc{s} versus strong LRM training pipelines under controlled supervision. The comparisons should vary whether a verifiable reward is available, whether multiple outputs are valid, and how often the initial policy succeeds. Our hypothesis is that verifier-based RL will be strongest when rewards are trustworthy and exploration already reaches valid solutions, whereas answer-conditioned abstraction will be especially valuable in the low-success, answer-only regime. A hybrid that starts with an \APE{} and then applies RL to the resulting planning model is a particularly important baseline.

\paragraph{What should count as a plan?}
The objective identifies plans through usefulness and predictability, not through human interpretability or uniqueness. Multiple latent representations may induce the same deployed distribution, and some may be difficult to inspect. Additional structural priors---short horizons, modular plan languages, causal interventions on plan tokens, or explicit correspondence between plan segments and output segments---could improve identifiability without assuming plan labels.

\paragraph{Optimization and initialization.}
The formal mixed-clique result relies on a simplified architecture, staged training, and an initialization near a noisy-copy solution. Establishing broader convergence guarantees, or designing robust practical procedures that avoid both the no-plan and copy-the-answer optima, is central to turning the objective into a general training method.

\paragraph{Beyond strictly planless models.}
The planless definition deliberately forbids a persistent hidden state other than the emitted output. Practical systems occupy a continuum: bounded scratch memory, recurrent state, cached tool results, or periodically refreshed plans. Extending the lower bounds to a state budget $b$ would quantify how much persistent information is required and would permit sharper comparisons among standard LLMs, LRMs, and modular planning systems.

\paragraph{Further separation tasks.}
The mixed-clique theorem is conditional on an average-case hardness conjecture, while the shopping and Manhattan-skydive results use more explicit resource restrictions. It would be useful to find natural tasks with unconditional polynomial-time separations, and to characterize when likelihood-optimal generation aligns with validity rather than rewarding a model that spreads mass over locally plausible but globally invalid continuations.

\section{Extension: Hierarchical \APE{}\textsc{s}}\label{sec:hierarchical-ape}

The basic \APE{} formulation learns a single plan $W$, but many difficult tasks contain useful structure at several scales. A scientific solution may depend on a high-level hypothesis or mechanism, a middle-level experimental or proof strategy, and lower-level calculations or tool calls. A long-horizon personal-assistance task may similarly require a global objective and persistent constraints, subplans for search, communication, scheduling, or booking, and concrete tool calls that must be revised as new observations arrive. A single flat plan can encode all of this in principle, but forcing one latent representation to serve every horizon can obscure credit assignment and make it difficult to decide which information should persist globally and which should be recomputed locally.

A hierarchical \APE{} replaces one abstractor--planner pair with $L$ coordinated pairs. Let $W^{(L)}$ denote the coarsest solution strategy and $W^{(1)}$ the finest-grained plan. One natural top-down factorization is
\begin{align}
A(w^{(1:L)}\mid x,y)
&=A_L(w^{(L)}\mid x,y)
  \prod_{\ell=1}^{L-1}
  A_\ell\bigl(w^{(\ell)}\mid x,y,w^{(\ell+1:L)}\bigr),
\\
P(w^{(1:L)}\mid x)
&=P_L(w^{(L)}\mid x)
  \prod_{\ell=1}^{L-1}
  P_\ell\bigl(w^{(\ell)}\mid x,w^{(\ell+1:L)}\bigr).
\end{align}
During training, each abstractor $A_\ell$ uses the completed solution to infer the plan appropriate to its level, conditioned on any coarser strategies. Each planner $P_\ell$ learns to reproduce that level using only the problem and the coarser plans available at inference. Deployment proceeds top-down: generate the global solution strategy, refine it into subproblem-level plans, and then generate the local plan or actions used by the executor. The executor may condition on the complete tuple $W^{(1:L)}$, or the executor could simply execute the finest-grained plan.

A direct hierarchical analogue of the \APE{} objective is
\begin{align}
\mathcal{L}_{\mathrm{hier}}
:=\E_{(x,y)\sim\mathcal D}\E_{w^{(1:L)}\sim A(\cdot\mid x,y)}
\Bigg[&-\log E\bigl(y\mid x,w^{(1:L)}\bigr) \\
&+\sum_{\ell=1}^{L}(1+\delta_\ell)
\KL\!\left(
A_\ell(\cdot\mid x,y,w^{(\ell+1:L)})
\,\middle\|\,
P_\ell(\cdot\mid x,w^{(\ell+1:L)})
\right)\Bigg],
\end{align}
where $w^{(L+1:L)}$ is empty and $\delta_\ell\ge 0$. By the chain rule for KL divergence, the unweighted sum of the levelwise terms is the KL divergence between the joint abstractor and joint planner. Consequently, when every coefficient is at least one, the soundness argument for the original objective continues to apply after treating $(W^{(L)},\ldots,W^{(1)})$ as the joint plan. The main new questions are therefore not representational soundness, but optimization, specialization, and the allocation of information across levels.

For the hierarchy to be substantive, different levels should have different operational roles. The coarsest plan may persist for the entire episode and encode a hypothesis, objective, or global constraint set. Intermediate plans may decompose the task into experiments, proof obligations, or tool-using subroutines. Fine plans may govern only a short output region or a few environment interactions and may be refreshed after new evidence arrives. Level-specific bottlenecks, token budgets, computational budgets, update frequencies, or explicit alignment between plan segments and subproblems can discourage adjacent levels from redundantly encoding the same information. This also connects hierarchical \APE{}\textsc{s} to interleaved planning: high-level solution strategies can remain stable while lower-level plans are revised in response to tool outputs or experimental observations.

The two motivating domains make the potential benefit concrete. In scientific discovery, a high-level abstractor could infer a candidate mechanism from a successful result, a second level could infer the experimental or mathematical decomposition that tests it, and a lower level could infer the calculations and tool operations that realize that test. In personal assistance, the highest level could represent the user's objective, preferences, privacy constraints, and deadlines; intermediate levels could organize dependent subtasks across calendars, communication, search, and transactions; and lower levels could choose concrete calls and recovery actions. In both cases, the hierarchy preserves the central \APE{} direction of learning: each level abstracts backward from successful behavior during training and plans forward at deployment.

A hierarchy does not enlarge the unrestricted set of latent-variable models, because the tuple of all levels can always be flattened into one plan. Its possible advantage is computational and statistical: shorter-horizon modules may be easier to train, high-level commitments need not be repeatedly rediscovered, and credit can be assigned at the scale where a decision matters. Establishing formal conditions under which a hierarchical \APE{} improves sample complexity, optimization, robustness to feedback, or inference efficiency is an important direction for future work.

\section{Conclusion}

Explicit reasoning improves difficult autoregressive generation, but it raises two separate questions: where does the reasoning strategy come from when only successful input--output examples are available, and when can better training of a planless LLM remove the need for such a strategy? This paper gives a common answer to both.

An \APE{} discovers the hidden solution strategy behind a successful output. The abstractor infers that plan backward from $(x,y)$, the planner learns to produce it from $x$, and the executor uses it to generate $y$. The plan may encode a key concept, decomposition, selected substructure, program sketch, or other algorithmic latent variable; we use the word ``plan'' only as a convenient shorthand. At inference time the abstractor disappears: the \APE{} abstracts backward during training and plans forward at deployment.

The formal results show that this is more than an alternative annotation scheme. Some next-token failures, such as path-star, can be repaired by curriculum learning within the planless class. On the mixed-clique task, however, the obstacle is computational. Under the stated assumptions, an \APE{} learns a polynomial-size, polynomial-time planning model with vanishing excess cross-entropy, while every polynomial-time planless model remains separated from it. An unrestricted planless generator can still recover the target conditionals by spending superpolynomial resources---the direct brute-force route is super-polynomial in the instance size---but it cannot match the efficiency obtained by discovering the global choice once and retaining it.

Modern LRMs with persistent CoT already instantiate the planning side of the formalism. the \APE{} contributes a complementary way to train them: infer solution strategies from successful examples when sample plans are unavailable, then combine the learned planner with verifiable rewards, search, or other test-time reasoning mechanisms when those signals are available. A natural next step is hierarchical \APE{}\textsc{s}, in which coordinated abstractor--planner pairs discover strategies at multiple scales, from global concepts and constraints to local subplans and tool calls.

\bibliographystyle{plain}

\begin{thebibliography}{99}

\bibitem{dijkstra1959note}
E.~W. Dijkstra.
\newblock A note on two problems in connexion with graphs.
\newblock {\em Numerische Mathematik}, 1:269--271, 1959.

\bibitem{hart1968formal}
P.~E. Hart, N.~J. Nilsson, and B.~Raphael.
\newblock A formal basis for the heuristic determination of minimum cost paths.
\newblock {\em IEEE Transactions on Systems Science and Cybernetics}, 4(2):100--107, 1968.

\bibitem{sutton1990dyna}
R.~S. Sutton.
\newblock Integrated architectures for learning, planning, and reacting based on approximating dynamic programming.
\newblock In {\em Proceedings of the Seventh International Conference on Machine Learning (ICML)}, 1990.

\bibitem{kocsis2006bandit}
L.~Kocsis and C.~Szepesv{\'a}ri.
\newblock Bandit based {M}onte-{C}arlo planning.
\newblock In {\em European Conference on Machine Learning (ECML)}, 2006.

\bibitem{silver2016mastering}
D.~Silver et~al.
\newblock Mastering the game of {G}o with deep neural networks and tree search.
\newblock {\em Nature}, 529:484--489, 2016.

\bibitem{schrittwieser2020mastering}
J.~Schrittwieser et~al.
\newblock Mastering atari, go, chess and shogi by planning with a learned model.
\newblock {\em Nature}, 588:604--609, 2020.

\bibitem{dayan1993feudal}
P.~Dayan and G.~E. Hinton.
\newblock Feudal reinforcement learning.
\newblock In {\em Advances in Neural Information Processing Systems (NeurIPS)}, 1993.

\bibitem{sutton1999between}
R.~S. Sutton, D.~Precup, and S.~Singh.
\newblock Between {MDP}s and semi-{MDP}s: A framework for temporal abstraction in reinforcement learning.
\newblock {\em Artificial Intelligence}, 112(1--2):181--211, 1999.

\bibitem{dietterich2000hierarchical}
T.~G. Dietterich.
\newblock Hierarchical reinforcement learning with the {MAXQ} value function decomposition.
\newblock {\em Journal of Artificial Intelligence Research}, 13:227--303, 2000.

\bibitem{bengio2003neural}
Y.~Bengio, R.~Ducharme, P.~Vincent, and C.~Jauvin.
\newblock A neural probabilistic language model.
\newblock {\em Journal of Machine Learning Research}, 3:1137--1155, 2003.

\bibitem{vaswani2017attention}
A.~Vaswani et~al.
\newblock Attention is all you need.
\newblock In {\em Advances in Neural Information Processing Systems (NeurIPS)}, 2017.

\bibitem{brown2020language}
T.~B. Brown et~al.
\newblock Language models are few-shot learners.
\newblock In {\em Advances in Neural Information Processing Systems (NeurIPS)}, 2020.

\bibitem{kingma2013autoencoding}
D.~P. Kingma and M.~Welling.
\newblock Auto-encoding variational {B}ayes.
\newblock In {\em International Conference on Learning Representations (ICLR)}, 2014 (arXiv:1312.6114, 2013).

\bibitem{lin2021limitations}
C.-C. Lin, A. Jaech, X. Li, M.~R. Gormley, and J. Eisner.
\newblock Limitations of autoregressive models and their alternatives.
\newblock In {\em Proceedings of NAACL-HLT}, pages 5147--5173, 2021.

\bibitem{wei2022chain}
J.~Wei et~al.
\newblock Chain-of-thought prompting elicits reasoning in large language models.
\newblock In {\em Advances in Neural Information Processing Systems (NeurIPS)}, 2022.

\bibitem{nye2021show}
M.~Nye et~al.
\newblock Show your work: Scratchpads for intermediate computation with language models.
\newblock In {\em International Conference on Learning Representations (ICLR)}, 2022 (arXiv:2112.00114, 2021).

\bibitem{wang2022self}
X.~Wang et~al.
\newblock Self-consistency improves chain of thought reasoning in language models.
\newblock In {\em International Conference on Learning Representations (ICLR)}, 2023 (arXiv:2203.11171, 2022).

\bibitem{yao2022react}
S.~Yao et~al.
\newblock ReAct: Synergizing reasoning and acting in language models.
\newblock arXiv:2210.03629, 2022.

\bibitem{schick2023toolformer}
T.~Schick et~al.
\newblock Toolformer: Language models can teach themselves to use tools.
\newblock arXiv:2302.04761, 2023.

\bibitem{yao2023tree}
S.~Yao et~al.
\newblock Tree of thoughts: Deliberate problem solving with large language models.
\newblock arXiv:2305.10601, 2023.

\bibitem{shinn2023reflexion}
N.~Shinn et~al.
\newblock Reflexion: Language agents with verbal reinforcement learning.
\newblock arXiv:2303.11366, 2023.

\bibitem{erdogan2025planact}
L.~E. Erdogan, N. Lee, S. Kim, S. Moon, H. Furuta, G. Anumanchipalli, K. Keutzer, and A. Gholami.
\newblock Plan-and-Act: Improving planning of agents for long-horizon tasks.
\newblock arXiv:2503.09572, 2025.

\bibitem{openai2024o1}
OpenAI.
\newblock Learning to reason with {LLM}s.
\newblock Technical report, 2024.

\bibitem{deepseek2025r1}
DeepSeek-AI.
\newblock {DeepSeek-R1}: Incentivizing reasoning capability in {LLM}s via reinforcement learning.
\newblock arXiv:2501.12948, 2025.

\bibitem{snell2024testtime}
C.~Snell, J.~Lee, K.~Xu, and A.~Kumar.
\newblock Scaling {LLM} test-time compute optimally can be more effective than scaling model parameters.
\newblock arXiv:2408.03314, 2024.

\bibitem{cobbe2021verifiers}
K.~Cobbe et~al.
\newblock Training verifiers to solve math word problems.
\newblock arXiv:2110.14168, 2021.

\bibitem{lightman2023verify}
H.~Lightman et~al.
\newblock Let's verify step by step.
\newblock arXiv:2305.20050, 2023.

\bibitem{zelikman2022star}
E.~Zelikman, Y.~Wu, J.~Mu, and N.~D. Goodman.
\newblock {STaR}: Bootstrapping reasoning with reasoning.
\newblock In {\em Advances in Neural Information Processing Systems (NeurIPS)}, volume 35, pages 15476--15488, 2022.

\bibitem{zelikman2024quietstar}
E.~Zelikman, G.~Harik, Y.~Shao, V.~Jayasiri, N.~Haber, and N.~D. Goodman.
\newblock {Quiet-STaR}: Language models can teach themselves to think before speaking.
\newblock In {\em First Conference on Language Modeling (COLM)}, 2024.

\bibitem{phan2023latentcot}
D.~Phan, M.~D. Hoffman, D.~Dohan, S.~Douglas, T.~A. Le, A.~Parisi, P.~Sountsov, C.~A. Sutton, S.~Vikram, and R.~A. Saurous.
\newblock Training chain-of-thought via latent-variable inference.
\newblock In {\em Advances in Neural Information Processing Systems (NeurIPS)}, volume 36, 2023.

\bibitem{tang2025unverifiable}
Y.~Tang, S.~Wang, L.~Madaan, and R.~Munos.
\newblock Beyond verifiable rewards: Scaling reinforcement learning for language models to unverifiable data.
\newblock arXiv:2503.19618, 2025.

\bibitem{kambhampati2024llms}
S.~Kambhampati, K.~Valmeekam, L.~Guan, M.~Verma, K.~Stechly, S.~Bhambri, L.~P. Saldyt, and A.~B. Murthy.
\newblock Position: {LLM}s can't plan, but can help planning in {LLM}-modulo frameworks.
\newblock In {\em Proceedings of the 41st International Conference on Machine Learning (ICML)}, volume 235 of {\em Proceedings of Machine Learning Research}, pages 22895--22907, 2024.

\bibitem{valmeekam2024lrms}
K.~Valmeekam, K.~Stechly, and S.~Kambhampati.
\newblock {LLM}s still can't plan; can {LRM}s? A preliminary evaluation of {OpenAI}'s o1 on {PlanBench}.
\newblock arXiv:2409.13373, 2024.

\bibitem{huang2022zeroshotplanner}
W.~Huang, P.~Abbeel, D.~Pathak, and I.~Mordatch.
\newblock Language models as zero-shot planners: Extracting actionable knowledge for embodied agents.
\newblock In {\em Proceedings of the 39th International Conference on Machine Learning (ICML)}, volume 162 of {\em Proceedings of Machine Learning Research}, pages 9118--9147, 2022.

\bibitem{alemi2017deepvib}
A.~A. Alemi, I.~Fischer, J.~V. Dillon, and K.~Murphy.
\newblock Deep variational information bottleneck.
\newblock In {\em International Conference on Learning Representations (ICLR)}, 2017.

\bibitem{vinyals2015pointer}
O.~Vinyals, M.~Fortunato, and N.~Jaitly.
\newblock Pointer networks.
\newblock In {\em Advances in Neural Information Processing Systems (NeurIPS)}, 2015.

\bibitem{kool2019attention}
W.~Kool, H.~van Hoof, and M.~Welling.
\newblock Attention, learn to solve routing problems!
\newblock In {\em International Conference on Learning Representations (ICLR)}, 2019.

\bibitem{jerrum1992large}
M.~Jerrum.
\newblock Large cliques elude the metropolis process.
\newblock {\em Random Structures \& Algorithms}, 3(4):347--359, 1992.

\bibitem{alon1998finding}
N.~Alon, M.~Krivelevich, and B.~Sudakov.
\newblock Finding a large hidden clique in a random graph.
\newblock {\em Random Structures \& Algorithms}, 13(3--4):457--466, 1998.

\bibitem{hirahara2024planted}
S. Hirahara and N. Shimizu.
\newblock Planted clique conjectures are equivalent.
\newblock In {\em Proceedings of the 56th Annual ACM Symposium on Theory of Computing (STOC)}, pages 358--366, 2024.

\bibitem{pitfallsNT}
G.~Bachmann and V.~Nagarajan.
\newblock The pitfalls of next-token prediction.
\newblock In {\em Proceedings of the 41st International Conference on Machine Learning (ICML)}, volume 235 of {\em Proceedings of Machine Learning Research}, pages 2296--2318, 2024.

\bibitem{zhou2025variational}
X.~Zhou, Z.~Liu, H.~Wang, C.~Du, M.~Lin, C.~Li, L.~Wang, and T.~Pang.
\newblock Variational reasoning for language models.
\newblock arXiv:2509.22637, 2025.

\bibitem{lin2025ravr}
T.~Lin, X.~Zhao, X.~Zhang, R.~Long, Y.~Xu, Z.~Jiang, W.~Su, and B.~Zheng.
\newblock {RAVR}: Reference-answer-guided variational reasoning for large language models.
\newblock arXiv:2510.25206, 2025.

\bibitem{cetin2025rlt}
E.~Cetin, T.~Zhao, and Y.~Tang.
\newblock Reinforcement learning teachers of test time scaling.
\newblock In {\em Advances in Neural Information Processing Systems (NeurIPS)}, 2025. arXiv:2506.08388.

\bibitem{wen2026covrl}
X.~Wen, J.~Lou, Y.~Liu, H.~Lin, B.~He, X.~Han, L.~Sun, Y.~Lu, and D.~Zhang.
\newblock Coupled variational reinforcement learning for language model general reasoning.
\newblock In {\em International Conference on Machine Learning (ICML)}, 2026. arXiv:2512.12576.

\bibitem{penaloza2026privileged}
E.~Penaloza, D.~Vattikonda, N.~Gontier, A.~Lacoste, L.~Charlin, and M.~Caccia.
\newblock Privileged information distillation for language models.
\newblock arXiv:2602.04942, 2026.

\bibitem{li2026amvl}
S.~Li, Y.~Gao, S.~Yang, T.~Chen, C.~Gan, Z.~He, Z.~Zhao, Y.~Guo, W.~Lin, and H.~Yu.
\newblock Multimodal continuous reasoning via asymmetric mutual variational learning.
\newblock arXiv:2607.00461, 2026.

\bibitem{mai2024plan}
F.~Mai, N.~Cornille, and M.-F. Moens.
\newblock Learning to plan long-term for language modeling.
\newblock arXiv:2409.00070, 2024.

\bibitem{wang2024planningtokens}
X.~Wang, L.~Caccia, O.~Ostapenko, X.~Yuan, W.~Y. Wang, and A.~Sordoni.
\newblock Guiding language model reasoning with planning tokens.
\newblock arXiv:2310.05707, 2023.

\bibitem{yin2024semformer}
Y.~Yin, J.~Ding, K.~Song, and Y.~Zhang.
\newblock Semformer: Transformer language models with semantic planning.
\newblock In {\em Empirical Methods in Natural Language Processing (EMNLP)}, 2024. arXiv:2409.11143.

\bibitem{hao2024coconut}
S.~Hao, S.~Sukhbaatar, D.~Su, X.~Li, Z.~Hu, J.~Weston, and Y.~Tian.
\newblock Training large language models to reason in a continuous latent space.
\newblock arXiv:2412.06769, 2024.

\bibitem{goyal2024pause}
S.~Goyal, Z.~Ji, A.~S. Rawat, A.~K. Menon, S.~Kumar, and V.~Nagarajan.
\newblock Think before you speak: Training language models with pause tokens.
\newblock arXiv:2310.02226, 2023.

\bibitem{fan2019structuring}
A.~Fan, M.~Lewis, and Y.~Dauphin.
\newblock Strategies for structuring story generation.
\newblock In {\em Association for Computational Linguistics (ACL)}, 2019. arXiv:1902.01109.

\bibitem{yao2019planandwrite}
L.~Yao, N.~Peng, R.~Weischedel, K.~Knight, D.~Zhao, and R.~Yan.
\newblock Plan-and-write: Towards better automatic storytelling.
\newblock In {\em AAAI Conference on Artificial Intelligence}, 2019. arXiv:1811.05701.

\bibitem{merrill2024expressive}
W.~Merrill and A.~Sabharwal.
\newblock The expressive power of transformers with chain of thought.
\newblock arXiv:2310.07923, 2023.

\bibitem{li2024cotserial}
Z.~Li, H.~Liu, D.~Zhou, and T.~Ma.
\newblock Chain of thought empowers transformers to solve inherently serial problems.
\newblock arXiv:2402.12875, 2024.

\bibitem{feng2023mystery}
G.~Feng, B.~Zhang, Y.~Gu, H.~Ye, D.~He, and L.~Wang.
\newblock Towards revealing the mystery behind chain of thought: A theoretical perspective.
\newblock arXiv:2305.15408, 2023.

\bibitem{malach2023universal}
E.~Malach.
\newblock Auto-regressive next-token predictors are universal learners.
\newblock arXiv:2309.06979, 2023.

\bibitem{wies2023subtask}
N.~Wies, Y.~Levine, and A.~Shashua.
\newblock Sub-task decomposition enables learning in sequence to sequence tasks.
\newblock arXiv:2204.02892, 2022.

\bibitem{saparov2025search}
A.~Saparov et~al.
\newblock Transformers struggle to learn to search.
\newblock arXiv:2412.04703, 2024.

\bibitem{frydenlund2024pathstar}
A.~Frydenlund.
\newblock The mystery of the pathological path-star task for language models.
\newblock arXiv:2410.13779, 2024.

\bibitem{dziri2023faith}
N.~Dziri et~al.
\newblock Faith and fate: Limits of transformers on compositionality.
\newblock arXiv:2305.18654, 2023.

\bibitem{hu2025belief}
E.~S. Hu et~al.
\newblock The belief state transformer.
\newblock arXiv:2410.23506, 2024.

\bibitem{alemi2018brokenelbo}
A.~A. Alemi, B.~Poole, I.~Fischer, J.~V. Dillon, R.~A. Saurous, and K.~Murphy.
\newblock Fixing a broken {ELBO}.
\newblock In {\em International Conference on Machine Learning (ICML)}, 2018. arXiv:1711.00464.

\bibitem{burgess2018betavae}
C.~P. Burgess et~al.
\newblock Understanding disentangling in $\beta$-{VAE}.
\newblock arXiv:1804.03599, 2018.

\bibitem{bowman2016continuous}
S.~R. Bowman, L.~Vilnis, O.~Vinyals, A.~M. Dai, R.~Jozefowicz, and S.~Bengio.
\newblock Generating sentences from a continuous space.
\newblock In {\em Conference on Computational Natural Language Learning (CoNLL)}, 2016. arXiv:1511.06349.

\end{thebibliography}

\appendix

\section{Formal analysis of the \APE{} on the mixed-clique task}\label{sec:ape-mixed-clique-proof}

\subsection{Setup}

Our next order of business is to prove that one can train models to solve the mixed-clique task by means of \APE{} training. Unfortunately, normal transformers are sufficiently complicated that formally proving they do anything in particular is difficult. As such, we will simplify our setup as much as we can.

So, we will have a set of $n$ tokens for vertices with some set of $n/2$ tokens that are always the labels of the vertices in the large planted clique. We will use the $1$-hot representation as our embedding of the tokens as vectors. This will force us to use vectors with at least $n$ dimensions, but that was already necessary in order to allow the vectors to represent an arbitrary probability distribution over the vertices. While we are at it, we will also use positional embeddings that represent the positions as orthonormal vectors. Now, if we specify the graph by giving a list of edges in the input then checking a vertex's neighbors is a fairly complicated process for a transformer. In order to simplify things, we will give the transformer more direct access to the graph by making it so that vectors representing weighted sums of vertices are accompanied by the corresponding weighted sums of those vertices' neighbors. That simplifies things enough that we will not need any hidden layers; instead we will just have one or more attention heads that process the transformer's input and then feed the sum of their outputs directly into the unembedding layer. More formally, we define the following:

\begin{definition}
The softmax function $\sigma$ takes a vector $z$ as input and outputs the vector such that $\sigma(z)_i=e^{z_i}/\sum_j e^{z_j}$ for all $i$.
\end{definition}

\begin{definition}
A shallow graph transformer is a transformer variant with parameters $n,k,h\in\mathbb{Z}^+$, $W^Q,W^K,W^V\in\mathbb{R}^{h\times (2n+4k+1)\times (2n+4k+1)}$. Given a graph on $n$ vertices, $G$, and an input string $S$ of length at most $4k-1$ where each element of $S$ is either a vertex of $G$ or $\emptyset$, the shallow graph transformer with these parameters computes an output. In order to get into details, let $e_i$ denote the $1$-hot embedding from the set consisting of two copies of each vertex in $G$, $\emptyset$ and the integers from $1$ to $4k$ to $\mathbb{R}^{2n+4k+1}$. The transformer does the following:
\begin{enumerate}
\item For each $1\le i\le length(S)$, set $X_i=e_i+e_{s_i}+\frac{1}{\sqrt{n}\ln(n)}\sum_{v\in G: (s_i,v)\in E(G)} e_{\overline{v}}$.

\item For each $1\le j\le h$, set the query $Q^{(j)}=W^{Q(j)} X_{length(S)}$.

\item For each $1\le j\le h$, set the key $K^{(j)}=W^{K(j)} X$.

\item For each $1\le j\le h$, set the value $V^{(j)}=W^{V(j)} X$.

\item For each $j$, set $Y^{(j)}=V^{(j)}\sigma(K^{(j)T}Q^{(j)})$

\item Set $\overline{Y}$ equal to the projection of $\sum_j Y^{(j)}$ onto the space spanned by $\{e_v:v\in V(G)\}\cup\{e_\emptyset\}$

\item Return an element of $V(G)\cup\{\emptyset\}$ drawn from the probability distribution given by $\sigma(\overline{Y})$
\end{enumerate}
\end{definition}

Before we do anything else, we will want to establish a couple of basic properties of shallow graph transformers that will help us predict how they evolve.

\begin{lemma}
When a shallow graph transformer is trained by gradient flow on a loss function depending on its output probability distribution, the sum of each of the columns in $W^V$ will remain constant.
\end{lemma}

\begin{proof}
For any $i$, $j$, and $\epsilon$, increasing every element of the $i$th column of $W^{V(j)}$ by $\epsilon$ would have the following effect on how it behaves on an input. The increase to the column of $W^{V(j)}$ would increase each column of $V^{(j)}$ by $\epsilon$ times the corresponding element of the $i$th row of $X$. That in turn would increase every element of $Y^{(j)}$ by $\epsilon$ times the product of the $i$th row of $X$ and $\sigma(K^{(j)T}Q^{(j)})$. That increases every element of $\overline{Y}$ by the same amount as well, so $\sigma(\overline{Y})$, and thus the output probability distribution, is unchanged. That means that for any loss function over the output probability distribution, the sum of the derivatives of the loss with respect to the entries in the $i$th column of $W^{V(j)}$ is $0$. So, the sum of the entries in this column will stay constant.
\end{proof}

\begin{lemma}\label{stabilityLem}
Consider a shallow graph transformer that outputs a token $x$ with some probability $p$ on an input of $S$. For each $j$, the derivative of its probability of outputting $x$ on this input with respect to any element of $W^{V(j)}$ has absolute value at most $pz\le p$, where $z$ is the entry of $X\sigma(K^{(j)T}Q^{(j)})$ in the row corresponding to the element of $W^{V(j)}$ in question. Also, the derivative of its probability of outputting $x$ on this input with respect to any element of $W^{Q(j)}$ has absolute value at most $18np||W^{V(j)}||_\infty||W^{K(j)}||_\infty$, and the derivative of its probability of outputting $x$ on this input with respect to any element of $W^{K(j)}$ has absolute value at most $18np||W^{V(j)}||_\infty||W^{Q(j)}||_\infty$.
\end{lemma}

\begin{proof}
First, observe that $Y^{(j)}=W^{V(j)}X\sigma(K^{(j)T}Q^{(j)})$. So, increasing an entry in $W^{V(j)}$ by $\epsilon$ would increase one entry of $Y^{(j)}$ by $\epsilon$ times the appropriate entry of $X\sigma(K^{(j)T}Q^{(j)})$. That increases the corresponding element of $\overline{Y}$ by the same amount if there is one and has no effect on it otherwise. The derivative of $\sigma(\overline{Y})_i$ with respect to $\overline{Y}_i$ is always positive but less than $\sigma(\overline{Y})_i$, while the derivatives of $\sigma(\overline{Y})_i$ with respect to the other entries of $\overline{Y}$ are all negative but have a sum that is greater than $-\sigma(\overline{Y})_i$. So, the derivative of the probability that the transformer outputs $x$ with respect to a designated entry in $W^{V(j)}$ is between $-pz$ and $pz$. Also, $z$ is a weighted average of the entries of $X$ and every entry of $X$ is in $[0,1]$ so $0\le z\le 1$.

Next, observe that $X_i$ has at most $2$ entries that are $1$ and $n$ entries that are $\frac{1}{\sqrt{n}\log(n)}$ for any given $i$ and the rest of its entries are $0$. That means that $||Q^{(j)}||_\infty\le (\sqrt{n}+2)||W^{Q(j)}||_\infty$ and $||K^{(j)}||_\infty\le (\sqrt{n}+2)||W^{K(j)}||_\infty$. Increasing an entry of $W^{Q(j)}$ or $W^{K(j)}$ by $\epsilon$ would increase each entry in the corresponding row of $Q^{(j)}$ or $K^{(j)}$ by either $0$, $\frac{\epsilon}{\sqrt{n}\log(n)}$ or $\epsilon$. So, the derivative of any given entry in $K^{(j)T}Q^{(j)}$ with respect to the given entry of $W^{Q(j)}$ or $W^{K(j)}$ also has absolute value at most $(\sqrt{n}+2)||W^{K(j)}||_\infty$ or $(\sqrt{n}+2)||W^{Q(j)}||_\infty$ respectively. Similarly, $||V^{(j)}||_\infty\le (\sqrt{n}+2)||W^{V(j)}||_\infty$, which means that the derivative of an entry of $Y^{(j)}$ with respect to an entry of $W^{Q(j)}$ or $W^{K(j)}$ has an absolute value of at most $2(\sqrt{n}+2)^2||W^{V(j)}||_\infty||W^{K(j)}||_\infty$ or $2(\sqrt{n}+2)^2||W^{V(j)}||_\infty||W^{K(j)}||_\infty$ respectively. Finally, that means that the derivative of the transformer's probability of outputting $x$ with respect to that entry of $W^{Q(j)}$ or $W^{K(j)}$ is at most $2(\sqrt{n}+2)^2p||W^{V(j)}||_\infty||W^{K(j)}||_\infty\le 18np||W^{V(j)}||_\infty||W^{K(j)}||_\infty$ or $2(\sqrt{n}+2)^2p||W^{V(j)}||_\infty||W^{Q(j)}||_\infty\le 18n p||W^{V(j)}||_\infty||W^{Q(j)}||_\infty$ respectively.
\end{proof}

\begin{lemma}
Let $M$ be a shallow graph transformer attempting to generate outputs according to some target probability distribution $\mathcal{D}$ of graphs and outputs. For any fixed values of $W^Q$ and $W^K$, the cross entropy of $M$ on $\mathcal{D}$ is a convex function of $W^V$.
\end{lemma}

\begin{proof}
We can assume for the sake of simplicity that every element of $\mathcal{D}$ has an output of $1$ token, since the contribution of a tuple $(G,X,Y)$ to the cross-entropy of $M$ is equal to the sums of the contributions of $(G,X\circ Y_{<i},Y_i)$ for all $i$. Now, let $W^V_0$ and $W^V_1$ be two possible values of $W^V$, $W^V_\star=(W^V_0+W^V_1)/2$, and $L^0$, $L^1$, and $L^\star$ be the cross entropy $M$ would have on $\mathcal{D}$ if $W^V$ is set to the appropriate value. Now, for any given $(G,X,Y)\sim\mathcal{D}$, let $\overline{Y^0}$, $\overline{Y^1}$, and $\overline{Y^\star}$ be the values of $\overline{Y}$ that $M$ generates on $(G,X)$ when $W^V$ is set to the corresponding value. In this case:
\begin{align*}
L^\star&=\mathbb{E}_{(G,X,S)\sim\mathcal{D}}\left[-\log\left(\frac{e^{\overline{Y^\star}_S}}{\sum_i e^{\overline{Y^\star}_i}}\right)\right]\\
&=\mathbb{E}_{(G,X,S)\sim\mathcal{D}}\left[-\log\left(\frac{e^{(\overline{Y^0}_S+\overline{Y^1}_S)/2}}{\sum_i e^{(\overline{Y^0}_i+\overline{Y^1}_i)/2}}\right)\right]\\
&=\mathbb{E}_{(G,X,S)\sim\mathcal{D}}\left[\log\left(\sum_i e^{(\overline{Y^0}_i+\overline{Y^1}_i)/2}\right)-\log(e)(\overline{Y^0}_S+\overline{Y^1}_S)/2\right]\\
&\le \mathbb{E}_{(G,X,S)\sim\mathcal{D}}\left[\log\left(\sqrt{\sum_i e^{\overline{Y^0}_i}\sum_i e^{\overline{Y^1}_i}}\right)-\log(e)(\overline{Y^0}_S+\overline{Y^1}_S)/2\right]\\
&=(L^0+L^1)/2
\end{align*}
\end{proof}

Note that if we define some loss function on the transformer's output then its expected loss is not necessarily a convex function of $W^V$ because it is possible to have two values of $W^V$ such that the first one almost always results in it returning one output on a given input, the second value of $W^V$ almost always results in it returning a second output on that input, and the average of the two almost always results in it returning a third output on that input. If the third output results in a higher loss than the first two, that would make either of the original choices of $W^V$ better than their average. Likewise, the loss is not necessarily convex once we allow $W^Q$ and $W^K$ to change.

We will use shallow graph transformers for our planner, abstractor, and executor. We will use the setup option in which we start by having the abstractor give a noisy version of the output and the executor give a noisy version of the plan, and in order to keep things simple we will give each transformer the minimum number of attention heads needed to perform the computations we expect it to perform. Also, we will train the transformers using gradient flow rather than sampling from the set of appropriate graphs with designated cliques in order to perform stochastic gradient descent; we believe that using SGD with an appropriate learning rate would result in a slightly noisy version of the evolution that results from gradient flow with high probability. A little more formally, we do the following:

\begin{scenario}\label{cliqueScenario}
Let $n$ be a positive even integer, $k=\lfloor (2/3)\log_2(n)-(2/3)\log_2(\log_2(n))-10\rfloor$, $c,\delta>0$. Next, let $K=\sum_{i=1}^{2k} e_ie_i^T$ and $Q=\sum_{i=1}^{2k} e_ie_{2k+i-1}^T$. Now, define shallow graph transformers $A$, $P$, and $E$ as follows:
\begin{enumerate}
\item $A$ has $h=1$, $W^Q=\sqrt{c\ln(n)}Q$, $W^K=\sqrt{c\ln(n)}K$, and $W^V=c\ln(n)\sum_{v\in G}e_ve_v^T+(c\ln(n)-\ln(c))\sum_{i=0}^{2k-1} e_\emptyset e_i^T$.

\item $P$ has $h=1$, $W^Q=W^K=0$, and $W^V=0$.

\item $E$ has $h=2$, $W^{Q(1)}=\sqrt{c\ln(n)}Q$, $W^{K(1)}=\sqrt{c\ln(n)}K$, and $W^{V(1)}=c\ln(n)\sum_{v\in G}e_ve_v^T$, $W^{Q(2)}=W^{K(2)}=0$, and $W^{V(2)}=0$.
\end{enumerate}

The input to $P$ will start with one completely blank token since a shallow graph transformer's behavior on an input of length $0$ is undefined; we will normally ignore this token when discussing the planner's behavior. We train these nets using gradient flow with the APE loss function on input/output pairs with probability distribution corresponding to the uniform distribution over pairs of a graph on $n$ vertices where the first half of its vertices are all connected to each other and cliques consisting of $k$ vertices in the first half of the graph's vertices and $k$ vertices in the second half of the graph's vertices. For the first $n^{c/2}$ steps we fix the parameters of $A$.
\end{scenario}

Our first observation about this scenario is that all of the matrices $W^Q$ and $W^K$ that were set to $0$ will stay $0$ permanently.

\begin{lemma}
Under the conditions of Scenario~\ref{cliqueScenario}, the planner's matrices $W^Q$ and $W^K$ and the executor's matrices $W^{Q(2)}$ and $W^{K(2)}$ will stay $0$ throughout the entire training process.
\end{lemma}

\begin{proof}
For any given $i$, as long as $W^{Q(i)}=0$, $Q^{(i)}$ is $0$ on all inputs, which means that $K^{(i)T}Q^{(i)}$ is $0$ no matter what $W^{K(i)}$ is. Similarly, as long as $W^{K(i)}=0$, $K^{(i)T}Q^{(i)}$ is $0$ no matter what $W^{Q(i)}$ is. So, as long as a pair of these matrices are both $0$, that head will pay equal attention to all tokens, and changing one or the other of $W^{Q(i)}$ and $W^{K(i)}$ will not change this. That means that the derivative of the loss with respect to either of these matrices will be $0$, so neither of them will ever change.
\end{proof}

Next we observe that all of the models will always be symmetric under relabeling the vertices as long as the relabeling preserves the large planted clique. More formally, we have the following:

\begin{lemma}
Under the conditions of Scenario~\ref{cliqueScenario}, it will always be the case that all of the matrices in $A$, $P$, and $E$ will be symmetrical under any permutation of the vertices that preserves the large planted clique.
\end{lemma}

\begin{proof}
All of the matrices have these symmetries when the models are initialized. Furthermore, the input/output probability distribution is also symmetric under these permutations so there is nothing to break the symmetry. Therefore, the symmetries hold for the entire training process.
\end{proof}

\begin{remark}
If we were to train our models on some set of randomly generated samples rather than running gradient flow then this symmetry would not hold exactly; however, we believe that with a sufficiently large set of samples and small learning rate the matrices would still be approximately symmetric under these permutations with high probability. In order to prove that, one would probably want to bound something along the lines of the expectation of the distance of the matrices from the nearest matrices that were symmetric under these permutations. In order to do that, one would want to prove that the second derivative of the loss function in any direction perpendicular to the space of matrices having these symmetries is positive (or at least nonnegative) at relevant matrices that do have these symmetries in order to show that small deviations from symmetry would not cause a positive feedback loop that completely wrecks the symmetries. Then one could bound the ongoing contribution to the expectation caused by further random variation in order to show that the matrices stay nearly symmetric. Once one has done this, the rest of the proof that APE training learns to solve the problem would go through mostly unchanged.
\end{remark}

\subsection{Development of the executor}

As our first step towards proving that this learns to solve the problem in question, we show that the executor learns to fill in the blanks in a plan that partially contains the output correctly. More formally, we have the following:

\begin{lemma} \label{executorLem}
For any sufficiently large $c$ there exists $N_0$ such that the following holds under the conditions of Scenario~\ref{cliqueScenario} for all $n>N_0$. Let $E^\star$ be a hypothetical executor that repeats each nonblank entry in the plan in the corresponding position in the output and replaces each blank in the plan with a random vertex that is adjacent to all vertices in the plan or output and in the large planted clique or not as appropriate for its position. Now, let $(G,X)$ be a random pair of a graph and clique drawn from the probability distribution in scenario~\ref{cliqueScenario} and $\pi$ be $X$ with some of its vertices replaced by blanks in an arbitrary manner. Then after training the executor for $n^{c/2}$ time in scenario~\ref{cliqueScenario} it will be the case that the log-likelihood loss of $E$ on this probability distribution will be within $O(n^{2+(4/3)\ln(c+1)-c/2}\log^8(n))$ of the expected log-likelihood loss of $E^\star$ on this distribution. Also, the executor will return every token on every possible input with probability at least $e^{-o(n^2)}$. Furthermore, for any $0\le t\le n^{c/3}$, these will still hold after $n^{c/2}+t$ time unless there is some point before then when the abstractor was generating plans that had at least one vertex from the output replaced by a different vertex with frequency at least $n^{1+\ln(c+1)-c}$.

\end{lemma}

\begin{proof}
First, recall that when the executor is trained $W^{Q(2)}$ and $W^{K(2)}$ will stay $0$ permanently. Furthermore, as long as all entries in $W^{Q(1)}$ and $W^{K(1)}$ are within $1/\sqrt{\ln(n)}$ of their original values, all but $O(n^{-c}\log(n))$ of the first head's attention will always be on the token from the plan corresponding to the output token it is calculating. That in turn means that as long as those values are in that range then the derivative of its loss with respect to any entry in $W^{Q(1)}$ or $W^{K(1)}$ will be $O(n^{-c}\log^{3/2}(n)||W^{V(1)}||_\infty)$ because the derivative of the attention to any given token with respect to the entry will be $O(n^{-c}\sqrt{\log(n)})$. So, as long as $||W^{V(1)}||_\infty$ stays below $n^{c/2}\log^{-3}(n)$ all entries in $W^{Q(1)}$ and $W^{K(1)}$ will stay within $1/\sqrt{\ln(n)}$ of their original values for at least $2n^{c/2}$ time.

Now, let $W^{V(1)\prime}$ be the matrix with all entries corresponding to returning a vertex in response to seeing that vertex in a previous token set to $c\ln(n)$, all entries corresponding to returning a vertex from the wrong set for the positional embedding of the corresponding vertex of the plan or returning a blank set to $-c\ln(n)$, and all other entries set to $0$. Similarly, let $W^{V(2)\prime}$ be the matrix with all entries corresponding to returning a vertex in response to having that vertex listed as a neighbor of a previous vertex set to $c\sqrt{n}\ln^4(n)$ and all other entries set to $0$.

If all entries in $W^{Q(1)}$ and $W^{K(1)}$ are within $1/\sqrt{\ln(n)}$ of their original values and we condition on the assumption that every vertex in the plan is the same as the corresponding vertex in the output, then the executor resulting from changing the executor's values of $W^{V(1)}$ and $W^{V(2)}$ to $W^{V(1)\prime}$ and $W^{V(2)\prime}$ returns the vertex in the corresponding position of the plan if any and a random vertex adjacent to all previous vertices otherwise with probability $1-O(n^{1-c})$. That means that its loss in these cases is $O(n^{1-c})$ greater than that attained by $E^\star$, which is optimal on these instances. In the state it is initialized in, the abstractor returns a vertex that differs from the corresponding token of the output with probability $O(n^{1-c})$ in each token. Given such a plan, this net will still give the correct output with probability $e^{-O(\log^4(n))}$, which contributes another $O(n^{1-c}\log^5(n))$ to the expected loss of this net. So, replacing $W^V$ in the executor as stated would result in an executor that gets loss at most $O(n^{1-c}\log^5(n))$ higher than the best possible. Due to the convexity of the loss with respect to $W^V$, after $n^{c/2}$ time being trained, the executor attains a loss at most $O(n^{2-c/2}\log^8(n))$ higher than the worst loss that replacing $W^V$ with $W^{V\prime}$ would result in at any point during this training process. As long as the actual executor's loss is worse than what would be attained by changing $W^V$ to $W^{V\prime}$, $W^V$ will move towards $W^{V\prime}$. Among other things, this means that $||W^V||_2$ will be $O(n\log^4(n))$ at least until the executor gets loss less than what would be attained by changing $W^V$ to $W^{V\prime}$ because $||W^V||_2$ cannot get larger than that without $W_V$ moving further away from $W^{V\prime}$. If its loss ever becomes at least as good as that then the fact that the loss decreases at a rate equal to the square of the rate at which the weights are moving ensures that the $L_\infty$ norm of the change in $W^V$ from that point until the end of the period when the abstractor is fixed is $O(1)$ because the loss cannot decrease by more than $O(n^{1-c}\log^5(n))$ in that period (assuming that $c$ is sufficiently large). So, for large enough $c$ and $n$, $||W^{V(1)}||_\infty$ stays below $n^{c/2}\log^{-3}(n)$ for at least $n^{c/2}$ time, with the result that all entries in $W^{Q(1)}$ and $W^{K(1)}$ stay within $1/\sqrt{\ln(n)}$ of their original values for at least that long. This also means that on any possible input the executor will generate $\overline{Y}$ with $||\overline{Y}||_\infty=O(n\log^4(n))$ and thus that the executor will return any token on any possible input with probability at least $e^{-o(n^2)}$.

Next, observe that the abstractor is initialized to output blank in each position independently with probability $1/(c+1)-o(1/\log(n))$. So, any possible configuration of blanks occurs with probability at least $(1-o(1))(1/(c+1))^{2k}=\Omega(n^{-(4/3)\ln(c+1)})$. Due to symmetry, the abstractor can never be disproportionately likely to blank out specific vertices in the large clique or outside the large clique. As such, if we know that the plan is the output with some vertices blanked out then $E^\star$ is still an optimal executor. That in turn means that the actual executor as of time $n^{c/2}$ would have loss at most $O(n^{2+(4/3)\ln(c+1)-c/2}\log^8(n))$ higher than that attained by $E^\star$ on any future abstractor that replaces each vertex with a different vertex with probability at most $n^{1+\ln(c+1)-c}$.

Now, let $T$ be the smallest of $n^{c/3}$, the amount of time after the abstractor is allowed to start changing before at least one of the weights in $W^V$ changes by at least $1$, the amount of time after the abstractor is allowed to start changing before it starts producing plans that are not a version of the output with some vertices blanked out with frequency at least $n^{1+\ln(c+1)-c}$, or the amount of time after the abstractor is allowed to start changing before some entry of $W^Q$ or $W^K$ takes on a value that is at least $1/\sqrt{\ln(n)}$ different from its value when the executor was initialized. At any time between $n^{c/2}$ and $n^{c/2}+T$, the abstractor generates a plan that is not a copy of the output with zero or more vertices blanked out with probability less than $n^{1+\ln(c+1)-c}$. By Lemma~\ref{stabilityLem}, any such scenario would result in a derivative of the loss with respect to any element of $W^{V}$ of at most $2k$, and thus this possibility contributes $O(n^{1+\ln(c+1)-c}\log(n))$ to any term of the gradient. The executor is already equally likely to output any vertex that is in the appropriate group and adjacent to all previous vertices, so there is no way to reduce its loss by changing the relative probabilities with which it outputs these vertices. The only other thing one could potentially change in order to reduce the executor's loss is to reduce the frequency with which the executor outputs a token that is not a vertex in the appropriate group that is adjacent to all previous vertices, and the corresponding vertex of the plan if any. However, since all entries of $W^V$ are within $1$ of their values at time $n^{c/2}$ the executor still has loss at most $O(n^{2+(4/3)\ln(c+1)-c/2}\log^8(n))$ higher than that attained by $E^\star$ conditioned on the plan being a partially blanked out version of the output. As such, it returns an entry other than an appropriate vertex with frequency at most $O(n^{2+(4/3)\ln(c+1)-c/2}\log^8(n))$, which also means that the derivative of the portion of the loss resulting from it returning such tokens with respect to any entry of $W^V$ is $O(n^{2+(4/3)\ln(c+1)-c/2}\log^8(n))$. So, for sufficiently large values of $c$ and $n$ these bounds on the gradient are small enough to ensure that none of the entries of $W^V$ change by at least $1$ within $n^{c/3}$ steps. That in turn ensures that $||W^{V(1)}||_\infty$ will stay small enough to ensure that $W^Q$ and $W^K$ change by less than $1/\sqrt{\ln(n)}$ in the first $n^{c/2}+T$ steps of the algorithm. So, $T$ is whichever is smaller of $n^{c/3}$ or the time before the abstractor starts replacing vertices with different vertices with sufficiently elevated probability and the executor will continue to get sufficiently low loss until then.
\end{proof}

\subsection{Initial development of the planner}
Our next order of business is to determine how the planner evolves while the abstractor is fixed. Due to the convexity of its loss function, the planner's parameters will also take on an essentially optimal set of values. However, the planner is not expressive enough to give a good approximation of the probability distribution of the plan generated by the abstractor. The issue is that the abstractor sets each token to blank with probability essentially $1/(c+1)$. In order for the planner to do the same, the ratio of the probability with which it returns blank and the probability with which it returns any given vertex in the correct group that is adjacent to all previous vertices would have to be proportional to the number of such vertices. That in turn means that the difference between the corresponding entries in $\overline{Y}$ would have to be logarithmic in the number of these vertices, and the planner does not have the ability to do that calculation. As a result, we get the following:

\begin{lemma}
For any sufficiently large $c$ there exists $N_0$ such that for any $n>N_0$, under the conditions of Scenario~\ref{cliqueScenario} the planner has the following properties after being trained for $n^{c/2}$ time: \begin{enumerate}
\item The component of the loss resulting from the planner incorrectly returning vertices that are in the wrong group or not adjacent to all previous vertices is $O(n^{2-c/2})$.
\item On any legal graph and partial output the planner outputs every possible token with probability at least $e^{-n^{c/4+1}}$.
\item The logarithm of the ratio of the probability that the planner returns blank to the probability that it returns any given vertex in the correct group that is adjacent to all previous vertices is a linear combination of the fraction of previous tokens that were vertices in the large planted clique, the fraction of previous tokens that were vertices outside the large planted clique, the average difference between the number of neighbors previous tokens have in the large planted clique and the number they would be expected to have, the average difference between the number of neighbors previous tokens have outside the large planted clique and the number they would be expected to have, and some function of the current position. The first two of these coefficients have absolute values of $O(\sqrt{\log(n)})$, and the third and fourth have coefficients of $O(\sqrt[4]{\log^3(n)/n^3})$.
\end{enumerate}
\end{lemma}

\begin{proof}

In order to prove this, we plan to find an essentially optimal value of $W^V$ and then argue that the planner must take on a value resulting in behavior essentially equivalent to that one's. The planner should mostly return blanks and vertices that are adjacent to all previous vertices; however, since the abstractor occasionally puts a vertex in the plan that differs from the corresponding vertex in the output the planner must also sometimes return a vertex that is not adjacent to all previous vertices, or that is in the wrong group for its position. However, for simplicity imagine for the moment that returning other vertices was not an issue. More precisely, imagine that the target plan was always the output with each vertex independently replaced by a blank with probability $1/(c+1)$ and the planner could only return blanks and vertices in the correct group that are adjacent to all previous vertices. In this case, there are a finite number of possible inputs to the planner and it is trained on the log-likelihood loss with every output having a nonzero probability of occurring. That means that there exists $p>0$ such that if there is any situation where the planner returns any output with probability less than $p$ then the planner's loss is higher than it would be if it just returned a legal output at random. That rules out the possibility that one needs ever larger parameters to get closer and closer to the optimum loss, so there must exist a planner, $P^\star$ with optimal loss. By symmetry, $P^\star$ is equally likely to return any vertex in the correct group that is adjacent to all previous vertices.

So, the only interesting question to ask about it is how it computes the relative probability with which it returns a vertex as opposed to a blank. Our first observation on this front is that $P^\star$ ignores any neighbors that previous vertices have in the large planted clique because they are irrelevant. A little more formally, when computing the first $k$ tokens all previous vertices are in the large planted clique, and are thus adjacent to all vertices in the large planted clique except themselves. When computing the second half of the plan, the planner only returns vertices outside the large planted clique so which vertices in the large planted clique are adjacent to previous vertices are irrelevant. As such, for any $i$ in the large planted clique, the fraction of previous tokens that are adjacent to $i$ just acts as a noisy version of the fraction of previous tokens that are vertices in the large planted clique other than $i$ plus half the fraction of previous tokens that are vertices outside the large planted clique. By convexity of the loss function, adding noise makes it worse, so any planner that uses this information can be modified by substituting in the expected fraction of previous tokens adjacent to $i$ while keeping its performance at least as good as it was. Now, the situation with regard to neighbors that previous vertices have outside the large planted clique is more complicated because how many neighbors a previous vertex has outside the large planted clique does affect how many vertices there are outside the large planted clique that are adjacent to all previous vertices. However, it typically shifts the number of suitable vertices by a factor of $1+\sqrt{\log(n)/n}$ at most. As such, we could just ignore these neighbor counts when calculating the relative likelihood with which this planner returns blank compared to any given valid vertex in a way that results in loss at most $O(\log^{3/2}(n)/\sqrt{n})$ greater than what we can get by using that information.

Assuming for the moment that we do that, in each token we compute some linear combination of the fraction of previous tokens that were vertices in the large planted clique, the fraction of previous tokens that were vertices outside of the large planted clique, and some function of the current token's position, $z$ such that the planner returns blank with probability $e^z/c$ times the probability it returns each valid vertex. If there are $m$ vertices in the appropriate group that are adjacent to all previous vertices then this results in a loss of $-\frac{1}{c+1}\log(\frac{e^z/c}{e^z/c+m})-\frac{c}{c+1}\log(\frac{1}{e^z/c+m})=c\log(m)/(c+1)+\max(\log(cm)-z,c(z-\log(cm)))/(c+1)+O(1)$. When computing one of the first $k$ tokens, $m$ will always be $n/2$ minus the number of previous vertices returned. When computing the last $k$ tokens, $m$ will be approximately $n/2^{s+1}+1$, where $s$ denotes the number of previous vertices. This will typically be $1$ for approximately the last $1/4-3/4c$ tokens and approximately $n/2^{s+1}$ for the earlier ones in the last $k$. In the latter case, $\log(m)$ is essentially $\log(n/2)$ minus a value drawn from a binomial distribution, and the number of tokens blanked out in any given region is also a binomial distribution. As a result, the probability distribution of $\log(cm)-z$ is going to be approximately a Gaussian distribution and the function of the position in $z$ will be set to make it so that $\log(cm)-z$ is positive with probability approximately $c/(c+1)$ and the loss resulting from that position will be within $O(1)$ of a constant times the standard deviation of $\log(cm)-z$. Now, the standard deviation of the fraction of the first $i$ tokens that are vertices in the large planted clique is $\frac{\sqrt{c\min(i,k)}}{(c+1)(i+1)}$ and the standard deviation of the fraction of the first $i$ tokens that are vertices outside the large planted clique is $\frac{\sqrt{c\max(i-k,0)}}{(c+1)(i+1)}$. Next, let $\epsilon$ be the coefficient of the term in the formula for $z$ in terms of the fraction of previous tokens that are vertices in the large planted clique. When selecting one of the first $k$ tokens $n/2-k\le m\le n/2$ and there are no previous tokens that are vertices outside of the large planted clique, so that term in the formula for $z$ is essentially the only source of variation in $\log(cm)-z$. So, even if this term exactly cancels out preexisting variation in the $\log(cm)-z$ terms for later tokens, its existence still increases the loss by at least $\Omega\left(|\epsilon|\sum_{i=1}^{k} \frac{\sqrt{c\min(i,k)}}{(c+1)(i+1)}-|\epsilon| \sum_{i=k+1}^{2k} \frac{\sqrt{c\min(i,k)}}{(c+1)(i+1)}\right)+O(k)$ relative to not having that term. $\sum_{i=1}^{k} \frac{\sqrt{c\min(i,k)}}{(c+1)(i+1)}>\sum_{i=k+1}^{2k} \frac{\sqrt{c\min(i,k)}}{(c+1)(i+1)}+\Omega(\sqrt{k})$, so in order to minimize the loss we must have $\epsilon=O(\sqrt{k})$. Similarly, if $z$ contains a term for $\epsilon'$ times the fraction of previous tokens that are vertices outside the large planted clique then since $|\epsilon|$ is small and the last $k/2-O(k/c)$ tokens almost always have $m=1$, this term is nearly the only source of variation in $\log(cm)-z$ for those tokens. So, even under the most optimistic assumptions about that term's effects on the other tokens, its existence would still increase the loss by at least $\Omega\left(-|\epsilon'|\sum_{i=k}^{(3/2)k-O(k/c)} \frac{\sqrt{c\max(i-k,0)}}{(c+1)(i+1)}+|\epsilon'| \sum_{i=(3/2)k-O(k/c)}^{2k} \frac{\sqrt{c\max(i-k,0)}}{(c+1)(i+1)}\right)+O(k)$ relative to not having that term. $\sum_{i=(3/2)k}^{2k} \frac{\sqrt{c\max(i-k,0)}}{(c+1)(i+1)}>\sum_{i=k}^{(3/2)k} \frac{\sqrt{c\max(i-k,0)}}{(c+1)(i+1)}+\Omega(\sqrt{k})$, so for large enough values of $c$, we must have $|\epsilon'|=O(\sqrt{k})$ as well. This also means that the sum of these two terms has $O(1)$ standard deviation for most of the first $k$ tokens, so the loss function contributed by those tokens will be in the curved part. That in turn means that the typical modification to $z$ as a result of any terms reflecting the number of neighbors outside the large planted clique that previous vertices have must be $O(\sqrt[4]{\log(n)/n})$ because otherwise it would increase the loss more than any potential improvements it might make on the later tokens could decrease it. That corresponds to any such term having absolute value at most $O\left(\sqrt[4]{\log^7(n)/n}\right)$.

That largely concludes our analysis of $P^\star$, so now it is time to return to planners that are allowed to return arbitrary vertices. $P^\star$ only needs to decide whether or not to return a blank at each step, so its version of $W^V$ can be expressed in a way that sets every entry except the ones in the row corresponding to blank equal to 0. In order to adapt it to the general case, we modify this matrix as follows. First of all, we change all entries corresponding to returning a vertex in response to having that vertex listed as a neighbor of a previous vertex to $2ck\sqrt{n}\ln^2(n)$ and increase all of its entries corresponding to returning a blank in response to a previous vertex by $2ck\ln(n)$. That way it will be at least $n^{c}$ times as likely to return any vertex that is adjacent to all previous vertices as it is to return a vertex that is not, and its relative probabilities of returning such a vertex and returning a blank are unchanged. Next, we add some terms to the columns corresponding to the positional embeddings to multiply its probability of returning a vertex from the wrong group for that position by $n^{-c}$ relative to its probabilities of returning vertices from the right group or returning a blank. At this point, it returns any given vertex that is not in the right group and adjacent to all previous vertices with probability at most $n^{-c}$, so the possibility that it would do so contributes $O(n^{1-c}\log(n))$ to the loss in cases where all vertices in the plan are equal to the corresponding vertices in the output. On the flip side, it still returns any vertex in any step with probability $e^{-O(\log^2(n))}$, so it gets $O(\log^3(n))$ loss in the cases where the plan switches a vertex, thus contributing $O(n^{1-c}\log^4(n))$ to the overall loss. So, this planner gets loss that is at most $O(n^{1-c}\log^4(n))$ greater than the best attainable by such a model; call it $P^*$.

Finally, we turn to determining the actual behavior of $P$ after it is trained for $n^{c/2}$ time. The planner's loss is a convex function of $W^V$, and its initial value is $O(\log^2(n))$. The loss decreases at a rate that is the square of the rate the weights are changing, so after $n^{c/2}$ time $||W^V||_2=O(n^{c/4}\log(n))$. Among other things, this means that for large $n$ the planner will always return every possible output with probability at least $e^{-n^{c/4+1}}$. Now, as long as $P$ has a higher loss than $P^*$, its value of $W^V$ must approach that of $P^*$ at a rate at least equal to the difference between their losses divided by the Frobenius distance between these matrices. $P^*$'s value of $W^V$ is ambiguous because the total fraction of the preceding tokens that are vertices or blanks is always $1$ minus $1$ over the number of previous tokens, which means that there are multiple possible values of $W^V$ that result in the same behavior. However, any of the obvious options for resolving this ambiguity would result in $P^*$ having $||W^V||_2=o(n^2)$. $P$'s value of $W^V$ is initialized to $0$, so after $n^{c/2}$ time training $P$ has a loss at most $n^{2-c/2}$ greater than that of $P^*$. That also means that $P$ gets a loss $O(n^{2-c/2})$ greater than the best it could attain with any possible value of $W^V$. Next observe that we could always adjust $W^V$ to reduce the entry of $\overline{Y}$ for any given vertex by $1$ for each previous vertex it is not adjacent to and $1$ if it is in the wrong group for the current position. That would reduce the component of $P$'s loss resulting from its potential to return vertices that were in the wrong group or not adjacent to all previous vertices by a factor of approximately $e$ at the cost of increasing its loss if the abstractor actually generates a plan where not all vertices are adjacent or at least one vertex is in the wrong group by $O(\log^2(n))$. The abstractor does that with probability $O(n^{1-c}\log(n))$, so if the component of the loss resulting from the planner incorrectly returning vertices that are in the wrong group or not adjacent to all previous vertices were not $O(n^{2-c/2})$ the planner's value of $W^V$ would not be within $O(n^{2-c/2})$ of the optimum. Also, $P^\star$ has $|\log(m)-cz|=O(1)$ at least $O(1/\sqrt{\log(n)})$ of the time, which means that it is in a region where the second derivative of its loss with respect to $\log(m)-cz$ is constant. That in turn means that in all but a vanishing fraction of such cases, $P$ must compute a value of $z$ that is within $O(n^{1-c/4}\log(n))$ of the value computed by $P^\star$ because otherwise the planner with $W^V$ halfway between the value used by $P$ and the value used by $P^*$ would get a loss more than $O(n^{2-c/2})$ better than that attained by $P$ or $P^*$. Furthermore, if $P^\star$ has $|\log(m)-cz|=O(1)$ then changing one of the previous tokens or one neighbor of one previous vertex would leave it in this regime. So, for sufficiently large values of $c$ the effect that changing one vertex or one vertex's neighbor has on the logarithm of the ratio of the probability that $P$ returns a given reasonable vertex to the probability that it returns blank must be within $1/n^3$ of the effect that changing it has on the logarithm of that ratio for $P^*$. So, just like in $P^\star$ it must be the case that the coefficients of the terms for the fractions of previous tokens that are vertices inside and outside the large planted clique in the planner's formula for $z$ are $O(\sqrt{\log(n)})$ and the coefficients of the terms for the average difference between the numbers of neighbors these tokens have in and outside the large planted clique and the numbers they would be expected to have in the planner's formula for $z$ are $O\left(\sqrt[4]{\log^3(n)/n^3}\right)$.
\end{proof}

\subsection{Final model development}

That finally brings us to showing what happens after the abstractor is allowed to change. Here, we get the following result:

\begin{lemma}\label{abstractorLem}
For any $c'>0$, there exists $C_0$ such that for all $c>C_0$ and sufficiently small $\delta>0$ there exists $N_0$ such that the following hold for all $n>N_0$ under the conditions of Scenario~\ref{cliqueScenario}. The executor continues to have the behavior specified in lemma \ref{executorLem} for at least $n^{c/3}$ time after the abstractor is allowed to change. Also, within $o(n^{c/3})$ time of the abstractor being allowed to change the planner learns to return blanks in all of its first $k$ tokens and random vertices outside the large planted clique that are adjacent to all previous vertices in the plan in all of its last $k$ tokens with probability $1-n^{-c'}$. Then it will continue to do that for $\Omega(n^{c/3})$ time.
\end{lemma}

\begin{proof}
The previous two lemmas provide the relevant information on how the planner and executor develop over the first $n^{c/2}$ time, so now we just need to determine what happens after that. So, throughout this proof we let $t$ be the amount of time since the abstractor was allowed to start changing. Our first step towards proving this is to argue that once the abstractor is allowed to start changing it will primarily be driving the evolution of the models and the planner and executor will not adjust fast enough to matter for a while. By Lemma~\ref{executorLem}, the executor will continue to get a loss within $O(n^{2+(4/3)\ln(c+1)-c/2}\log^8(n))$ of the expected log-likelihood loss of $E^\star$ on the plan conditioned on the latter being the output with some vertices deleted and a loss of $o(n^2\log(n))$ on all other plans until either $n^{c/3}$ time passes or the abstractor starts generating plans that replace at least one of the output's vertices with a different vertex with frequency at least $n^{1+\ln(c+1)-c}$. Among other things, this means that if we have a random graph/output pair and set the plan equal to the output with $m_1$ of its first $k$ vertices and $m_2$ of its second $k$ vertices replaced by blanks then the expected value of the executor's negative log-likelihood of giving the correct output would be
\[m_1(\log(n/2)-k+m_2)+\mathbf{1}_{\log(n)>2k-m_2}(\log(n)+m_2-2k)(\log(n)+m_2-2k-1)/2+O(1)\]
Next, observe that by Lemma~\ref{stabilityLem}, the derivative of the probability that the planner outputs any given token at any point with respect to an entry of its $W^{V}$ is at most the probability that it would output that token in that circumstance times the term of the weighted average of the previous token embeddings that that term corresponds to. Also, by symmetry between the vertices the expected derivative of its probability of outputting blank with respect to an entry of $W^{V}$ that controls its propensity to output any specific vertex has absolute value at most $2/n$ times its probability of outputting blank times the appropriate term of the average embedding of the previous tokens because increasing the element of $W^V$ that controls its tendency to output blank has the same effect as reducing all of its elements that control its tendency to output vertices in response to the same embedding dimension by the same amount. The upshot of this is that the derivative of the loss with respect to an element of the planner's $W^V$ is $O(\log(n))$ for the element corresponding to it outputting blank in response to previous blanks, $O(\log(\log(n))$ for the elements corresponding to it outputting blank in response to any of the positional embeddings, and $O(1/\sqrt{n})$ for all other elements.

The loss function can be broken into three main components. The first of these is $(1+\delta)$ times the sum over all tokens in the plan of the KL divergence between the probability distribution of the event that the abstractor returns blank for that token and the event that the planner returns blank for that token. Secondly, there is the sum of the negative log of the probability that the executor picks the correct vertex everywhere where the abstractor put a blank in the plan plus the negative log probability that the planner picks the correct vertex everywhere where the abstractor does not put a blank conditioned on it picking vertices on those tokens. Thirdly, there is $\delta$ times the negative log probability that the planner picks the correct vertex everywhere where the abstractor does not put a blank conditioned on it picking vertices on those tokens. There are also some error terms corresponding to the possibility that one of the models replaces a vertex with a different vertex or the executor outputs blank, but they are too small to have any significant impact on the loss or its derivatives.

For the first term, the probability that the abstractor blanks out any given token will be bounded away from $0$ and $1$ at least in the short term, so if the planner still output a blank with probability $1/(1+c)$ then the KL divergence for that token would be $O(1)$. However, the planner's probability of outputting a blank depends on how many options it has for vertices to output, which depends in turn on how many previous vertices were replaced by blanks. For the first $k$ tokens, the planner will have $n/2-O(\log(n))$ viable options for vertices to output, which is the same as when it was trained, so it will attain error $O(t\log(n)+1)$. However, if we let $\epsilon_j$ be the probability that the abstractor blanks out the $j$th token, then for $k<i\le 2k$ the planner will typically have about $\max\left(n/2^{1+\sum_{j=1}^{i-1} 1-\epsilon_j},1\right)$ options for vertices to return in the $i$th token, whereas it was trained in cases where there would be around $\max(n/2^{1+c(i-1)/(1+c)},1)$ options. This results in the planner returning blank on the $i$th token with an expected negative log-probability of
\[\ReLU\left(\log(n)-1-\sum_{j=1}^{i-1}1-\epsilon_j\right)-\ReLU\left(\log(n)-1-\frac{c(i-1)}{1+c}\right)+O(t\log(n))+O(\sqrt{\log(n)})) \]
if that expression is positive and returning something else with an expected negative log-probability of the negative of that expression if it is negative. Importantly, after accounting for the terms hidden inside the $O$'s this still has a derivative between $-O(t\log(n)/i)$ and $1+O(t\log(n)/i)$ with respect to each $\epsilon_i$.

For the second term, there are $2k\log(n/2)-k^2-{k\choose 2}$ bits of information in the choices of vertices. However, every time the planner or executor needs to choose a vertex outside the large planted clique when more than $\log(n/2)$ vertices have already been selected it is reliant on the previous vertices having already been selected in a way that makes such a selection possible and the models are unable to plan for that when picking the previous vertices, meaning that they consider extra options that would end up not working. As a result, if there are $m_1$ blanks in the first $k$ tokens of the plan and $m_2$ blanks in the second $k$ tokens of the plan then that results in the abstractor and planner having a combined negative log-probability of essentially $2k\log(n/2)-k^2-{k\choose 2}+{2k-\log(n)\choose 2}-{2k-m_2-\log(n)\choose 2}+{2k-m_1-m_2-\log(n)\choose 2}$, where we regard ${x\choose 2}$ as shorthand for $\sum_{i=1}^{\lfloor x\rfloor} x-i$.

Finally, the third term is $\delta (k-m_1)\log(n/2)+\delta \sum_{i=1}^{k-m_2} \max(\log(n)-(k-m_1)-i,0)+O(1)$. Now, the derivatives of all of these terms with respect to $\epsilon_i$ will always be $O(\log(n))$. Also, note that the abstractor has almost all of its attention focused on the output token corresponding to the plan token it is generating and the derivative of the fraction of its attention that is on any token with respect to any of its parameters is $o(n^{1-c})$. So, by essentially the same logic we used for the planner, we get that the derivative of the loss with respect to any of the parameters controlling the abstractor's tendency to return blanks in response to one of the positional embeddings is $O(\log(n))$, and the derivative of the loss with respect to any of the abstractor's other parameters is $O(\log(n)/\sqrt{n})$.

As long as $t=O(\log(\log(n))/\log(n))$ and the abstractor consistently returns blank in at most $1/12$ of the tokens the derivative of the loss with respect to $\epsilon_i$ is at most $-\log(n)/9+o(\log(n))$, for $1\le i\le k$, while for $k<i\le 2k$ the derivative of the loss with respect to $\epsilon_i$ is at least $-2\log(n)+o(\log(n))$ for sufficiently small $\delta$. So, all of the $\epsilon_i$ with $1\le i
\le k$ will increase to at least triple their original values before any of the $\epsilon_i$ increase to $3^{19}$ times their original values, and this will happen in $O(1/\log(n))$ time. At that point, the increase in the number of blanks returned by the abstractor will ensure that the numbers of options for vertices adjacent to all previous vertices in any of the last $k$ tokens from the plan will consistently be at least as large as it was in the plans the planner was trained to generate. After that, it will take at least $\Omega(1)$ time for the planner to adjust enough for there to be any danger of it returning blank with excessively high probability for any of the last $k$ tokens where there are significantly more than $1$ options for vertices to return or returning blank with probability $n^{-\Omega(1)}$ in any of the first $k$ tokens. That in turn means that for $k<i\le 2k$ and $t=o(1/\log(\log(n)))$ the derivative of the loss with respect to $\epsilon_i$ is at least $-\delta \log(n)+\min(\sum_{i=1}^{2k} \epsilon_i,\log(n)/3)-\min(\sum_{i=k+1}^{2k} \epsilon_i,\log(n)/3)+o(\log(n))$. So for small $\delta$, within $O(1/\log(n))$ time the abstractor will adjust to return blanks in at least $1/24$ of the first $k$ tokens, at which point it will adjust to return vertices in almost all of the last $k$ tokens. Once the fraction of the last $k$ tokens where it returns blank goes below $\delta$ it will be able to decrease its loss by at least $(\delta/3+o(1))\log(n)$ by returning a blank in any of the first $k$ tokens.

So, $1-\min_{1\le i\le k}(\epsilon_i)$ and $\max_{k<i\le 2k}(\epsilon_i)$ will both go below any given constant in $O(1/\log(n))$ time. At this point, each of the first $k$ tokens where the abstractor returns a vertex and each of the last $k$ tokens where it returns a blank increases the loss by $\Omega(\log(n))$. The only ways for that to change would be if the executor starts behaving significantly differently, the abstractor starts doing something other than setting each token to a copy of the corresponding token in the output or a blank with probability $1-o(1/n)$ and correlation between different tokens it outputs $o(1/n)$, the abstractor stops mostly returning blanks in the first $k$ tokens and vertices in the last $k$, or the planner changes in a way that results in the abstractor returning a vertex in one of the first $k$ tokens or a blank in the last $k$ reducing the component of the loss resulting from planner/abstractor mismatch by $\Omega(\log(n))$. By Lemma~\ref{executorLem} and our previous bounds on how fast the abstractor and planner can change, the only one of these cases that could occur in less than $\Omega(\sqrt{n}/\log(n))$ time would be the planner changing the probability with which it returns blanks in a way that results in the loss term for the planner/abstractor mismatch having $\Omega(\log(n))$ lower loss for the abstractor returning a vertex in one of the first $k$ tokens or a blank in one of the last $k$.

The only ways that that could happen are if either the planner starts returning vertices in one of the first $k$ tokens with probability $1-n^{-\Omega(1)}$, it starts returning blanks in one of the last $k$ tokens with probability $\Omega(1)$, or its probability of returning blank on one vertex becomes sufficiently dependent on the number of previous blanks for one more or fewer blanks to shift the collective planner/abstractor relative entropy of future tokens by $\Omega(\log(n))$. At this point, the planner returns blank with constant probability in the first $k$ tokens, and with probability $n^{-\Omega(1)}$ in the last $k$ because the extra blanks in the first $k$ tokens will have increased the numbers of vertices adjacent to all vertices previous to those positions by a factor of $n^{\Omega(1)}$. Recall that the planner's parameter controlling its tendency to output blanks in response to previous blanks can change at a rate of at most $O(\log(n))$ and all of its other parameters change at a rate of at most $O(\log(\log(n)))$. So, it would take $\Omega(1/\log(\log(n)))$ time for any of those to happen, and until then we will have $\epsilon_i=1-O(1/t\log(n))$ for $1\le i\le k$ and $\epsilon_i=O(1/t\log(n))$ for $i>k$. Next, observe that at time $t=1/\sqrt{\log(n)}$ the abstractor outputs vertices in all but $O(\sqrt{\log(n)})$ of the last $k$ tokens in expectation and the planner still outputs both vertices and blanks in each of the first $k$ tokens with probability at least $e^{-O(\sqrt{\log(n)})}$. So, the mismatch between the abstractor and planner generates $O(\log^{3/2}(n))$ loss, and the rest of the loss is $O(\log^{3/2}(n))$ greater than that which would result from returning blanks in every one of the first $k$ tokens and vertices in every one of the last $k$ tokens. Since the loss decreases at a rate equal to the square of the rate the model weights are changing, that means that for any $1/\sqrt{\log(n)}\le t=o(\sqrt{\log(n)}/\log^2(\log(n)))$, the weights of the planner are within $o(\log(n)/\log(\log(n)))$ of the values they had at time $1/\sqrt{\log(n)}$ (where distance is measured in the $L_2$ norm). In particular, that means that at any such time the planner's $W^V$ will not have changed enough to stop the abstractor's progression towards returning all blanks in its first $k$ tokens and all vertices in its last $k$ tokens.

At any time for which $t=\omega(1)$ and $t=o(\sqrt{\log(n)}/\log^2(\log(n)))$, we will have $\epsilon_i=1-o(1/\log(n))$ for all $i\le k$ and $\epsilon_i=o(1/\log(n))$ for all $i>k$. At that point, a planner that had a $W^V$ that had the same value as when the abstractor was first allowed to start changing except that its entry for returning a blank in response to previous blanks was increased by $\log(\log(n))$ would get $o(\log(n))$ loss in the abstractor/planner mismatch term. So, by convexity of the planner's loss function, its parameters must approach this until the actual planner has loss $o(\log(n))$. The fact that its parameters must get closer to this one until it gets loss $o(\log(n))$ rules out the possibility that they will shift far enough from their initial values to destabilize the abstractor in this phase, and once it gets loss $o(\log(n))$ it would be impossible for any change in what the abstractor returns to decrease its loss by more than $o(\log(n))$ because its loss cannot go below $0$. So, at this point the only things that could stop the abstractor from continuing to converge to always returning blanks in its first $k$ tokens and the corresponding tokens of the output in its last $k$ would be if the executor changed significantly, or if the abstractor started returning tokens other than blanks or the corresponding tokens of the output. However, it would take $\Omega(n^{c/3})$ time for either of those to happen, so we will continue to have $\epsilon_i=1-o(1/\log(n))$ for all $i\le k$ and $\epsilon_i=o(1/\log(n))$ for all $i>k$ until then.

At this point, there exists $c''$ such that as long as the abstractor's probability of returning a vertex and probability of returning a blank in any location are within a factor of $n^{c''}$ of the values predicted by the planner, the derivative of the loss with respect to $\epsilon_i$ will still be $-\Omega(\log(n))$ for $i\le k$ and $\Omega(\log(n))$ for $i>k$. One can make both the planner and abstractor output blanks in each position with arbitrary probabilities in $(n^{-O(1)},1-n^{-O(1)})$ by adjusting their responses to the positional embeddings by quasilogarithmic amounts and the planner's loss is still convex in its weights. So, within $o(n^{c/3})$ time the abstractor and planner will both return blanks in the first $k$ positions with probability $1-O(n^{-c'})$ and vertices in the last $k$ positions with probability $1-O(n^{-c'})$. Then, they will continue doing that for at least $\Omega(n^{c/3})$ time. Meanwhile, the executor will continue to replace every blank in the plan with a random vertex from the correct group that is adjacent to all previous vertices and echo any vertices in the plan for at least that long.

\end{proof}

\section{Why GRPO with the likelihood reward collapses}
\label{app:ce-reward}
Consider GRPO on the plan with the reward $R(z)=\log E(y_{\mathrm{ref}}\mid x,z)$, the negative cross-entropy of the reference answer after the plan (method of the scaling experiments). We measured the following on planning-SFT models at $n=600$, $k_1=6$, $B=16$.
Variants tried, none of which prevents the collapse: synthetic plans mixed into the rollouts (with and without importance weights), a KL anchor to the planning-SFT planner, entropy and length bonuses, per-vertex credit, a frozen executor for the reward.
\begin{enumerate}
\item \textbf{The reward penalises plan vertices.} The executor copies plan vertices into its answer. A vertex of $y_{\mathrm{ref}}$ raises $R$ by $15$--$20$ nats, whereas a vertex outside $y_{\mathrm{ref}}$ lowers it by $1$, $7$ and $11$ nats at $k_2=4,5,6$. Adding a vertex therefore increases the expected reward only if the planner places it in $y_{\mathrm{ref}}$ with probability above $0.04$, $0.32$, $0.41$. A planner that sees only $x$ is at chance, about $0.02$ (its inclusion probabilities after planning SFT are uniform). Every added vertex lowers the expected reward, so the reward-optimal plan is the shortest admissible one: GRPO drives the plan length to $0$ or $1$ within $100$--$400$ steps in every configuration without a length floor, and the executor then ignores the plan (a plan taken from another graph gives the same accuracy as the own plan). Within a group of plans for one graph, $75$--$80\%$ of the variance of $R$ is explained by the number of plan vertices outside $y_{\mathrm{ref}}$.
\item \textbf{The reward does not measure validity.} $R$ measures agreement with one reference; almost no valid clique equals $y_{\mathrm{ref}}$ as a set. Within a group, $R$ is uncorrelated with validity ($R^2\approx0.01$ from the start of training).
\item \textbf{The planner cannot see $y$.} Content has to be found by search among plans of which a random $k_2$-set is a clique with probability between $10^{-3}$ and $10^{-7}$. With the plan length forced to $3$ or $5$ vertices, the fraction of plan vertices that lie in $y_{\mathrm{ref}}$ rises only to at most $1.7$ times chance. In APE the abstractor reads $y$, so its plans are informative by construction, and the planner is fitted to them by likelihood rather than by the reward.
\item \textbf{Theory.} For fixed $(P,E)$ the objective $\mathbb{E}_{z\sim P}\log E(y\mid x,z)$ is the limit $\delta\to\infty$ of the profiled APE loss (a power mean of order $0$): it has no term $\mathrm{KL}(A\Vert P)$ and no marginalisation over plans, so its optimum is a single deterministic plan per $x$, which is the observed collapse of the plan entropy.
\end{enumerate}
The only arms that avoid the empty plan are those that force at least one plan vertex or hold the planner near its initialisation with a KL penalty. They reach $0.81, 0.51, 0.13$ and $0.78,0.43,0.07$ at $k_2=4,5,6$ ($B=16$, four seeds), against $0.70,0.53,0.25$ for planning SFT, where the accuracy comes from the executor, which is also trained with cross-entropy on synthetic plans, not from the plan.

\end{document}